\documentclass{preprint}
\title[How Many Bits Do Activation Crossings Reveal in ReLU Training?]{How Many Bits Do Activation Crossings Reveal in ReLU Training?}
\usepackage{times,mathtools,tikz,wrapfig,array,placeins,graphicx}
\usetikzlibrary{arrows.meta,calc,positioning,decorations.pathreplacing}
\newcommand{\R}{\mathbb R}
\newcommand{\taskA}{\mathsf A}
\newcommand{\taskB}{\mathsf B}
\newcommand{\Enc}{\mathrm{Enc}}
\newcommand{\tr}{\operatorname{tr}}
\newcommand{\ind}[1]{\mathbf{1}_{\{#1\}}}
\newcommand{\bits}{I^{\zeta}}
\newcommand{\resbits}{I^{\zeta,\mathrm{res}}}
\newcommand{\citepi}[2]{(#1~\citeauthor{#2}, \citeyear{#2})}

\newtheorem{lem}[theorem]{Lemma}
\newtheorem{prop}[theorem]{Proposition}
\newtheorem{appcor}[theorem]{Corollary}
\newcommand{\momU}{\mathcal U}
\newcommand{\momV}{\mathcal V}
\newcommand{\coordbound}{\overline W}
\newcommand{\stepmap}{\Psi}

\newcommand{\Dec}{\mathrm{Dec}}
\author{%
 \Name{Jiaxuan Guo} \Email{guojx@stanford.edu}\\
 \addr Stanford University
 \AND
 \Name{Youran Sun}\\
 \addr University of Maryland, College Park
 \AND
 \Name{Jingxin Yang}\\
 \addr Stanford University
 \AND
 \Name{Fritz B. Prinz}\\
 \addr Stanford University
}

\makeatletter\renewcommand\ps@jmlrtps{\let\@mkboth\@gobbletwo\let\@oddhead\@empty\let\@evenhead\@empty\def\@oddfoot{\hfill\small\rmfamily\thepage\hfill}\let\@evenfoot\@oddfoot}\makeatother
\makeatletter\renewcommand*{\@titlefoot}{}\makeatother
\hypersetup{pdftitle={How Many Bits Do Activation Crossings Reveal in ReLU Training?},pdfauthor={Jiaxuan Guo, Youran Sun, Jingxin Yang, Fritz B. Prinz}}

\begin{document}
\maketitle
\begin{abstract}
Kernel models of fine-tuning summarize a network by its initial function and neural tangent kernel (NTK). The two determine how training responds to labels in the infinite-width, continuous-time kernel limit, but not necessarily in finite-width ReLU networks under mean-field scaling. We ask how many bits about the initial weights a predictor needs beyond the initial function and NTK. A sender who knows the initial weights of a width-$m$ two-layer ReLU network sends one message, from which a receiver must predict training on a fixed training set after every allowed sequence of two given tasks. Each task is one gradient step of size $hm$ on its labels, for fixed $h>0$. The sender may first move each weight by at most $\zeta$, and the receiver predicts the moved network. The number of bits depends on \emph{crossing units}: units that become active or inactive at a training input during training. Fix the input dimension and the number of training inputs, and let $1+W/\zeta\le m^{O(1)}$ for a bound $W$ on the weights. If each network can be moved to weights on the grid $\zeta\mathbb Z$ whose training has at most $k$ crossing units, $O((1+k)\log m)$ bits suffice to predict that training exactly. Take one training input with labels $\pm1$ and $h\le1/16$. For every $2\le k\le m$, some networks share the initial function and NTK, differ only on $k$ crossing units, and need order $k\log m$ bits at error up to a small multiple of $k/m$. If the training inputs lie on a line through the origin, networks without crossing units that share the initial function and NTK on these inputs predict identically there throughout training, so zero bits suffice. For every other finite input set in the unit ball, some tasks and networks without crossing units need order $\log m$ bits after one step at error up to a small multiple of $1/m$. Both lower bounds hold after moving each weight by up to a small multiple of $1/m$.
\end{abstract}

\section{Introduction}\label{sec:intro}

In the kernel view of wide neural networks, the initial function and the neural tangent kernel (NTK) determine how gradient descent responds to future labels. \citet{jacot2018neural} prove this in the infinite-width, continuous-time limit under assumptions that include a Lipschitz and twice-differentiable activation with bounded second derivative, which excludes ReLU. The kernel view nonetheless serves as a model of training on new tasks. Forgetting has been analyzed through task overlap in the NTK regime \citep{doan2021overlap}, an empirical NTK approximates prompt-based fine-tuning on 8 of 14 language tasks \citep{malladi2023kernel}, and \citet{ortizjimenez2023task} find CLIP fine-tuning nonlinear and linearize it for task arithmetic. For overparameterized linear least squares the picture is exact: training each task to the closest interpolating solution is a Euclidean projection \citep{evron2022forgetting}. Finite-width ReLU networks under mean-field scaling can depart from it, since features can leave their initial linearization \citep{chizat2019lazy}. The set of active ReLU units was observed to change during training \citep{fort2020deep}, and convergence analyses separate, for each training input, stable units from units whose activation may flip there \citep{du2019gradient}. We ask how far the initial function and NTK are from a complete description of the initialization. If a predictor knows them for a finite-width two-layer ReLU network, how many more bits about its initial weights does it need to predict training under every sequence of two given tasks? Bits are the base-2 logarithm, rounded up, of the fewest distinct messages that suffice in the coding game below.

\paragraph{One message before the next task.}
Pretrained checkpoints are branched into downstream tasks \citep{ilharco2023editing} or saved at finite precision before training resumes \citep{eisenman2022check}. We model both as a one-way coding game (Section~\ref{sec:setting}). A family of width-$m$ networks, the training inputs $X$, two tasks given by their label vectors on $X$, and a finite set of allowed task sequences are public. Training on a task is one full-batch gradient-descent step on $X$ with that task's labels, so a task sequence is a sequence of such steps. Only a sender knows which network of the family was initialized, its \emph{original member} $\theta$. A saved checkpoint is a rounded copy, and training resumes from the copy. So the sender may replace $\theta$ by any \emph{real witness} $\vartheta$ within coordinate distance $\zeta$, the \emph{witness radius}. It sends one message before the task sequence is chosen. From the message, a receiver must report the witness's predictions on $X$ after every allowed sequence, to within error $\varepsilon$. For bounded weights, a positive radius makes finite messages possible. It also forces lower bounds to hold for every witness near the original. In our main lower-bound families, all members share the initial function and NTK on the whole input space. In these \emph{matched} families, every needed bit is information beyond both.

\paragraph{Crossing units.}
A unit is active on an input when its input weight has positive inner product with that input, and its \emph{activation pattern} on $X$ lists these indicators. A \emph{crossing unit} is one whose pattern changes in some training step of some allowed task sequence. Each such unit counts once.

\paragraph{Main results.}
Fix the dimension $d$, the number $n$ of training inputs, and a bound $W$ on the initial weights. Gradient descent uses step size $hm$ with a fixed $h>0$. Table~\ref{tab:costs} summarizes the regimes of the three results below.
\begin{enumerate}\setlength{\itemsep}{1pt}\setlength{\parskip}{0pt}\setlength{\topsep}{2pt}
\item \textbf{Crossing units bound the cost.} Let $1+W/\zeta\le m^{O(1)}$. If every member has a witness with initial coordinates in $\zeta\mathbb Z$ and at most $k$ crossing units, then $O((1+k)\log_2 m)$ bits suffice to replay every allowed task sequence exactly, for any labels and $h$ (Theorem~\ref{thm:upper}).
\item \textbf{The bound is attained.} Let $h\le1/16$. For every $2\le k\le m$, on one input with labels $\pm1$ or two orthonormal inputs with fixed labels, some matched family needs $\Theta(k\log_2 m)$ bits. Its members differ only on $k$ units, which are the crossing units of every real witness. This holds for radius up to a small multiple of $1/m$ and error up to a small multiple of $k/m$ (Theorem~\ref{thm:lower}).
\item \textbf{Without crossing units, the rank of the inputs decides.} If the training inputs lie on a line through the origin and no original member has a crossing unit, members that share the initial function on these inputs and the NTK on pairs of them predict identically there after every task sequence, so zero bits suffice (Theorem~\ref{thm:rank}). For every other finite input set in the unit ball, some pair of tasks and some matched family in which no witness has a crossing unit need $\Theta(\log_2 m)$ bits after one step, at radius and error up to a small multiple of $1/m$ (Theorem~\ref{thm:rank-high}).
\end{enumerate}

\begin{table}[!t]
\centering\footnotesize\setlength{\tabcolsep}{3pt}
\begin{tabular}{@{}>{\raggedright\arraybackslash}p{.045\linewidth}>{\raggedright\arraybackslash}p{.25\linewidth}>{\raggedright\arraybackslash}p{.155\linewidth}>{\raggedright\arraybackslash}p{.19\linewidth}>{\raggedright\arraybackslash}p{.135\linewidth}>{\raggedright\arraybackslash}p{.155\linewidth}@{}}
\hline
Thm. & Inputs and tasks & Crossing units & Family & Error, radius & Member bits\\
\hline
\ref{thm:upper} & Fixed $X,d$; any labels & at most $k$ at one grid witness per member & any, with initial coordinates bounded by $W$ & $\varepsilon=0$, $1+W/\zeta\le m^{O(1)}$ & $O((1+k)\log_2 m)$ suffice\\[1pt]
\ref{thm:lower} & Scalar input $x=1$ with labels $\pm1$, or orthonormal $(e_1,e_2)$ with labels $(1,-1),(-1,-1)$; $h\le1/16$ & the same $k$ units at every real witness, $2\le k\le m$ & some, sharing $f,K$ on the whole domain; members differ only on the $k$ units & $\varepsilon\le c_hk/m$, $0<\zeta\le\kappa_h/m$ & $\Theta_h(k\log_2 m)$ needed on the full tree of horizon $O_h(\log_2 m)$\\[1pt]
\ref{thm:rank} & Finite $X$ in unit ball, $\dim\operatorname{span}X\le1$; any tasks & none at the original members & every, sharing $f$ on $X$ and $K$ on $X^2$ & $\varepsilon=0$, any $\zeta\ge0$ & zero suffice\\[1pt]
\ref{thm:rank-high} & Finite $X$ in unit ball, $\dim\operatorname{span}X\ge2$; chosen tasks & none at any real witness & some, sharing $f,K$ on the whole domain & $\varepsilon\le c/m$, $\zeta\le\kappa/m$ & $\Theta(\log_2 m)$ needed in one step\\
\hline
\end{tabular}
\caption{The main results at large $m$, one theorem per row. Here $f$ and $K$ are the initial function and NTK, member bits are the bits of the coding game, a grid witness is a witness with initial coordinates in $\zeta\mathbb Z$, and the full tree of horizon $T$ has every task sequence of length at most $T$. Constants $c_h,\kappa_h$ depend only on $h$, and $c,\kappa$ on $h$ and $X$. Section~\ref{sec:further} extends row 2 to every $h>0$ by rescaling labels, radius, and error.}\label{tab:costs}
\end{table}

\paragraph{The constant in the error decides the cost.}
Let $k$ grow in proportion to $m$. Take a one-input family from the proof of result~2, with the radius of that result, on the tree of all task sequences up to one length. At the error of result~2, a small multiple of $k/m$, it needs $\Theta(m\log_2 m)$ bits. At a larger constant multiple of $k/m$, $O(\log_2\log_2 m)$ bits suffice. Section~\ref{sec:further} gives this example and the upper bound behind it, which holds on one input with labels $\pm1$ and $h\le1/16$ under conditions on each member's witness.

The lower bounds extend to all $h>0$ by rescaling labels. They also extend to families with pairwise noncollinear input weights, when the receiver knows the initial function and NTK of one reference member and each member matches them approximately on the unit ball (Section~\ref{sec:further}).

\paragraph{Related work.}
Neural Tangent Transfer \citep{liu2020transfer} penalizes, at initialization, how a sparse student's outputs and empirical NTK on $X$ differ from a dense teacher's. Theorems~\ref{thm:lower} and~\ref{thm:rank-high} separate ReLU networks with identical initial function and NTK. Another method approximates trained predictions by a weighted subset of the units with rescaled gradients, under assumptions including a trained prediction that is an outer function of a sum over units of an inner function, both Taylor-expandable \citepi{H.-Y.}{wang2026universal}. Theorem~\ref{thm:upper} is exact without analyticity, and Appendix~\ref{app:compression} gives positive multiples of some units, exact on a prescribed finite input set. Memory lower bounds in continual learning \citep{chen2022memory} and multi-pass streaming \citep{li2025multipass} bound the state carried across tasks or examples. Our message instead precedes the task sequence.
\section{The coding game}\label{sec:setting}

\paragraph{Network, training rule, and matched families.}
We consider bias-free two-layer ReLU networks of width $m$ on $\R^d$. Each member $\theta$ of a public family $\mathcal M\subset\R^{m(d+1)}$ gives unit $i\in\{1,\ldots,m\}$ the coordinates $\theta_i=(a_i,w_i)\in\R\times\R^d$. Fix training inputs $X=(x_1,\ldots,x_n)\subset\R^d$ and two public tasks $\ell\in\{\taskA,\taskB\}$ with label vectors $y_\taskA,y_\taskB\in\R^n$. Write $(t)_+=\max\{t,0\}$ and take the ReLU derivative at zero to be zero. The prediction, the squared loss, and one full-batch gradient step on both layers are
\[
 f_\theta(x)=\frac1m\sum_{i=1}^m a_i(w_i^\top x)_+,\qquad
 \mathcal L_\ell(\theta)=\frac1{2n}\sum_{j=1}^n\big(f_\theta(x_j)-y_{\ell,j}\big)^2,\qquad
 \theta^+=\theta-hm\nabla \mathcal L_\ell(\theta).
\]
This is mean-field scaling with step size $hm$ for a fixed public \emph{step coefficient} $h>0$: multiplying the gradient by $m$ removes the factor $1/m$ from each unit's step. The NTK in these coordinates is $K_\theta(x,x')=\langle\nabla_\theta f_\theta(x),\nabla_\theta f_\theta(x')\rangle$, and $mK_\theta$ is the \emph{effective kernel}. A family $\mathcal M$ is \emph{matched} if its original members share the initial function $f_\theta$ on $\R^d$ and the initial NTK $K_\theta$ on $\R^d\times\R^d$. The coding problem below applies to any public family.

\paragraph{Training tree and witnesses.}
A finite task sequence $\sigma$ is a \emph{curriculum}. The allowed curricula form a finite, prefix-closed \emph{training tree} $\Sigma$, whose \emph{root} is the empty prefix $\varnothing$. The \emph{full tree} $\Sigma_T$, called the \emph{one-step tree} when $T=1$, contains all sequences of length at most the \emph{horizon} $T$. From an initialization $q$, the \emph{training response} $F_q(\sigma,j)$ is the prediction at $x_j$ after training along $\sigma$.

\begin{figure}[ht]
\centering
\begin{tikzpicture}[x=1cm,y=.86cm,font=\small,>=Stealth]
\draw[thick] (.20,-.05) rectangle (1.5,1.25);
\fill (.85,.60) circle(1.6pt) node[left] {$\theta$};
\fill (1.06,.80) circle(1.6pt) node[right] {$\vartheta$};
\node at (.85,-.30) {$B_\infty(\theta,\zeta)$};
\node[align=center] at (2.72,.58) {Sender\\chooses $\vartheta$};
\draw[->,thick] (3.53,.63)--(5.72,.63) node[midway,above]{one message};
\node[align=center] at (6.74,.60) {Receiver\\reports at $x_j$};
\draw[->] (8.08,.62)--(7.80,.62);
\coordinate (r) at (8.32,.62);
\draw (r)--(8.95,1.00)--(9.55,1.24) (8.95,1.00)--(9.55,.84)
      (r)--(8.95,.24)--(9.55,.44) (8.95,.24)--(9.55,.01);
\foreach \a/\b in {8.32/.62,8.95/1,8.95/.24,9.55/1.24,9.55/.84,9.55/.44,9.55/.01}
  \fill (\a,\b) circle(1.2pt);
\node[above] at (8.57,.84) {$\taskA$}; \node[below] at (8.57,.45) {$\taskB$};
\draw (9.55,.84) circle(3pt); \node[right] at (9.69,.84) {$\sigma$};
\node at (8.96,-.24) {query $(\sigma,j)$};
\end{tikzpicture}
\caption{The coding game. For $\theta\in\mathcal M$, the sender picks one $\vartheta\in B_\infty(\theta,\zeta)$ and sends one message; the receiver approximates $F_\vartheta(\sigma,j)$ for all $\sigma\in\Sigma$ and $x_j$.}\label{fig:encoding}
\end{figure}
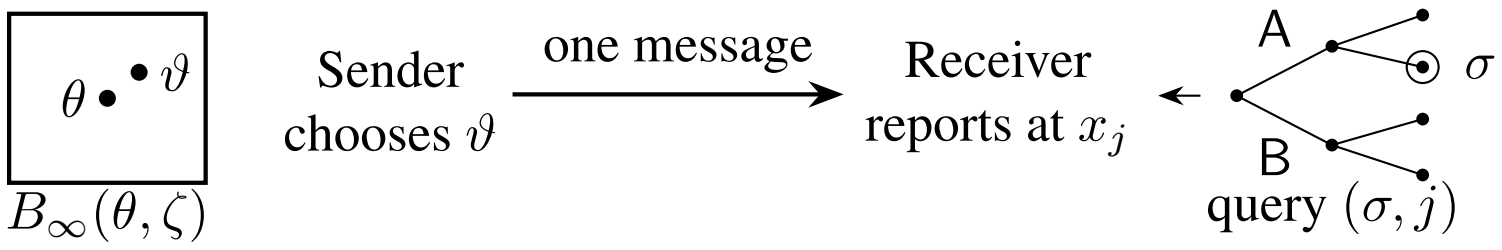

Fix a \emph{witness radius} $\zeta\ge 0$. For $\theta\in\mathcal M$, a \emph{real witness} is any $\vartheta$ in the \emph{member ball} $B_\infty(\theta,\zeta)$, possibly outside $\mathcal M$. Before learning which branch of $\Sigma$ will be queried, the sender picks one real witness and sends one message $\Enc(\theta)$ (Figure~\ref{fig:encoding}). The receiver knows $\mathcal M$, $\Sigma$, and the update rule. For every $(\sigma,j)\in\Sigma\times\{1,\ldots,n\}$ it outputs a deterministic report $\Dec(\Enc(\theta),\sigma,j)$. At tolerance $\varepsilon\ge 0$, the code is correct if
\begin{equation}\label{eq:code-correctness}
 \forall\theta\in\mathcal M\quad\exists\vartheta\in B_\infty(\theta,\zeta)
 \quad\forall\sigma\in\Sigma,\ j\le n:\quad
 \big|\Dec(\Enc(\theta),\sigma,j)-F_\vartheta(\sigma,j)\big|\le\varepsilon .
\end{equation}
The sender thus commits to one witness for all prefixes and inputs. The \emph{member bits} are the minimum of $\lceil\log_2|\mathrm{Im}(\Enc)|\rceil$ over correct codes, or $+\infty$ without a finite code. The appendix writes them $\bits_{\Sigma}(\varepsilon)$. A code that is correct at $\varepsilon=0$ gives \emph{exact replay}.

At $\zeta=\varepsilon=0$, the member bits are the deterministic one-way communication complexity of evaluating $F_\theta(\sigma,j)$ when the sender holds $\theta$ and the receiver holds $(\sigma,j)$ \citep{baryossef2004oneway}. The minimum message count is then the number of distinct prediction tables $(\sigma,j)\mapsto F_\theta(\sigma,j)$, one per class of members with identical predictions on this tree \citepi{Q.}{wang2026fiber}.

\paragraph{Crossing units and grid witnesses.}
The \emph{activation pattern} of unit $i$ is $\pi^{(i)}=(\ind{w_i^\top x_j>0})_{j=1}^n$, and $(\pi)_j$ denotes the $j$-th entry of a pattern $\pi\in\{0,1\}^n$. From an initialization $q$, the \emph{crossing set} of $q$ collects its crossing units, the units whose pattern changes in some training step along $\Sigma$. For $\zeta>0$, a \emph{grid witness} of $\theta$ is any point of its member ball with all coordinates in $\zeta\mathbb Z$. The grid limits only the initialization; training is not rounded. Our upper bound (Theorem~\ref{thm:upper}) encodes a grid witness, while our lower bounds hold for every real witness. Truncating $\theta$ toward zero to $\zeta\mathbb Z$ gives one grid witness. The smallest $k$ allowed in Theorem~\ref{thm:upper} is the number of crossing units at the grid witness with the fewest of them, in the worst case over members. The appendix calls this number the \emph{minimum grid crossing count} $\chi_\star$. Theorem~\ref{thm:rank} instead counts crossings at the original members.

\paragraph{Strict separation.}
When $\zeta>0$, separating the original members is not enough, since the sender may pick any real witness and one report can lie within $\varepsilon$ of two values up to $2\varepsilon$ apart. Suppose instead that for two distinct members, every real witness of one and every real witness of the other have some common observation $(\sigma,j)$ at which their training responses differ by more than $2\varepsilon$. Then no message serves both, and $N_{\mathrm{sep}}$ pairwise strictly separated members need at least $\lceil\log_2 N_{\mathrm{sep}}\rceil$ bits (Appendix~\ref{app:budgets}).

Appendix Tables~\ref{tab:notation} and~\ref{tab:notation-lower} collect the notation.
\section{Exact predictions from crossing units and group moments}\label{sec:upper}

Split a grid witness's units into its crossing units and the rest. Grouping the rest by the pattern $\pi\in\{0,1\}^n$ that they keep throughout the tree gives the \emph{fixed-pattern groups}. Units in one fixed-pattern group share the same linear update at every step. So one $(d+1)\times(d+1)$ second-moment matrix per nonzero fixed pattern replays their contribution on every branch.

\begin{theorem}[Exact replay of a grid witness]\label{thm:upper}
Consider width-$m$ families $\mathcal M_m$ with fixed $n,d$ and any finite prefix-closed training tree. Let $\zeta>0$, let $W$ bound all initial member coordinates in magnitude, and suppose every member has a grid witness with at most $k$ crossing units on this tree. If $1+W/\zeta$ is polynomially bounded in $m$, then $O((1+k)\log_2 m)$ member bits suffice for exact replay. The message encodes at most $(d+1)k$ individual coordinates and at most $L_X(d+1)(d+2)/2$ moment entries, where $L_X\le 2^n-1$ counts the nonzero patterns on $X$ realizable by some $w\in\R^d$.
\end{theorem}

Theorem~\ref{thm:upper} counts crossings at the chosen grid witness, and the original member can have many more. In the family of Appendix~\ref{app:arrival}, built for a prescribed integer $0\le k\le m/2$, each original member crosses $\lfloor m/4\rfloor+k$ units, while its truncation toward zero crosses only $k$ of them, the fewest in its ball (Appendix~\ref{app:family-counts}). At fixed $d$, $L_X$ grows at most polynomially in $n$ (Appendix~\ref{app:mixed-replay}).

\paragraph{Why one second moment closes the dynamics.}
At any prefix, let $F_j$ be the whole network's current prediction at $x_j$ and let $\theta_i=(a_i,w_i)$ be the current weights of unit $i$. Consider a unit that starts a step on task $\ell$ in pattern $\pi$. Weighting the input vectors $x_j$ on which pattern $\pi$ is active by the residuals $y_{\ell,j}-F_j$ gives the \emph{pattern update vector} $g_\pi=(h/n)\sum_{j=1}^n(\pi)_j(y_{\ell,j}-F_j)x_j\in\R^d$. Every unit that starts the step in pattern $\pi$ obeys the same linear update \citep{maennel2018gradient}, whose matrix $A(g_\pi)$ depends only on $g_\pi$:
\begin{equation}\label{eq:pattern-linear-step}
 \theta_i^+=A(g_\pi)\theta_i=(a_i+w_i^\top g_\pi,\;w_i+a_i g_\pi).
\end{equation}
Let $\mathcal I$ be a set of units that share pattern $\pi$ at the start of the step. Its normalized second moment is $M_{\mathcal I}=m^{-1}\sum_{i\in \mathcal I}\theta_i\theta_i^\top$, and the off-diagonal block $\Omega_{\mathcal I}=m^{-1}\sum_{i\in \mathcal I}a_iw_i$ is its \emph{mixed moment}. The set contributes $(\pi)_j x_j^\top \Omega_{\mathcal I}$ to the current prediction at $x_j$. Summing outer products after \eqref{eq:pattern-linear-step} gives the exact moment update
\begin{equation}\label{eq:pattern-moment-step}
 M_{\mathcal I}^+=A(g_\pi)\,M_{\mathcal I}\,A(g_\pi)^\top .
\end{equation}
Such closed evolution of outer products is classical for two-layer linear networks \citep{fukumizu1998effect,saxe2014exact}. Within-pattern dynamics appear in orthogonal-input gradient flow \citep{boursier2022gradient}. For univariate ReLU networks with biases, L.-J.~\citet{wang2026coarse} close gradient flow exactly with five moments per fixed pattern. Equation~\eqref{eq:pattern-moment-step} is such a closure for discrete steps and inputs of any dimension. We apply it to each ReLU pattern that stays fixed over a whole task tree and store crossing units separately. The diagonal blocks of $M_{\mathcal I}$ enter the next mixed moment through \eqref{eq:pattern-moment-step}. Every fixed-pattern group is thus closed once the predictions $F_j$ give the residuals, whereas mean-field theory tracks the empirical parameter distribution under gradient flow \citep{mei2018mean,chizat2018global} and the neural tangent hierarchy tracks NTK evolution for smooth networks through higher derivatives \citep{huang2020hierarchy}.

\paragraph{Encoding and replay.}
The sender inspects the tree from every grid witness in $B_\infty(\theta,\zeta)$ and picks one, $q$, with the fewest crossing units. The message lists $q_i/\zeta$ for its at most $k$ crossing units. For each realizable nonzero pattern $\pi$, it also lists the upper triangle of $\sum_{i\in \mathcal I_\pi}(q_i/\zeta)(q_i/\zeta)^\top$ over the fixed-pattern group $\mathcal I_\pi$. When $1+W/\zeta\le m^{O(1)}$, each listed integer is at most polynomial in $m$ and takes $O(\log_2 m)$ bits. To replay a branch, the receiver scales the stored matrices by $\zeta^2/m$ and sums the group and crossing-unit predictions to get the residuals. It then alternates \eqref{eq:pattern-linear-step} on crossing units, recomputing their patterns, with \eqref{eq:pattern-moment-step} on fixed-pattern groups (Appendix~\ref{app:mixed-replay}).
\section{How activation crossings reveal hidden bits}\label{sec:lower}

We now build matched families that attain the bound of Theorem~\ref{thm:upper}. In dimension $d\ge 2$, call a network \emph{in general position} when its input weights are nonzero and pairwise noncollinear. Among networks of the same width, the initial function and NTK on the whole domain identify such a network up to a permutation of its units (Appendix~\ref{app:identification}). So if two matched members train differently, neither is in general position: each has a zero input weight or two collinear input weights. Our families use collinear input weights. Along a ray, the initial function and NTK see only sums of weight products and squares, not how these sums split across units.

\begin{theorem}[Differences confined to the crossing units]\label{thm:lower}
Fix $0<h\le1/16$. There are positive constants $\kappa_h,c_h$ depending only on $h$. Consider $x=1$ with labels $+1,-1$, or $(e_1,e_2)$ with task labels $(1,-1),(-1,-1)$. For each sufficiently large $m$ and $2\le k\le m$, either setting admits a matched family with bounded initial coordinates and a full tree of horizon $T=O_h(\log_2 m)$. Any two members differ on exactly the same set $J$ of $k$ units. Every real witness within $\kappa_h/m$ of its member has crossing set $J$, and
\[
 \text{member bits on this tree}=\lceil\log_2|\mathcal M|\rceil=\Theta_h(k\log_2 m)
 \qquad (0<\zeta\le\kappa_h/m,\quad 0\le\varepsilon\le c_h k/m).
\]
\end{theorem}

Any predictor using only the initial $(f,K)$ thus errs by at least $c_h k/m$ on some member and branch, as it answers alike for two members over $2c_h k/m$ apart. The theorem needs $k\ge2$: when matched members differ in a single unit, one bit suffices on input $1$, where $f$ and $K$ fix an active unit's $a_iw_i$ and $a_i^2+w_i^2$, and none is needed on $(e_1,e_2)$ (Proposition~\ref{prop:single-variable-unit}). We sketch the proof on input $1$, where every $w_i$ is a number, and then lift it to two inputs.

\paragraph{The obstacle and the idea.}
Two members differ in how the sum of $(a_i+w_i)^2$ at initialization splits across a few units of $J$. Each step scales $a_i+w_i$ by the same factor in all active units, so the prediction depends on these squares only through their sum over the active units. We call this sum, divided by $m$, the moment of the active units. So the split shows only after one of the few units has become inactive. One unit contributes order $1/m$ to a moment, and the split takes about $\sqrt m$ equally spaced values. For the closest members, the moment of the rest then differs by order $1/(m\sqrt m)$. A witness can hide this difference. It moves each coordinate by up to $\kappa_h/m$, which shifts a moment by up to order $1/m$, $\sqrt m$ times more. Such shifts can dominate a comparison of two witnesses after one curriculum.

The proof therefore first compares each witness with itself. Two curricula leave the same units active, except one unit that is active after the first and inactive after the second. The two moments of a witness then differ by this unit's contribution alone. The shifts of all other units cancel, and the witness changes this one contribution by only order $1/m^2$. Subtracting across the two witnesses leaves the $1/(m\sqrt m)$ difference between their members. About $\sqrt m$ values keep it above the $1/m^2$ error. The proof then enlarges it twice. A unit becomes inactive at a sharp point of training, and curricula can be steered to end just short of such a point or just past it. In this way the $1/(m\sqrt m)$ difference is made to decide whether one further unit stays active, and the same comparison then gives that unit's whole contribution, of order $1/m$. Once $\kappa_h$ is small, a difference of order $1/m$ outweighs the witnesses' shifts. One more curriculum then leaves a group of order $k$ units of $J$ active in one witness and inactive in the other, and the two predictions end more than $2c_hk/m$ apart.

\paragraph{Half-coordinates, switch-off thresholds, and a worked triple.}
On input $1$, each unit has weights $(a_i,w_i)\in\R^2$. On task $\ell$, write $y_\ell\in\{+1,-1\}$ for its label and $F$ for the current prediction, and set $s=h(y_\ell-F)$, the \emph{residual factor}. By \eqref{eq:pattern-linear-step}, each active unit updates to $(a_i+sw_i,\,w_i+sa_i)$. The \emph{half-sum} $(a_i+w_i)/2$ and the \emph{half-difference} $(a_i-w_i)/2$ diagonalize this map: the step multiplies the first by $1+s$ and the second by $1-s$. In our construction $|F|\le1$ throughout, so $|s|\le 2h\le1/8$ and both factors stay positive.

From here on $u_i$ and $v_i$ denote the \emph{initial} half-sum and half-difference of unit $i$, and the accumulated multipliers $U$ and $V$ are the products of the factors $1+s$ and $1-s$ over the steps so far. While unit $i$ is active, its input weight is $u_i U-v_i V$. A unit with $u_i>v_i>0$ stays active until $V/U$ first reaches $u_i/v_i$. Then the unit has \emph{switched off} and stays fixed. With the shared \emph{depth} $z=\tfrac12\ln(V/U)$ and the unit's \emph{switch-off threshold} $z_i^*=\tfrac12\ln(u_i/v_i)$, unit $i$ switches off once $z\ge z_i^*$.

At initialization, a unit active on input $1$ has $a_iw_i=u_i^2-v_i^2$ and $a_i^2+w_i^2=2(u_i^2+v_i^2)$. Units with negative input weight are common to all members, so matching the initial function and NTK reduces to fixing $\sum u_i^2$ and $\sum v_i^2$. Take three units with thresholds $z_1^*<z_2^*<z_3^*$ whose ratios $v_i^2/u_i^2$ are equally spaced, for example $(3/4,1/2,1/4)$. Fix a scale $\lambda>0$. The two sums put two linear constraints on the three values $u_i^2/\lambda^2$, which leaves one free parameter. For the ratios above, the values $(1+\delta,\,1-2\delta,\,1+\delta)$ with $\delta\in(-1/4,1/4)$ have sum $3$ and weighted sum $\tfrac32$, so $f$ and $K$ match for every $\delta$. Once the maximum depth reached so far enters $(z_1^*,z_2^*)$, unit $1$ switches off while units $2$ and $3$ stay active. Write $P=m^{-1}\sum u_i^2/\lambda^2$ for the \emph{normalized initial half-sum moment}. The sum runs over the units still active, so training changes $P$ only by switching units off. The triple's contribution to $P$ then drops from $3/m$ to $(2-\delta)/m$, which depends on $\delta$.

The \emph{single-input digit family} of Appendix~\ref{app:blocks} repeats this triple. For $k\ge k_1(h)$, a constant fixed in Appendix~\ref{app:carrier}, it places $G=\Theta_h(k)$ independent triples inside $J$, with the ratios $v_i^2/u_i^2$ of their $3G$ units equally spaced. Let $N_m=\lfloor\sqrt m\rfloor$. Triple $j$ stores a digit $\omega_j\in\{0,\ldots,N_m-1\}$ through the offset $\omega_j/(8N_m)$ in place of $\delta$, which gives $N_m^G$ matched members and $\log_2|\mathcal M|=\Theta_h(k\log_2 m)$. Call the first unit of a triple its \emph{encoding unit}. Once it has switched off and the other two units stay active, adjacent digits change the triple's contribution to $P$ by the \emph{digit gap} $1/(8mN_m)$, of order $m^{-3/2}$ and so above the $O_h(m^{-2})$ error terms of the proof. For Stages~2 and~3 below, $J$ also holds one \emph{amplifier unit} and a \emph{readout group} of $\Theta(k)$ units sharing one threshold, the \emph{nominal readout threshold}. Theorem~\ref{thm:lower} uses this family for $k\ge k_1(h)$ and, for $2\le k<k_1(h)$, the \emph{paired construction}. Each of its $N_m$ members rotates the half-sums and half-differences of $\lfloor k/2\rfloor$ disjoint pairs in $J$ by one angle of its own, which keeps $\sum u_i^2$ and $\sum v_i^2$ and sets each pair's lower threshold.

So far two members differ only inside their triples or pairs. To make them differ at every unit of $J$, the construction ends with one rotation in $SO(k)$, close to the identity and common to all members. It keeps the Gram matrix of the columns $(a_i)_{i\in J}$ and $(w_i)_{i\in J}$, so $f$ and $K$ stay matched on the whole domain. It moves each member by less than a quarter of the witness radius proved before the rotation (Appendix~\ref{app:carrier}). The sketch below describes the digit family before this rotation.

\begin{figure}[b]
\centering
\begin{tikzpicture}[x=1cm,y=.72cm,font=\small,>=Stealth,scale=0.82,transform shape]
\node at (2.00,2.26) {Stage 1: encoding unit};
\node at (7.50,2.26) {Stage 2: amplifier unit};
\node at (13.30,2.26) {Stage 3: readout group};
\node[font=\scriptsize] at (2.00,1.86) {shared prefix};
\node[font=\scriptsize] at (7.50,1.86) {shared prefix};
\foreach \x/\lab in {2.00/1,7.50/2}{
 \draw (\x,1.68)--(\x-.58,1.42) (\x,1.68)--(\x+.58,1.42);
 \node at (\x-.58,1.17) {$E_\lab^-$};
 \node at (\x+.58,1.17) {$E_\lab^+$};}
\node[anchor=east] at (.85,.77) {Witness 1};
\node[anchor=east] at (.85,.24) {Witness 2};
\foreach \y in {.77,.24}{
 \fill (1.42,\y) circle (2.6pt); \draw[thick] (2.58,\y) circle (2.6pt);}
\fill (6.92,.77) circle (2.6pt); \draw[thick] (8.08,.77) circle (2.6pt);
\draw[thick] (6.92,.24) circle (2.6pt); \draw[thick] (8.08,.24) circle (2.6pt);
\draw[->] (3.25,.51)--(6.00,.51)
  node[midway,above=2pt,font=\scriptsize,align=center]{digit term survives,\\perturbation error $O_h(m^{-2})$}
  node[midway,below=2pt,font=\scriptsize]{keep $E_1^+$};
\draw[->] (8.80,.51)--(11.55,.51)
  node[midway,above=2pt,font=\scriptsize,align=center]{four-term diff.\\separates readout group}
  node[midway,below=2pt,font=\scriptsize]{keep $E_2^-$};
\node[font=\scriptsize] at (13.30,1.30) {one common continuation};
\node[anchor=east] at (13.00,.77) {all off};
\node[anchor=east] at (13.00,.24) {all on};
\foreach \x in {13.25,13.55,14.21} {
 \draw[thick] (\x,.77) circle (2.6pt); \fill (\x,.24) circle (2.6pt);}
\node at (13.88,.77) {$\cdots$}; \node at (13.88,.24) {$\cdots$};
\node[align=center,font=\scriptsize] at (2.00,-.78) {Stage-1 four-term difference\\magnitude at least order $m^{-3/2}$\\run: $1.25\times10^{-7}$};
\node[align=center,font=\scriptsize] at (7.50,-.78) {Stage-2 four-term difference\\at least $1/(2m)$\\run: $1.00\times10^{-4}$};
\node[align=center,font=\scriptsize] at (13.30,-.78) {prediction gap after $+1$ labels\\larger than $2c_h k/m$\\run: about $140\times2\varepsilon$};
\end{tikzpicture}
\caption{The three stages for witness 1 and witness 2: the two endings of Stages~1 and~2, the ending kept for the next stage, and the common continuation of Stage~3. Filled and open circles mark units active or switched off at the end of the stage. Below each stage: the quantity it controls, the proof's bound, and its value in the run of Figure~\ref{fig:three-stage-run} (Appendix~\ref{app:blocks}) with $m=10^4$ and $\varepsilon\approx1.49\times10^{-10}$, which also gives the circles and kept endings.}\label{fig:three-stage}
\vspace{-8pt}
\end{figure}
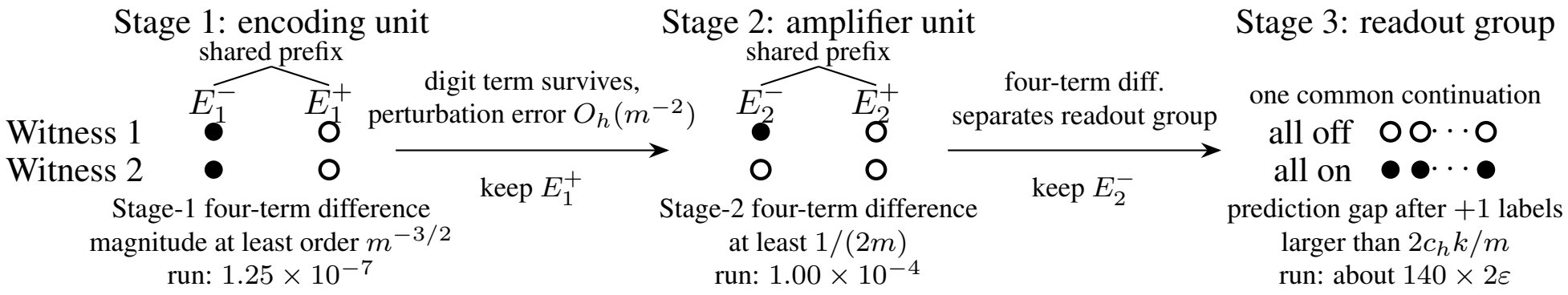

\paragraph{Reading a digit in three stages.}
Fix two members whose digits differ and one real witness of each, called witness 1 and witness 2. Stages~1 and~2 each consist of a shared prefix of labels followed by one of two candidate label sequences, the stage's \emph{endings}: $E_1^-$ and $E_1^+$ in Stage~1, $E_2^-$ and $E_2^+$ in Stage~2. The ending marked $-$ leaves the depth of witness 1 just below the threshold that the stage targets, and the one marked $+$ just above it. After each of these stages the proof \emph{keeps} one ending, and the next stage continues from it. After any common curriculum, write $\Delta P$ for the value of $P$ in witness 1 minus its value in witness 2. A stage's \emph{four-term difference} is $\Delta P$ after its $-$ ending minus $\Delta P$ after its $+$ ending. Stage~3 is one common continuation (Figure~\ref{fig:three-stage}).

\emph{Steering the depth.} A binary \emph{block choice} selects each label block of a stage from two orders of the same labels, for example $\mathtt{+-+-}$ or $\mathtt{++--}$ in Stage~1. Without feedback ($F=0$), a label $y$ multiplies $U$ by $1+hy$ and $V$ by $1-hy$. These factors commute, so a block choice moves the depth at later block boundaries only through the feedback $F=\lambda^2(PU^2-QV^2)$, where $Q$ is defined like $P$ with $v_i$ in place of $u_i$. The proof tracks the \emph{smooth terminal depth}: the depth at the end of the stage, computed with $P$ and $Q$ held at their values at the start of the stage, and with $Q$ set to zero in Stages~2 and~3. There the term $QV^2$ is negligible: Stage~1 has enough blocks to bring $U$ and $V$ below $m^{-30}$, and Stages~2 and~3 each open with $+1$ labels that return $U$ to order one while $V$ stays $O_h(m^{-30})$. Switching a block from its first order to its second raises the smooth terminal depth through the feedback terms at that block, which scale with $U^2$. Without feedback each block multiplies $U^2$ by a fixed factor between $0.8$ and $1$, as $h\le1/16$. So to first order in the feedback the rises form a geometric sequence with this ratio, and for small $\lambda$ they are within $10\%$ of it.

Once the first blocks are fixed, this depth lies in the interval between its values with all later blocks in the first order and with all in the second. The two orders of the next block give two subintervals. The first order keeps the lower end of the interval, the second its upper end. The two lower ends differ by the rise of that block, and each subinterval is as long as the rises of all later blocks together. As the ratio exceeds $0.8$, a few consecutive rises already sum to more than the rise before them, even allowing for the $10\%$. So while more than a constant number of blocks, independent of $m$, remain, each subinterval is longer than the distance between the two lower ends, and the two overlap and cover the interval. The $O_h(\log_2 m)$ choices of a stage can therefore follow any target close to the thresholds that the stage aims at, to within $O_h(m^{-15})$ (Lemmas~\ref{lem:steer-depth} and~\ref{lem:reachable-thresholds}). The actual depth at the end of the stage, the \emph{terminal depth}, lies within $m^{-12}$ of the smooth one. Each stage reaches its largest depth at its end, so the terminal depth decides which units switch off.

\emph{Stage 1 isolates one unit.} Take a triple $j$ whose digit differs between the two members, $\omega_j$ in the member of witness 1 and $\omega_j'$ in that of witness 2. The endings $E_1^-$ and $E_1^+$ bracket the threshold of the triple's encoding unit. In both witnesses this unit stays active under $E_1^-$ and switches off under $E_1^+$, while every other unit has the same status under both endings. So in each witness, $P$ after $E_1^-$ minus $P$ after $E_1^+$ is the encoding unit's contribution. The Stage-1 four-term difference is therefore $(\omega_j-\omega_j')/(8mN_m)+O_h(m^{-2})$, and its leading term is a nonzero integer multiple of the digit gap.

\emph{Stage 2 turns the moment gap into a depth gap.} The amplifier unit's threshold can differ between the two witnesses by order $1/m$, far more than the digit gap. Fix the block choices after the shared prefix of Stage~2. The \emph{margin} of a witness is its smooth terminal depth minus its own amplifier threshold, and the \emph{margin difference} is the margin of witness 1 minus that of witness 2. The two thresholds enter the margin difference in the same way after either Stage-1 ending, so they cancel in its value after $E_1^-$ minus its value after $E_1^+$. Up to $O_h(m^{-2})$, this difference is the Stage-1 four-term difference times the derivative of the smooth terminal depth in $P$ at the start of Stage~2, which is at least of order $\lambda^2$ (Lemma~\ref{lem:separate-readout-group}). So the two values differ by at least order $m^{-3/2}$, and one of them is at least half that large in absolute value. The proof keeps the ending that gives it. Stage~2 has yet to choose its two endings, which change these block choices and move the depths of both witnesses. What must keep its sign is the margin difference. The shared prefix is so long that the choices after it move that depth by only order $1/m$, and this move has slope of only order $1/m$ in $P$, $\ln U$ and $\ln V$ at the start of Stage~2. In these three quantities the witnesses start within order $1/m$ of each other, so the move differs between them by only $O_h(m^{-2})$. Any other choices change the margin difference by at most that much, which keeps its sign and order.

\emph{Stages 2 and 3 amplify.} After the kept Stage-1 ending, the endings $E_2^-$ and $E_2^+$ aim witness 1 a quarter of the guaranteed margin difference below and above its amplifier threshold. Witness 2 then stays on one side of its own threshold under both. So the amplifier unit switches off between $E_2^-$ and $E_2^+$ in witness 1 only, and the Stage-2 four-term difference is this unit's contribution, about $1/m$ and at least $1/(2m)$. Stage~3 repeats the argument of Stage~2 with this larger difference and the nominal readout threshold as target. After the kept Stage-2 ending, the Stage-3 terminal depths of the two witnesses differ by at least a constant times $1/m$ with a fixed sign, more than the shifts of the readout thresholds once $\kappa_h$ is small. One common continuation then puts them on opposite sides of all readout thresholds, so exactly one witness keeps its readout group active and the two values of $P$ differ by order $k/m$. A final run of $+1$ labels turns this into a prediction gap larger than $2c_h k/m$ on input $1$ (Appendices~\ref{app:blocks} and~\ref{app:carrier}).

\paragraph{Two orthonormal inputs.}
The family of Theorem~\ref{thm:lower} on $(e_1,e_2)$ is built from single-input members at step coefficient $h/2$. Every unit of $J$ has input weight $w_i=b_i(1,\rho_{\mathrm{in}})$ with a small $\rho_{\mathrm{in}}>0$. Matching on the whole plane requires $\sum_J a_ib_i$, $\sum_J a_i^2$, and $\sum_J b_i^2$ each to agree across members, where a single input needs only the first sum and the sum of the other two. The paired construction makes all three common. In the digit family one combination varies: the proof keeps the fullest bin of its values and shifts one triple's offset in each kept member to equalize it, leaving $2^{\Theta_h(k\log_2 m)}$ members (Appendices~\ref{app:joint-active} and~\ref{app:carrier}). Each planar member is defined backwards: one step on task $\taskB$ sends its output weights and first input coordinates into the witness ball proved for its single-input member. On $J$ this step is one invertible linear map of the pairs $(a_i,b_i)$. It is common to all members, as its two residual factors are the unique solution of a fixed-point equation set by the common sums, whose map contracts $[-h,-h/2]^2$ into itself, so the planar members share their three sums too. A small enough planar witness radius makes the step send every real witness into that ball too. Either first task leaves every unit inactive on $e_2$, and training on $e_1$ then follows the single-input update at step coefficient $h/2$. So task $\taskB$ followed by the curriculum that separates the single-input witnesses separates the planar ones, with the gap read at $e_1$.
\section{Input rank and replay without crossings}\label{sec:rank}

When the original members never cross, a common $(f,K)$ on the training inputs guarantees zero bits for every family and task pair if and only if $\dim\operatorname{span}X\le 1$.

\begin{theorem}[Rank at most one, counting original members]\label{thm:rank}
Fix a finite training set $X$ in the unit ball and $h>0$. If $\dim\operatorname{span}X\le1$, consider any same-width family whose initial predictions agree on $X$ and whose initial NTKs agree on $X\times X$. If every original member has zero crossing units on the training tree, zero member bits suffice for exact replay, for any public tasks, finite prefix-closed tree and witness radius $\zeta\ge0$.
\end{theorem}

\begin{theorem}[Rank at least two, counting every real witness]\label{thm:rank-high}
Fix $h>0$. For every finite $X$ in the unit ball with $\dim\operatorname{span}X\ge2$ there exist two public tasks and constants $c,\kappa>0$ depending only on $h$ and $X$ (independent of width). For every sufficiently large $m$ there exists a family matching the initial function and NTK on their full domains that requires exactly $\lceil\log_2(1+\lfloor m/12\rfloor)\rceil$ bits on the one-step tree at $0\le\varepsilon\le c/m$ and $0\le\zeta\le\kappa/m$. Every real witness in every member ball has zero crossing units.
\end{theorem}

This family has two members whose predictions after one step differ by at least a positive constant independent of the width, so any deterministic rule using only their shared $(f,K)$ errs by at least half that much on one of them (Appendix~\ref{app:zero-rank}).

\paragraph{One crossing-free step and the rank-one closure.}
As in Section~\ref{sec:upper}, before a step on task $\ell$ let $(a_i,w_i)$ be the current weights of unit $i$, $F_j$ the current prediction at $x_j$, and $g_\pi$ the pattern update vector. For each pattern $\pi$, let $\Omega_\pi=m^{-1}\sum_{i:\pi^{(i)}=\pi}a_iw_i$ be the mixed moment of all units that start the step in $\pi$. Expanding \eqref{eq:pattern-linear-step} and summing over the patterns active at $x_j$ gives the crossing-free one-step prediction (Appendix~\ref{app:zero-rank}):
\begin{equation}\label{eq:one-step-main}
 F_j^+ = F_j
 + \frac{h}{n}\sum_{j'=1}^n mK(x_j,x_{j'})\,(y_{\ell,j'}-F_{j'})
 + \sum_{\pi:\,(\pi)_j=1} (x_j^\top g_\pi)\,(g_\pi^\top \Omega_\pi).
\end{equation}
Here $K$ is the NTK at these weights. If predictions on $X$ and NTKs on $X^2$ match, only the third term can separate two networks.

If $\dim\operatorname{span}X\le 1$, write $x_j=\alpha_j e$ with $\|e\|_2=1$. Zero inputs predict zero, and the others split into two rays, $X_\pm=\{x_j:\pm\alpha_j>0\}$. On each occupied ray, prediction and moment recursion depend only on $f_\pm=m^{-1}\sum a_i w_i^\top e$ and $H_\pm=m^{-1}\sum(a_i^2+(w_i^\top e)^2)$, both summed over the units active there. Any $x_j\in X_\pm$ gives these two numbers through $F_j=\alpha_j f_\pm$ and $mK(x_j,x_j)=\alpha_j^2 H_\pm$. With $s_\pm=(h/n)\sum_{x_{j'}\in X_\pm}(y_{\ell,j'}-F_{j'})\alpha_{j'}$, a crossing-free step maps $(f_\pm,H_\pm)$ to $\big((1+s_\pm^2)f_\pm+s_\pm H_\pm,\,(1+s_\pm^2)H_\pm+4s_\pm f_\pm\big)$. By induction, all such members agree on every branch, so each serves as its own witness for every $\zeta\ge 0$ (Theorem~\ref{thm:rank}).

\paragraph{Transferring mixed moment when $\dim\operatorname{span}X\ge 2$.}
Take first $X=(e_1,e_2)$ and a step on a task $\taskA$ whose residual factor, $h/2$ times the residual before the step, is the same small $s>0$ at both inputs. Consider two networks without crossings in this step that match $f$ on $X$ and $K$ on $X^2$, and let $\Delta\Omega_\pi$ be the difference of their mixed moments at the start of the step. Suppose that on the two patterns active at $e_1$ these differences are opposite, $\Delta\Omega_{(1,1)}=-\Delta\Omega_{(1,0)}$, so that mixed moment has moved from pattern $(1,0)$ to pattern $(1,1)$. By \eqref{eq:one-step-main}, with $g_{(1,0)}=se_1$ and $g_{(1,1)}=s(e_1+e_2)$, their predictions at $e_1$ after the step differ by $s^2\,e_2^\top\Delta\Omega_{(1,1)}$.

{\setlength{\intextsep}{0pt}%
\begin{wrapfigure}[14]{r}{0.32\textwidth}
\centering
\begin{tikzpicture}[x=20pt,y=20pt,font=\footnotesize,
    every node/.style={inner sep=0pt},>=Stealth]
  \colorlet{active}{teal!55!blue!70!black}
  \fill[active!15] (0,-2.1) rectangle (4.35,2.1);
  \draw[->] (-2.55,0) -- (2,0) node[right=2pt] {$e_1$};
  \draw[->] (0,-2.1) -- (0,2.1) node[below left=4pt] {$e_2$};
  \node at (-1.65, 1.65) {$(0,1)$};
  \node at (-1.65,-1.65) {$(0,0)$};
  \node[active] at (1, 1.65) {$(1,1)$};
  \node[active] at (1,-1.65) {$(1,0)$};
  \foreach \i/\x/\y in {1/1/-1,2/1/1,3/1.5/-.5}{
    \draw[black!65] (0,0) -- (-\x,{-\y});
    \fill (-\x,{-\y}) circle (1.7pt) node[left=4pt] {$-p_\i$};
    \draw[active,semithick] (0,0) -- (\x,\y);
    \fill[active] (\x,\y) circle (1.7pt) node[right=4pt] {$p_\i$};
  }
  \node[active,align=center] at (3.1, 1.38)
    {$m\Delta\Omega_{(1,1)}$\\$=+\psi p_2/2$};
  \node[active,align=center] at (3.1,-1.38)
    {$m\Delta\Omega_{(1,0)}$\\$=-\psi p_2/2$};
  \draw[active,very thick,-{Stealth[length=5pt]}] (3.1,-.65) -- (3.1,.65);
\end{tikzpicture}
\let\normalsize\footnotesize
\caption{\raggedright Each dot marks the two units at one input weight $\pm s_0p_i$. Raising the group parameter from $0$ to $\psi$ shifts mixed moment between the shaded patterns, both active at $e_1$, and leaves $f$ and $K$ fixed.}
\label{fig:twelve-unit}
\end{wrapfigure}
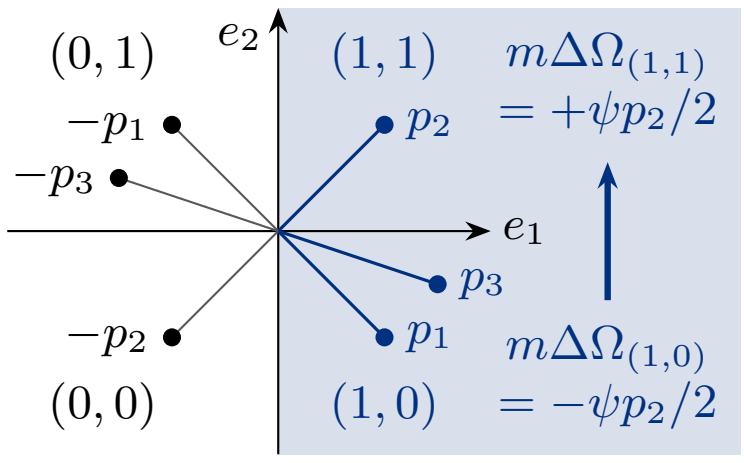
A \emph{twelve-unit group} makes such a shift while keeping $f$ and $K$ on the whole domain. It uses three directions (Figure~\ref{fig:twelve-unit}), $p_1=e_1-e_2$ and $p_3=p_1+\tfrac12 p_2$ with pattern $(1,0)$ and $p_2=e_1+e_2$ with pattern $(1,1)$, so that $p_1+\tfrac12p_2-p_3=0$. The twelve units are two units at each of the six input weights $\pm s_0p_i$, with $s_0>0$ fixed. Write $(d_1,d_2,d_3)=(1,\tfrac12,-1)$. A group parameter $\psi\in[0,\psi_0]$, with $\psi_0$ small, changes the summed output weight of the pair at $s_0p_i$ by $\psi d_i/s_0$ and that of the pair at $-s_0p_i$ by $-\psi d_i/s_0$, keeping each pair's sum of squares, hence $K$. Summed over a pair, output weight times input weight then changes by $\psi d_ip_i$, which adds this vector to $m$ times the mixed moment of the pair's pattern. The pair at $s_0p_i$ changes $mf(x)$ by $\psi d_i(p_i^\top x)_+$ and the pair at $-s_0p_i$ by $-\psi d_i(-p_i^\top x)_+$. Since $(t)_+-(-t)_+=t$, the parameter changes $mf(x)$ by $\psi(p_1+\tfrac12p_2-p_3)^\top x=0$. The patterns active at $e_1$ are those of $p_1,p_2,p_3$, so the parameter changes $m\Omega_{(1,1)}$ by $\psi p_2/2$ and $m\Omega_{(1,0)}$ by $\psi(p_1-p_3)=-\psi p_2/2$. For small $s$ the step is crossing-free, and increasing one group parameter from $0$ to $\psi$ changes the post-step prediction at $e_1$ by $s^2\psi/(2m)$ (Appendix~\ref{app:zero-rank}).\par}

For general $X$, a group of the same form is built on two linearly independent inputs $x,x'\in X$, and the labels of $\taskA$ are fixed independently of the width. Take $p_1$ active at $x$ and inactive at $x'$ and $p_2$ active at both. Each condition holds on a set of directions with nonempty interior, so take both off the hyperplane orthogonal to each nonzero training input. Then $p_3$, taken as $p_1$ plus a small positive multiple of $p_2$, keeps the pattern of $p_1$ on all of $X$. Raising one group parameter by $\psi$ again shifts the one-step prediction at $x$ by a coefficient times $\psi/m$. As $m\to\infty$ the coefficient tends to a positive multiple of $p_2^\top d_{x,x'}$, for a nonzero vector $d_{x,x'}$ that does not depend on $p_2$, so $p_2$ is also taken off the hyperplane orthogonal to $d_{x,x'}$ (Appendix~\ref{app:zero-rank}).

Pack $\lfloor m/12\rfloor$ groups and, when $12$ does not divide $m$, up to $11$ common extra units. Setting the first $0,1,\ldots,\lfloor m/12\rfloor$ group parameters to $\psi_0$ and the rest to $0$ gives $\lfloor m/12\rfloor+1$ matched members, with adjacent ones order $1/m$ apart after one step. At a small enough radius, no real witness crosses in this step, and each moves the predictions by $O(\zeta)$. So $\zeta\le\kappa/m$ keeps the gap above $2c/m$, which proves Theorem~\ref{thm:rank-high} for $h\le1/16$ and, by Section~\ref{sec:further}, for all $h>0$ (Appendix~\ref{app:zero-rank}).
\section{Fixed error, step coefficients, and general position}\label{sec:further}

\paragraph{Fixed error.}
Above a larger multiple of $k/m$ than the $c_hk/m$ of Theorem~\ref{thm:lower}, far fewer bits can suffice. Take input $1$ with labels $\pm1$, $0<h\le1/16$, and the full tree of any finite horizon. Suppose every member has one grid witness that, on its whole tree, crosses at most $k$ units, keeps all coordinates within a fixed $\coordbound\ge1$, and keeps all predictions nonnegative. Then for $0<\varepsilon\le1$ with $C_{\coordbound}k/m\le\varepsilon$, where $C_{\coordbound}$ depends only on $\coordbound$, $C_{\coordbound}[1+\log_2(1/\varepsilon)+\log_2(2+\ln(2+m\max\{1,\zeta^{-2}\}))]$ bits suffice (Theorem~\ref{thm:sparse}). At fixed $\varepsilon$ and $\zeta$ a fixed negative power of $m$, this is $O(\log_2\log_2 m)$ bits when $k=o(m)$. It is attained at some horizon for every fixed $0<\varepsilon<1/2$ and prescribed $k=o(m)$, by a matched family that meets these conditions (Appendix~\ref{app:arrival}).

\paragraph{Two tolerances of the same order.}
The constant in front of $k/m$ matters, not only the order. Take the single-input digit family with a fixed rational $k/m\in(0,1]$ and radius $\kappa_h/m$, on its full tree of horizon $O_h(\log_2 m)$. It needs $\Theta(m\log_2 m)$ bits at error $c_hk/m$. At error $C_{\coordbound}k/m$, $O(\log_2\log_2 m)$ bits suffice, by Theorem~\ref{thm:sparse} when $C_{\coordbound}k/m\le1$ and by reporting zero otherwise; the implied constants depend on $h$ and $k/m$ (Appendix~\ref{app:dichotomy}).

\paragraph{Every step coefficient.}
Fix $h>0$ and $0<Y\le1$ with $hY\le1/16$. Scaling all parameters by $\sqrt Y$ and the labels by $Y$ turns training at step coefficient $hY$ into training at $h$, with every parameter trajectory multiplied by $\sqrt Y$ and every prediction by $Y$. So the results for $h\le1/16$ hold at every $h>0$, with labels and errors times $Y$ and coordinate bounds and radius times $\sqrt Y$ (Appendix~\ref{app:scaling}).

\paragraph{Families in general position.}
In dimension $d\ge2$, exactly matched members that train differently cannot be in general position (Section~\ref{sec:lower}). \emph{Approximately matched} ones can be: their $f$ on the unit ball and $mK$ on its square are within order $\zeta$ and $\zeta+1/m$ of one \emph{reference member}'s. The member bits \eqref{eq:code-correctness} are counted as before, with the receiver knowing the public family and its reference member. The receiver is not told the original member's exact $f$ and $K$ on the whole domain, which in general position would identify the member (Appendix~\ref{app:identification}, after earlier results for $\tanh$ and ReLU networks: \citealp{sussmann1992uniqueness,rolnick2020reverse,stock2023embedding}). So the bits below are information beyond the reference member's $f$ and $K$, which each member matches approximately. On two orthonormal inputs with the labels of Theorem~\ref{thm:lower} and $0<h\le1/16$, for all large $m$, each $1\le k\le m$, and each prescribed radius $\zeta>0$ up to a small multiple of $1/m$, some family in general position has the same $k$ crossing units at every real witness and needs $\Theta_h(k\log_2 m)$ bits at error up to a small multiple of $k/m$ (Appendix~\ref{app:general-crossings}). For every finite $X$ in the unit ball with $\dim\operatorname{span}X\ge2$, $0<h\le1/16$, and $m\ge12$, Appendix~\ref{app:general-zero} gives two tasks and, for each prescribed $\zeta>0$ up to a small multiple of $1/m$, a family in general position, with no crossing at any real witness, that needs the bits of Theorem~\ref{thm:rank-high} in one step at error up to a small multiple of $1/m$. Its members share $f$ on $X$ and $K$ everywhere, and differ in $f$ on the unit ball by $O(\zeta)$.

\paragraph{Further results in the appendix.}
Appendix~\ref{app:further} states further results of three kinds. With a single crossing unit, some matched families whose members also differ in units that never cross need $\Theta_h(\log_2 m)$ bits at error up to a small multiple of $1/m$, whereas one bit suffices when a matched family varies in one unit alone (Section~\ref{sec:lower}). On one tree, each path crosses at most one unit while the whole tree needs $m-O(\log_2 m)$ bits at a polynomially small tolerance. Theorem~\ref{thm:lower} extends to $X=(1,t)$ with $0<t<1$ and labels $\pm(1,t)$ when $h(1+t^2)/2\le1/16$.
\section{Conclusion}\label{sec:conclusion}

Each ReLU unit acts as a switch that is on or off at each training input, and a crossing unit is a switch that flips during training. Beyond the initial function and NTK, predicting training needs at most order $\log_2 m$ bits per flipping switch plus order $\log_2 m$, and some families need that many. With no flips and inputs in the unit ball, no further bits are needed exactly when the training inputs lie on a line through the origin. So the initial function and NTK determine training up to a short message when few units cross, and the number of crossing units also bounds what a checkpoint must store to replay that training exactly. This upper bound is information-theoretic, not an efficient algorithm: our encoder searches each network's grid witnesses and simulates the whole tree. Even with no flips, a kernel model of fine-tuning can be off by a width-independent constant once the training inputs span at least two dimensions, while one second moment per activation pattern predicts such training exactly. Two questions are open. On two orthonormal inputs at fixed error, a family with two crossing units needs $\lfloor\log_2 m\rfloor$ bits at a finite horizon $T_m$ whose growth with $m$ is not determined (Appendix~\ref{app:two-fixed-balls}). The second is whether the upper bound must depend on $L_X$ for larger $n$ and $d$.

\clearpage
\bibliography{references}
\clearpage
\appendix
\counterwithin{theorem}{section}
\begin{table}[p]
\centering\footnotesize
\begin{tabular}{@{}>{\raggedright\arraybackslash}p{.2\linewidth}>{\raggedright\arraybackslash}p{.67\linewidth}>{\raggedright\arraybackslash}p{.07\linewidth}@{}}
\hline
Symbol & Meaning & Sec.\\
\hline
$m$, $n$, $d$ & Width, number of training inputs, input dimension & \S\ref{sec:setting}\\
$D=d+1$ & Number of coordinates per unit & \S\ref{app:budgets}\\
$X$, $\theta_i=(a_i,w_i)$ & Training inputs; output and input weights of unit $i$, initial in Section~\ref{sec:setting} and at the start of the step in Sections~\ref{sec:upper} and~\ref{sec:rank} & \S\ref{sec:setting}\\
$\mathcal M$, $\theta$ & Public family; original member (in Appendix~\ref{app:zero-rank} also the parameters at the start of a step) & \S\ref{sec:setting}\\
$f_\theta$, $K_\theta$, $mK_\theta$ & Initial function, NTK, and effective kernel of the member $\theta$. In Section~\ref{sec:rank}, $F_j$ and $mK$ without a subscript are the prediction at $x_j$ and the effective kernel at the weights at the start of the step & \S\ref{sec:setting}\\
$h$, $\mathcal L_\ell$, $y_\ell$ & Step coefficient (gradient step $hm$); loss and labels of task $\ell\in\{\taskA,\taskB\}$ & \S\ref{sec:setting}\\
$\Sigma$, $\Sigma_T$, $T$ & Training tree; full tree of horizon $T$ (one-step tree for $T=1$) & \S\ref{sec:setting}\\
$F_q(\sigma,j)$ & Training response: the prediction at $x_j$ after curriculum $\sigma$ from initialization $q$ & \S\ref{sec:setting}\\
$\zeta$, $\vartheta$, $q$ & Witness radius; real witness in the member ball $B_\infty(\theta,\zeta)$; any initialization, a grid witness in Theorem~\ref{thm:upper} & \S\ref{sec:setting}\\
$\varepsilon$, $N_{\mathrm{sep}}$ & Tolerance; number of strictly separated members & \S\ref{sec:setting}\\
$\bits_\Sigma(\varepsilon)$, $\bits_T(\varepsilon)$ & Member bits of Section~\ref{sec:setting} on the tree $\Sigma$; on the full tree $\Sigma_T$ & \S\ref{app:budgets}\\
$\pi^{(i)}$ & Activation pattern of unit $i$ & \S\ref{sec:setting}\\
$C^\cup(q)$, $\mathcal G_\theta$ & Crossing set of $q$; grid witnesses of $\theta$, the points of its member ball with all coordinates in $\zeta\mathbb Z$ & \S\ref{app:family-counts}\\
$\chi_\star$ & Number of crossing units of a grid witness with the fewest of them, worst case over members; the smallest $k$ allowed in Theorem~\ref{thm:upper} & \S\ref{app:family-counts}\\
$W$, $L_X$ & Bound on the original members' initial coordinates; number of realizable nonzero patterns & \S\ref{sec:upper}\\
$\coordbound$, $C_{\coordbound}$ & Bound on the chosen witness's coordinates along the whole tree; constant of the fixed-error bound & \S\ref{sec:further}\\
$Y$ & Label factor of the step-coefficient rescaling & \S\ref{sec:further}\\
$\mathcal I$, $\mathcal I_\pi$ & Set of units sharing a pattern; fixed-pattern group & \S\ref{sec:upper}\\
$M_{\mathcal I}$, $\Omega_{\mathcal I}$ & Second moment and mixed moment of a set of units & \S\ref{sec:upper}\\
$\Omega_\pi$ & Mixed moment of the units in pattern $\pi$ at the start of a step & \S\ref{sec:rank}\\
$g_\pi$, $A(g)$ & Pattern update vector; linear update of one pattern & \S\ref{sec:upper}\\
$c$, $\kappa$ & Error and radius constants of Theorem~\ref{thm:rank-high} & \S\ref{sec:rank}\\
$\kappa_{X,h}$, $c_{X,h}$ & Radius and absolute-error coefficients for the rank construction rescaled to step coefficient $h$ & \S\ref{app:zero-rank}\\
$X_\pm$, $f_\pm$, $H_\pm$, $s_\pm$ & Inputs on one ray when $\dim\operatorname{span}X\le1$; their two moments and residual factor & \S\ref{sec:rank}\\
$\Delta\Omega_\pi$ & Difference of two networks' mixed moments & \S\ref{sec:rank}\\
$\tau_{\mathrm{lab}}$ & Label amplitude of the rank construction; when $12\mid m$ in the construction of Appendix~\ref{app:zero-rank}, the residual factor $s$ of Section~\ref{sec:rank}'s $X=(e_1,e_2)$ example is $h\tau_{\mathrm{lab}}/2$ & \S\ref{app:zero-rank}\\
$p_i$ & Directions of a twelve-unit group, $i\in\{1,2,3\}$ & \S\ref{sec:rank}\\
$\psi$, $\psi_0$ & Parameter of a twelve-unit group and the upper endpoint of its range & \S\ref{sec:rank}\\
\hline
\end{tabular}
\caption{Notation of Sections~\ref{sec:setting}, \ref{sec:upper}, \ref{sec:rank}, and~\ref{sec:further}, with related notation from Appendices~\ref{app:budgets}, \ref{app:family-counts}, and~\ref{app:zero-rank}. In Tables~\ref{tab:notation} and~\ref{tab:notation-lower} the last column gives the section that explains each symbol. Further appendix symbols are defined where they appear.}\label{tab:notation}
\end{table}

\begin{table}[p]
\centering\footnotesize
\begin{tabular}{@{}>{\raggedright\arraybackslash}p{.2\linewidth}>{\raggedright\arraybackslash}p{.67\linewidth}>{\raggedright\arraybackslash}p{.07\linewidth}@{}}
\hline
Symbol & Meaning & Sec.\\
\hline
$J$, $k$ & Common set of crossing units in Theorem~\ref{thm:lower}; its size there, in Theorem~\ref{thm:upper} a bound on the crossing units of one grid witness of each member, and elsewhere a number of crossing units defined in place & \S\ref{sec:lower}\\
$\kappa_h$, $c_h$ & Radius and error constants of Theorem~\ref{thm:lower} & \S\ref{sec:lower}\\
$\kappa_{\mathrm{var}}$, $c_{\mathrm{var}}$ & Radius and absolute-error coefficients for the scalar one-bit example in Proposition~\ref{prop:sc-one-var} & \S\ref{app:scaling-results}\\
$\kappa_{\mathrm{mom}}$ & Radius coefficient for the scalar members with three common moments in Lemma~\ref{lem:three-scalar-moments} & \S\ref{app:joint-active}\\
$\kappa_{\mathrm{sc}}$ & Radius coefficient for the scalar family with a common background in Proposition~\ref{prop:carrier-scalar} & \S\ref{app:carrier}\\
$s$ & Residual factor: $h(y_\ell-F)$ on one input, and $h/2$ times the common residual in Section~\ref{sec:rank}'s $X=(e_1,e_2)$ example & \S\ref{sec:lower}\\
$u_i$, $v_i$ & Initial half-sum $(a_i+w_i)/2$ and half-difference $(a_i-w_i)/2$ of unit $i$ & \S\ref{sec:lower}\\
$U$, $V$ & Accumulated multipliers & \S\ref{sec:lower}\\
$U^0$, $V^0$ & Zero-feedback values of $U$ and $V$ & \S\ref{app:blocks}\\
$\mathbf x$, $X_{\boldsymbol\xi}$, $Z_{\boldsymbol\xi}$ & Log deviations $(\ln(U/U^0),\ln(V/V^0))$, their smooth endpoint for block choices $\boldsymbol\xi$, and the depth at that endpoint & \S\ref{app:blocks}\\
$\mathcal E_t$ & Sum $(U_t^0)^2+(V_t^0)^2$ of the squared reference multipliers after $t$ labels & \S\ref{app:blocks}\\
$z$, $z_i^*$ & Depth; switch-off threshold of unit $i$ & \S\ref{sec:lower}\\
$\zeta_0$, $n_{\mathrm{th}}$, $\gamma_h$ & Construction grid spacing, number of thresholds $\lfloor m^{\gamma_h}\rfloor$, and its exponent at step coefficient $h$ & \S\ref{app:threshold-family}\\
$\gamma_{\tilde h}$, $s_{\tilde h}$ & Threshold exponent at normalized step coefficient $\tilde h=hY$ and a positive lower bound on the member root response before scaling & \S\ref{app:scaling-results}\\
$\lambda$, $P$ & Scale of the initial half-sums; normalized initial half-sum moment of the units still active & \S\ref{sec:lower}\\
$Q$ & Normalized initial half-difference moment of the units still active & \S\ref{app:blocks}\\
$\delta$, $G$, $N_m$, $\omega_j$, $\omega_j'$ & Free parameter of a triple; number of triples; number of digit values; digit of triple $j$; that digit in a second member & \S\ref{sec:lower}\\
$k_1(h)$ & Cutoff fixed in Appendix~\ref{app:carrier}: Theorem~\ref{thm:lower} uses the single-input digit family for $k\ge k_1(h)$ and the paired construction below it & \S\ref{sec:lower}\\
$k_0(h)$ & Appendix~\ref{app:blocks} constructs the single-input digit family for $k\ge k_0(h)$, and $k_1(h)\ge k_0(h)$ & \S\ref{app:blocks}\\
$N$ & Size of the readout group & \S\ref{app:blocks}\\
$b_i$, $\rho_{\mathrm{in}}$ & Each $i\in J$ has input weight $b_i>0$ times one shared vector, which is $1$ in the single-input construction and $(1,\rho_{\mathrm{in}})$ in the two-input construction & \S\ref{sec:lower}\\
$R$, $p$ & Final rotation of the units in $J$; the shared vector of their input weights & \S\ref{app:carrier}\\
$E_1^-$, $E_1^+$, $E_2^-$, $E_2^+$ & The two candidate endings of Stage~1 and of Stage~2 after a shared prefix. The ending marked $-$ leaves the depth of witness 1 just below the threshold that the stage targets, the one marked $+$ just above it. Stage~3 has one common continuation & \S\ref{sec:lower}\\
$\Delta P$ & Value of $P$ in witness 1 minus its value in witness 2 after a common curriculum. A stage's four-term difference is $\Delta P$ after its $-$ ending minus $\Delta P$ after its $+$ ending & \S\ref{sec:lower}\\
$P_r^\nu$ & Value of $P$ for witness $r$ after ending $\nu$ & \S\ref{app:blocks}\\
\hline
\end{tabular}
\caption{Notation of Section~\ref{sec:lower} and related scalar constructions in Appendices~\ref{app:blocks}, \ref{app:threshold-family}, \ref{app:joint-active}, \ref{app:carrier}, and~\ref{app:scaling-results}.}\label{tab:notation-lower}
\end{table}

\clearpage
\section{Encoding and counting}\label{app:storage}

\subsection{Residual-relative tolerance and persistent bits}\label{app:budgets}

The output scale $S_T=\sup_{\theta\in\mathcal M,\,\sigma\in\Sigma_T,\,j\le n}|F_\theta(\sigma,j)|$ measures the largest absolute prediction over the original members. Write $\bits_\Sigma(\varepsilon)$ for the member bits of Section~\ref{sec:setting} on the tree $\Sigma$ at witness radius $\zeta$ and tolerance $\varepsilon$, and $\bits_T(\varepsilon)$ for those on the full tree $\Sigma_T$.

In \eqref{eq:code-correctness} replace $\varepsilon$ by a radius $b_\vartheta(\sigma,j)$ for the same witness at every observation. A \emph{residual-relative tolerance} measures the report error after a task in units of its residual before that task. Given public $c_{\mathrm{res}},s_{\mathrm{res}}>0$, set
\[
 b_\vartheta(\varnothing,j)=c_{\mathrm{res}}s_{\mathrm{res}},\qquad
 b_\vartheta(\sigma\ell,j)=c_{\mathrm{res}}|F_\vartheta(\sigma,j)-y_{\ell,j}|.
\]
Write $\resbits_{\Sigma}(c_{\mathrm{res}};s_{\mathrm{res}})$ for the member bits under this tolerance, omitting $s_{\mathrm{res}}$ when the cost is independent of the root scale. A zero residual requires the exact response after the update.

A \emph{strict packing} of $N_{\mathrm{sep}}$ members needs at least $\lceil\log_2 N_{\mathrm{sep}}\rceil$ member bits. For any two distinct members and any two witnesses in their respective real balls, some common observation $(\sigma,j)$ must separate their responses by more than the sum of their tolerance radii. The observation may depend on both witnesses. For the witnesses of a correct code, disjoint report intervals at that observation force distinct messages. This is the separated-set argument for trajectories \citep{bowen1971entropy}.

An exact replay meets every such tolerance. The strict packings also transfer when the two pre-update residuals are bounded at the separating observations. Specifically, for a response gap greater than $2\Delta_{\mathrm{sep}}$ and residual magnitudes at most $R_{\mathrm{res}}>0$, take $c_{\mathrm{res}}\le\Delta_{\mathrm{sep}}/R_{\mathrm{res}}$.

For $2\le k<k_1(h)$ Lemma~\ref{lem:carrier-pairs} gives a gap $>2c_0k/m$ and $|u_i|,|v_i|\le2\lambda$ with $\lambda\le1/100$.
For $k\ge k_1(h)\ge k_0(h)$ use the digit family of Lemma~\ref{lem:small-scale} at $\lambda\le1/100$. Set $\zeta=\min\{\kappa,\lambda\}/(16m)$.
For $k_1(h)\le k\le m/2$ shift each background $(a_i,w_i)=(\lambda,\lambda)$ by $(-4\zeta,4\zeta)$. For $k>m/2$ keep $(\lambda,-\lambda)$.
Every witness in the resulting closed $\zeta$-balls lies within $5\zeta<\kappa/m$ of its original digit member. The lemma gives each witness pair from distinct members a terminal gap $>2ck/m$.
At the original digit members the finite-threshold units cross, so $0<v_i<u_i$. Their normalized root weights $u_i^2/\lambda^2$ are at most $9/8$ in \eqref{eq:fixed-triple} and equal one off the triples.
Thus $a_i^2+w_i^2=2(u_i^2+v_i^2)\le16\lambda^2$ at all original scalar members. Every witness $\vartheta$ has $\|\vartheta\|_2/\sqrt m\le4\lambda+O_h(1/m)<1$ for large $m$. Lemma~\ref{lem:scalar-cone} gives $|F|\le1$, so $R_{\mathrm{res}}=2$ suffices.
Proposition~\ref{prop:carrier-plane} gives the planar gap, bounded root coordinates and the scalar suffix energy bound on $e_1$ at step coefficient $h/2$.
Lemma~\ref{lem:carrier-rotation} allows a rotation moving each member by less than a quarter of its ball radius. Each half-radius ball then lies in the preceding ball.
A sufficiently small $h$-dependent multiple of $k/m$ for $c_{\mathrm{res}}$ gives the same member bits.

For scalar $k=1$ (Proposition~\ref{prop:single-variable-unit}), take $(1,1+h)$ and $(1+h,1)$ with $m-1$ copies of $(1,1+1/h+(1/h-h)/(m-1))$.
The two positive pairs share $aw$ and $a^2+w^2$, so the members match.
Both members predict $1+1/h$. On the positive label $s=-1$, so the variable contributions are $-h^2/m$ and zero, and the background contributes equally.
On the negative label both variable projections are $\le-h$. All common projections are $\ge1/h-2h>0$ on either label.
For $\zeta\le1/2$ all root units stay active, with coordinates bounded by $2+2/h$.
A perturbation of size $\zeta$ changes the products $aw$, their mean $F$, and $s=h(y_\ell-F)$ by $O_h(\zeta)$.
The bounded child coordinates $(a+sw,w+sa)$ obey the same estimate. The positive part is $1$-Lipschitz, so averaging the child contributions gives an $O_h(\zeta)$ error uniform in $m$.
For $\zeta\le\kappa_{\mathrm{var}}/m$ with $\kappa_{\mathrm{var}},c_{\mathrm{var}}>0$ small enough, the signs persist and the gap is at least $h^2/(2m)>2c_{\mathrm{var}}/m$.

With all pre-update residual magnitudes $\le R_{\mathrm{res}}$, the same witnesses meet absolute error $\varepsilon$ if $c_{\mathrm{res}}\max\{s_{\mathrm{res}},R_{\mathrm{res}}\}\le\varepsilon$.
At $T=1$ take $R_{\mathrm{res}}=1+(1+2/h+\zeta)^2$. The pair's one-bit index is optimal at $\varepsilon=c_{\mathrm{var}}/m$.
The coordinate bound in Proposition~\ref{prop:two-crossings-fixed} gives $R_{\mathrm{res}}=1+\coordbound^2$ for its fixed-error lower bound of $\lfloor\log_2 m\rfloor$ bits.
With $R_{\mathrm{res}}=2$ by Lemma~\ref{lem:arrival-crossings}, Theorem~\ref{thm:sparse-lower} gives $\Omega(\log_2\log_2 m)$ bits.
To transfer an absolute-error \emph{upper} bound at $\varepsilon$, it suffices that the selected witnesses have all pre-update residual magnitudes at least $r>0$ and $\varepsilon\le c_{\mathrm{res}}\min\{r,s_{\mathrm{res}}\}$. The hypotheses of the scalar fixed-error upper bound impose no such lower bound on residual magnitudes.

Count all states a code can carry between updates, including its possible initial states. The \emph{persistent bits} are the minimum, over correct codes, of the rounded-up binary logarithm of this count. For absolute and residual-relative tolerance, respectively,
\begin{equation}\label{eq:persistent-bits}
 \begin{aligned}
 \bits_\Sigma(\varepsilon)&\le M^\zeta_\Sigma(\varepsilon)
 \le \bits_\Sigma(\varepsilon)+\lceil\log_2|\Sigma|\rceil,\\
 \resbits_\Sigma(c_{\mathrm{res}};s_{\mathrm{res}})&\le M^{\zeta,\mathrm{res}}_\Sigma(c_{\mathrm{res}};s_{\mathrm{res}})
 \le \resbits_\Sigma(c_{\mathrm{res}};s_{\mathrm{res}})+\lceil\log_2|\Sigma|\rceil .
 \end{aligned}
\end{equation}
Every initial state is persistent. Conversely, the decoder can reproduce each report from the initial message and the current prefix. Each unit has $D=d+1$ coordinates. For $\zeta>0$, let $\hat\theta$ be $\theta$ truncated toward zero to $\zeta\mathbb Z$. If $W$ bounds the original coordinate magnitudes, storing all $mD$ coordinates of $\hat\theta$ costs at most $\lceil mD\log_2(2\lfloor W/\zeta\rfloor+1)\rceil$ bits and permits exact replay.
\subsection{Crossing counts for the lower-bound families}\label{app:family-counts}

Write $C^\cup(q)$ for the crossing set of Section~\ref{sec:setting} from initialization $q$ and $c(q)=|C^\cup(q)|$ for the number of distinct units that cross on the tree. For $\zeta>0$ let $\mathcal G_\theta=B_\infty(\theta,\zeta)\cap(\zeta\mathbb Z)^{mD}$. With $\hat\theta$ the truncation of $\theta$ toward zero, define
\[
 \chi_\star=\max_\theta\min_{q\in\mathcal G_\theta}c(q),\quad
 \chi=\max_\theta c(\hat\theta),\quad k_{\mathrm{c}}=\max_\theta c(\theta),\quad
 k_{\min}^{\mathbb R}=\max_\theta\min_{\vartheta\in B_\infty(\theta,\zeta)}c(\vartheta).
\]
Let $k_{\max}^{\mathbb R}$ denote the largest count over all the real balls. The crossing fraction of the rounded initializations is $\rho=\chi/m$. A bound $r_{\mathrm{w}}$ on all real witnesses means $k_{\max}^{\mathbb R}\le mr_{\mathrm{w}}$. For a coordinate bound $\coordbound$, call a grid witness admissible if at every prefix its coordinates have magnitude at most $\coordbound$ and its responses are nonnegative. Let $k_{\coordbound}$ be the family maximum of the minimum over admissible grid witnesses in each ball, with empty minimum $+\infty$. A bound $\rho_{\mathrm{g}}$ means each member admits one such witness with at most $m\rho_{\mathrm{g}}$ crossings. Let $\mathcal B$ be a coordinate box known to both parties and containing every $\hat\theta$. Restricting the witness initialization to $\mathcal G_\theta^0=\mathcal G_\theta\cap\mathcal B$ gives $\chi_{\star,0}=\max_{\theta\in\mathcal M}\min_{q\in\mathcal G_\theta^0}c(q)$. Set inclusion gives
\[
 k_{\min}^{\mathbb R}\le\chi_\star\le\chi_{\star,0}\le\chi\le k_{\max}^{\mathbb R}\le m,\qquad
 k_{\min}^{\mathbb R}\le k_{\mathrm{c}}\le k_{\max}^{\mathbb R},\qquad \chi_\star\le k_{\coordbound}.
\]

\paragraph{Whose crossings are counted.}
The upper bound holds with $k=\chi_\star$, counted at a grid witness. Theorem~\ref{thm:rank} counts crossings at the original members. In Appendix~\ref{app:arrival} each member crosses $\lfloor m/4\rfloor+k$ units. Its truncation attains the $k$ crossings forced in every real witness by a negative first label (Lemma~\ref{lem:arrival-crossings}).

\subsection{Further results: one crossing unit, crossings per path, and collinear inputs}\label{app:further}

With one crossing unit, the cost depends on what else varies. Take the labels of Theorem~\ref{thm:lower}, $0<h\le1/16$, and radius and error up to small multiples of $1/m$. Some matched families whose members all cross the same single unit, and also differ in units that never cross, need $\Theta_h(\log_2 m)$ bits (Lemma~\ref{lem:one-crossing-family} on input $1$, the proof of Proposition~\ref{prop:sc-one-crossing} on two orthonormal inputs). This is consistent with Theorem~\ref{thm:rank}, whose zero-bit conclusion on input $1$ assumes that no original member has a crossing unit. In the family on input $1$, the crossing unit switches off at a threshold that differs across members, so a first stage whose last step takes the depth between the two thresholds switches it off in one member only. If matched members differ only in one fixed unit, one bit suffices on input $1$ and zero on the orthonormal pair, at any horizon, radius, and error (Proposition~\ref{prop:single-variable-unit}).

In the family of Appendix~\ref{app:path-crossings}, each path crosses at most one unit, yet the whole tree needs $m-O(\log_2 m)$ bits at a polynomially small tolerance, so Theorem~\ref{thm:upper} must count over all branches. Theorem~\ref{thm:lower} extends to $X=(1,t)$ with $0<t<1$ and labels $\pm(1,t)$ when $h(1+t^2)/2\le1/16$ (Appendix~\ref{app:scaling-results}).
\section{Exact replay over a training tree}\label{app:upper}

\subsection{Exact replay of a minimum-crossing grid witness}\label{app:mixed-replay}

Let $W$ bound the initial member coordinates in magnitude. Use $\mathcal G_\theta$ or $\mathcal G_\theta^0$ from Appendix~\ref{app:family-counts}, with $\mathcal B=[-W,W]^{mD}$ for $\chi_{\star,0}$. Both sets are finite and contain $\hat\theta$. In each ball select the first minimizer in a fixed public order starting with the zero vector.

\begin{prop}[Exact replay of the selected witness]\label{prop:grid-replay}
Use $(k_{\mathrm{rep}},K_\zeta)=(\chi_\star,\lfloor W/\zeta\rfloor+1)$ on $\mathcal G_\theta$, or $(\chi_{\star,0},\lfloor W/\zeta\rfloor)$ on $\mathcal G_\theta^0$. Let $L_X$ be the number of realizable nonzero activation patterns on $X$. Put $Q_\zeta=(2K_\zeta+1)^D$, $D_X=L_XD(D+1)/2$. Both $\bits_\Sigma(\varepsilon)$ and $\resbits_\Sigma(c_{\mathrm{res}};s_{\mathrm{res}})$ are bounded by the cost of exact replay, which satisfies
\begin{equation}\label{eq:upper-exact}
 \begin{aligned} \bits_\Sigma(0)&\le\left\lceil\min\left\{m\log_2 Q_\zeta,\;
 D_X\log_2(2mK_\zeta^2+1)+\log_2\binom{Q_\zeta-1+k_{\mathrm{rep}}}{k_{\mathrm{rep}}}\right\}\right\rceil
 \\ &\le\left\lceil D[L_X(D+1)+k_{\mathrm{rep}}]\log_2(1+2mK_\zeta)\right\rceil .\end{aligned}
\end{equation}
\end{prop}
The hypothesis of Theorem~\ref{thm:upper} says that $\chi_\star\le k$. The last bound in \eqref{eq:upper-exact} is nondecreasing in $k_{\mathrm{rep}}$, so the case $k_{\mathrm{rep}}=\chi_\star$ gives the theorem's bound with $k$.
The hyperplanes $w^\top x_j=0$ with $x_j\ne0$ give a constant pattern on each relatively open face.
Adding a hyperplane splits each face it cuts into three. Their sections are distinct faces of the induced arrangement in dimension $d-1$, so the old count plus twice the induced count bounds the new total.
Starting from one face when $n=0$ or $d=0$, Pascal's identity gives $L_X\le\sum_{i=0}^d2^i\binom{n}{i}$, polynomial in $n$ at fixed $d$.
On a grid with $m^{\Theta(1)}$ levels per coordinate, the message beats listing all $m(d+1)$ coordinates when $L_X(d+2)+\chi_\star=o(m)$.

\begin{proof}
For unit $i$ starting the step in pattern $\pi$, the gradient of $a_i(w_i^\top x_j)_+$ with respect to $(a_i,w_i)$ is $(\pi)_j(w_i^\top x_j,a_i x_j)$. Summing with coefficients $(h/n)(y_{\ell,j}-F_j)$ gives the weight update in \eqref{eq:pattern-linear-step}. Summing the updated outer products over any set of units that start in $\pi$ gives \eqref{eq:pattern-moment-step}, even if some leave $\pi$ on that edge.

For each grid witness in the chosen set, compare the strict positive indicators at both ends of every tree edge. The selected grid witness $q$ has integer coordinates in $[-K_\zeta,K_\zeta]$ after division by $\zeta$. The crossing units have nonzero root parameters $q_i$. Store their vectors $q_i/\zeta$ as a multiset padded with zeros to length $k_{\mathrm{rep}}$. This gives the binomial coefficient in \eqref{eq:upper-exact}, since permuting units preserves every response. For each realizable nonzero $\pi$, store the upper triangle of $Z_\pi=\sum_{i\in\mathcal I_\pi}(q_i/\zeta)(q_i/\zeta)^\top$ over its fixed-pattern group $\mathcal I_\pi$.
Its entries are integers of magnitude at most $mK_\zeta^2$. The fixed-pattern group inactive on all inputs has zero output and zero gradient.

At the root set $M_{\pi,\mathrm{perm}}=\zeta^2Z_\pi/m$. At each visited prefix add the stored crossing units' responses to the fixed-pattern groups' contributions $(\pi)_j\tr(\Gamma(x_j)M_{\pi,\mathrm{perm}})/2$ at input $x_j$, where $\Gamma(x)$ is the symmetric matrix that maps $(a,w)$ to $(w^\top x,ax)$. This gives the response vector $F$ and hence the residuals $y_\ell-F$ for task $\ell$. Apply \eqref{eq:pattern-linear-step} to each crossing unit with its current pattern and \eqref{eq:pattern-moment-step} to each fixed-pattern group. Each fixed-pattern group keeps its pattern, and the decoder recomputes the crossing units' patterns after the update. Induction on the prefix therefore gives the true response of $q$ at every observation. If two initializations have equal second moments over all units of each root pattern, the same induction gives equal responses along each curriculum strictly before either network first crosses.

Storing all coordinates gives the first term. The second uses $D_X$ integer entries and the padded multiset. The last bound follows from $\binom{Q_\zeta-1+k_{\mathrm{rep}}}{k_{\mathrm{rep}}}\le Q_\zeta^{k_{\mathrm{rep}}}$ and $2mK_\zeta^2+1\le(1+2mK_\zeta)^2$. Selecting $\hat\theta$ directly gives the same bound with $k_{\mathrm{rep}}=\chi$ and $K_\zeta=\lfloor W/\zeta\rfloor$. When $W\le\zeta$ the zero initialization is feasible in every ball and costs zero bits.
\end{proof}

Fix $n,d$ and constants $A\ge1$, $b\ge0$. For every $m\ge2$ with $2K_\zeta+1\le A m^b$, \eqref{eq:upper-exact} gives $\bits_\Sigma(0)\le C(1+k_{\mathrm{rep}})\log_2 m$, where $C$ depends only on $n,d,A,b$.
\subsection{A gradient descent tree with at most one crossing unit per path}\label{app:path-crossings}

The union $C^\cup(q)$ of crossing sets over all curricula can contain every unit even when each curriculum crosses at most one. Take $m\ge2^{16}$, $n=d=2$, $x_1=(1,0)$, $x_2=(1,1)$ and $h=2$. Use the full tree of horizon $T=m$ on the two tasks. Set
\[
b_c=m^{-1},\qquad\lambda_c=m^{-3},\qquad s_c=g_c=m^{-16},\qquad\zeta=s_cg_c=m^{-32}.
\]
The label vectors are $(-\lambda_c,0)$ for $\taskA$ and $(-3b_c,b_c)$ for $\taskB$. Write $w_i=(w_{i1},w_{i2})$. In normalized coordinates we measure $a_i,w_{i1},w_{i2}$ in units of $s_c$. For $i\in\{0,\dots,m-1\}$ and $0\le t\le m$ let
\begin{equation}\label{eq:selection-root}
\begin{gathered}
\binom{\xi_t^{c}}{\eta_t^{c}}=\begin{pmatrix}1&-\lambda_c\\-\lambda_c&1\end{pmatrix}^{t-i}\binom{-\lambda_c/2}{1},\\
a_{i,t}=\frac{\xi_t^{c}+b_c\eta_t^{c}}{1-b_c^2},\qquad
w_{i1,t}=\frac{\eta_t^{c}+b_c\xi_t^{c}}{1-b_c^2},\qquad
w_{i2,*}=-1-\lambda_c^2/4,
\end{gathered}
\end{equation}
computed unit by unit, and let $\mathbf p_i$ be $(a_{i,0},w_{i1,0},w_{i2,*})$ rounded towards zero to $g_c\mathbb Z$. A multiplier vector $\mathbf r\in\{1,2\}^m$ gives the member with $\theta_i^0=s_cr_i\mathbf p_i$, which lies on the $\zeta$-grid. Group the multiplier vectors by the six upper triangular integers of $\sum_i(r_i\mathbf p_i/g_c)(r_i\mathbf p_i/g_c)^\top$, and let the public family $\mathcal M_m$ be the largest group, ties broken by the lexicographic order of the entries. For $\nu\in\R^2$ let $\mathsf R_c(\nu)(a_i,w_{i1},w_{i2})=(a_i+\nu_1w_{i1}+\nu_2w_{i2},\ w_{i1}+a_i\nu_1,\ w_{i2}+a_i\nu_2)$, $\nu_{\taskA}^c=(-\lambda_c,0)$, $\nu_{\taskB}^c=(-2b_c,b_c)$ and $\mathsf T_t=\mathsf R_c(\nu_{\taskB}^c)\mathsf R_c(\nu_{\taskA}^c)^t$.

\begin{lem}[At most one crossing unit along every curriculum]\label{lem:single-path}
Every member of $\mathcal M_m$ has the coordinate bound $W=1$. For every member and every witness within $\zeta$ of it, all units stay active at both inputs along pure $\taskA$. If the first $\taskB$ is step $t+1$, with $0\le t\le m-1$, exactly unit $t$ switches off at $x_2$, and afterwards the positive indicators at the two inputs can change only at this same unit. Thus the largest count along one path from a rounded initialization is $\chi_{\mathrm{path}}=1$, while the full-tree count is $\chi=\chi_\star=m$. For every such witness throughout the tree, each normalized coordinate has magnitude at most $K_c=4096$ and both predictions satisfy $|F_j|\le E_c=2K_c^2s_c^2$. At $\taskA^t\taskB$, the normalized coordinates of each unit $i$ differ from $r_i\mathsf T_t\mathbf p_i$ by at most $8g_c$ coordinatewise. Write $(a_i',w_{i1}',w_{i2}')=\mathsf T_t\mathbf p_i$. If $i=t$, then $a_i'\le-b_c/3$ and $w_{i1}'+w_{i2}'\le-\lambda_c^2/8$. If $i\ne t$, then $w_{i1}'+w_{i2}'>0$.
\end{lem}
\begin{proof}
For unit $i$ with normalized coordinates $\mathbf p=(a_i,w_{i1},w_{i2})$, the pre-activations at $x_1,x_2$ give $(\pi)_1=\ind{w_{i1}>0}$ and $(\pi)_2=\ind{w_{i1}+w_{i2}>0}$. The output is $s_c^2$ times the average contribution in normalized coordinates. With $r^{\rm lab}_j=y_j-F_j$ and $h/n=1$, the full gradient gives
\begin{equation}\label{eq:selection-step}
\nu=((\pi)_1r^{\rm lab}_1+(\pi)_2r^{\rm lab}_2,\ (\pi)_2r^{\rm lab}_2),\qquad \mathbf p^+=\mathsf R_c(\nu)\mathbf p .
\end{equation}
The comparison trajectory keeps both indicators equal to one and replaces $r^{\rm lab}_j$ by $y_j$. The two tasks give $\nu_{\taskA}^c$ and $\nu_{\taskB}^c$. Along pure $\taskA$, $w_{i2}$ is fixed and $(a_i,w_{i1})$ is multiplied by the matrix of \eqref{eq:selection-root}, so $\xi^{c}=a_i-b_cw_{i1}$ and $\eta^{c}=w_{i1}-b_ca_i$ follow the recursion of \eqref{eq:selection-root}, and the unrounded unit $i$ is $(a_{i,t},w_{i1,t},w_{i2,*})$ at time $t$. With $\mathsf N_c$ the matrix of \eqref{eq:selection-root}, $\|\mathsf N_c^{t'}-I\|_\infty\le(1-\lambda_c)^{-m}-1\le2m\lambda_c$ for $|t'|\le m$, from the expansion of $(I+(\mathsf N_c^{\pm1}-I))^{|t'|}$, $\|\mathsf N_c^{\pm1}-I\|_\infty\le\lambda_c/(1-\lambda_c)$ and $(1-\lambda_c)^m\ge1-m\lambda_c$. Hence $|\xi_t^{c}|\le3m\lambda_c\le b_c/8$, $|\eta_t^{c}-1|\le2m\lambda_c\le1/8$, and by \eqref{eq:selection-root} $b_c/2\le a_{i,t}\le2b_c$ and $3/4\le w_{i1,t}\le5/4$. At the root, every normalized member coordinate has magnitude at most $5/2$, so every original coordinate has magnitude at most $(5/2)s_c\le1$. Since $\eta_t^{c}>0$, $\xi_{t+1}^{c}=\xi_t^{c}-\lambda_c\eta_t^{c}$ decreases strictly, and $\eta_{t+1}^{c}=\eta_t^{c}-\lambda_c\xi_t^{c}$ has its unique minimum $\eta_i^{c}=1$. Its right neighbour is $1+\lambda_c^2/2$ since $\xi_i^{c}=-\lambda_c/2$. When $i\ge1$, its left neighbour is $1+\lambda_c^2/[2(1-\lambda_c^2)]$ since $\xi_{i-1}^{c}=\lambda_c/[2(1-\lambda_c^2)]>0$. Hence $\eta_t^{c}\ge1+\lambda_c^2/2$ for $t\ne i$. Along pure $\taskA$, $w_{i1,t}+w_{i2,*}=\eta_t^{c}-1-\lambda_c^2/4+b_ca_{i,t}\ge b_c^2/3$, and a following $\taskB$ gives the new second pre-activation $\eta_t^{c}-1-\lambda_c^2/4$, so
\begin{equation}\label{eq:selection-signs}
t=i\ \Longrightarrow\ w_{i1}^++w_{i2}^+=-\lambda_c^2/4,\qquad t\ne i\ \Longrightarrow\ w_{i1}^++w_{i2}^+\ge\lambda_c^2/4,
\end{equation}
with $a_i^+=a_{i,t}-2b_cw_{i1,t}+b_cw_{i2,*}\le-b_c/2$, $w_{i1}^+=w_{i1,t}-2b_ca_{i,t}\ge2/3$ and $w_{i2}^+=w_{i2,*}+b_ca_{i,t}\le-3/4$. Multiplying a unit by $r_i\in\{1,2\}$ keeps these margins.

For all these widths
\begin{equation}\label{eq:selection-margins}
3E_c<\lambda_c,\qquad3mE_cK_c\le g_c,\qquad32g_c<\lambda_c^2/16,\qquad48K_cg_c\le b_c\lambda_c^2/(32m).
\end{equation}
The ratios of the left to the right sides are $6K_c^2m^{-29}$, $6K_c^3m^{-15}$, $512m^{-10}$ and $1536K_cm^{-8}$, less than one at $m=2^{16}$ and decreasing in $m$. The normalized root coordinates of every witness are at most $5$. While all coordinates are at most $K_c$, $|F_j|\le E_c$, and the maximum absolute row sum of the matrix in \eqref{eq:selection-step} is at most $1+5b_c+3E_c\le1+6b_c$, whatever the indicators. The estimate $5(1+6/m)^m\le5\mathrm{e}^6<K_c$ gives $|F_j|\le E_c$ on all curricula up to $T=m$. On any stretch of pure $\taskA$ followed by at most one $\taskB$, the products of the linear maps have maximum absolute row sum at most $4$, since $(1+\lambda_c)^m\le(1-\lambda_c)^{-m}\le2$ and $1+3b_c\le2$. For every multiplier vector, the linear trajectories from the grid parameters $r_i\mathbf p_i$ and the unrounded $r_i(a_{i,0},w_{i1,0},w_{i2,*})$ therefore differ by at most $8g_c$ per coordinate. If both indicators equal one at the start of every executed step, a witness and the linear trajectory from the grid initialization differ in each coordinate by at most
\begin{equation}\label{eq:selection-error}
4(g_c+3mE_cK_c)\le8g_c .
\end{equation}
The root error is at most $g_c$, and replacing the residual coefficients $r^{\rm lab}_j$ by the labels adds at most $3E_cK_c$ per step to the coordinates. Multiplying every error by the later products of linear matrices and summing gives \eqref{eq:selection-error}. With multiplier one and the error $8g_c$ in one coordinate, \eqref{eq:selection-signs}, $a_i^+\le-b_c/2$ and \eqref{eq:selection-margins} give the stated bounds on $\mathsf T_t\mathbf p_i$. An actual witness differs from the unrounded linear trajectory by at most $16g_c$ in every coordinate and $32g_c$ in the second pre-activation, so at the root and after every step of pure $\taskA$ the positive margins $3/4$ and $b_c^2/3$ of the two pre-activations allow \eqref{eq:selection-error} in the next step, and induction covers the end of the first $\taskB$. By \eqref{eq:selection-signs}--\eqref{eq:selection-margins} exactly unit $t$ switches off at $x_2$ there, and all units have $a_i<0$, $w_{i1}>0$ and $w_{i2}<0$.

After the first $\taskB$, all other units keep both indicators positive. We prove this by preserving $a_i<0$, $w_{i1}>0$ and $w_{i2}<0$ for all units. If $a_i<0$ for every $i$, then $F_1,F_2\le0$ and both tasks have $r^{\rm lab}_2\ge0$. By $|F_j|\le E_c$ and \eqref{eq:selection-margins}, $r^{\rm lab}_1+2r^{\rm lab}_2\le y_1+2y_2+3E_c<0$. Since $0\le(w_{i1}+w_{i2})_+\le w_{i1}$, $a_i^+=a_i+r^{\rm lab}_1w_{i1}+r^{\rm lab}_2(w_{i1}+w_{i2})_+<a_i$, $w_{i1}^+=w_{i1}+a_i(r^{\rm lab}_1+(\pi)_2r^{\rm lab}_2)>w_{i1}$ and $w_{i2}^+=w_{i2}+a_i(\pi)_2r^{\rm lab}_2\le w_{i2}$, and $w_{i1}^++w_{i2}^+=w_{i1}+w_{i2}+a_i(r^{\rm lab}_1+2(\pi)_2r^{\rm lab}_2)>w_{i1}+w_{i2}$. So the first pre-activation stays positive, the second stays positive where it was positive, and only the unit that the first $\taskB$ switched off can cross again. Every $i$ is selected by the allowed curriculum $\taskA^i\taskB$, and a grid member truncated towards zero is itself, which gives the two counts.
\end{proof}

\begin{lem}[Linear member cost with at most one crossing unit per path]\label{lem:path-union-bits}
Take $\mathcal M_m$, all curricula of length at most $m$ and $\zeta=m^{-32}$. The initial parameters have the same initial outputs and NTK on $X$. Let $\Delta_c=s_c^2b_c\lambda_c^2/(8m)$, the absolute tolerance $\varepsilon=\Delta_c/8$ and the residual-relative coefficient $c_{\mathrm{res}}=\Delta_c/8$ with $s_{\mathrm{res}}=1$. Under both tolerances the member bits at witness radius $\zeta$ lie in
\begin{equation}\label{eq:path-union-bits}
\bigl[m-6\log_2(50m^{33}+1),\ m\bigr].
\end{equation}
So even with $d,n,X,h$ fixed, $W=1$ and $\chi_{\mathrm{path}}=1$, no bound $O((1+\chi_{\mathrm{path}})d\log_2(2+mW/\zeta))$ holds uniformly over public labels and tolerances. The labels and tolerances of this family depend on $m$.
\end{lem}
A path specified before encoding has an exact code with $O(\log_2 m)$ bits by \eqref{eq:upper-exact}.

\begin{proof}
For every multiplier vector, the bounds $a_{i,0}\le 2b_c$, $|w_{i1,0}|\le5/4$ from~\eqref{eq:selection-root} and $|w_{i2,*}|\le5/4$ give $\|r_i\mathbf p_i\|_\infty\le 5/2$ after truncation. Hence the six integers used to form the groups are at most $25m/g_c^2$ in absolute value, so there are at most $(50m^{33}+1)^6$ groups. The second coordinates of all $\mathbf p_i$ are positive, so different multiplier vectors give different members, and the largest group has at least $2^m/(50m^{33}+1)^6$ members. At the root every unit of a member is active at both inputs, so the output is a linear function of the root second moment summed over all units, and with root unit parameters $(a_i,w_i)$ the NTK at $x_j,x_{j'}$ is $m^{-2}\sum_i[(w_i^\top x_j)(w_i^\top x_{j'})+a_i^2x_j^\top x_{j'}]$. The sum of the outer products of the raw units is $s_c^2g_c^2$ times the stored integer matrix, so within a group the outputs and the kernels agree.

For two different multiplier vectors, choose a position $i_\star$ where they differ and observe $x_2$ after $\taskA^{i_\star}\taskB$. Write $(a_i',w_{i1}',w_{i2}')=\mathsf T_{i_\star}\mathbf p_i$. By linearity the grid unit $r_i\mathbf p_i$ ends at $r_i(a_i',w_{i1}',w_{i2}')$. The linear output at $x_2$ is $s_c^2m^{-1}\sum_i r_i^2a_i'(w_{i1}'+w_{i2}')$. It depends only on $\mathsf T_{i_\star}$ and the stored integer matrix, so both multiplier vectors give the same value. By Lemma~\ref{lem:single-path}, taking the positive part at $x_2$ removes only unit $i_\star$'s contribution. For $i=i_\star$ the lemma gives $-a_i'\ge b_c/3$ and $-(w_{i1}'+w_{i2}')\ge\lambda_c^2/8$, so the removed amounts of the two multiplier vectors differ by at least
\[
\frac{s_c^2}m(2^2-1^2)\frac{b_c}3\frac{\lambda_c^2}8=\Delta_c .
\]
The separation persists for any two witnesses in the two balls. Lemma~\ref{lem:single-path} bounds the normalized coordinate error by $8g_c$. The normalized witness coordinates have magnitude at most $K_c$, and those of the linear trajectory from the grid initialization have magnitude at most $2K_c$. With $|x_+-y_+|\le|x-y|$, averaging $a_i(w_{i1}+w_{i2})_+$ and multiplying by $s_c^2$, the actual output differs from the final ReLU output above by at most $48K_cg_cs_c^2\le\Delta_c/4$, by $1536K_cm^{-8}\le1$. So any two witnesses of the two balls differ by at least $\Delta_c/2$ at the end. The two absolute tolerances add up to $\Delta_c/4$, and the absolute residual at $x_2$ before the last step is at most $b_c+E_c\le1$, so the two residual-relative tolerances add up to at most $\Delta_c/4$ as well. The closed report intervals are disjoint, and two multiplier vectors cannot share an initial state, which gives the left side of \eqref{eq:path-union-bits}. Storing the $m$ bits of the multiplier vector and replaying the member exactly gives the right side.
\end{proof}
\subsection{Exact replay on a finite set by a compressed network}\label{app:compression}

Let $X'$ be a finite set of additional inputs at which predictions are required. The original and compressed networks both train on $X$.
Put $\mathcal X=X\cup X'$, $V_{\mathcal X}=\operatorname{span}\mathcal X$, $\rho_{\mathcal X}=\dim V_{\mathcal X}$, and let $P_{\mathcal X}$ be the orthogonal projection onto $V_{\mathcal X}$.
For a width-$m$ initialization $q$, let $C_{\mathcal X}(q)$ be the set of units whose strict positive indicator changes at some input in $\mathcal X$ on some allowed edge.
For nonzero $\pi$ on $\mathcal X$, let $\mathcal I_\pi$ be the fixed-pattern group of units outside $C_{\mathcal X}(q)$ with root pattern $\pi$, as in Section~\ref{sec:upper}.
Retain every unit in $C_{\mathcal X}(q)$. In each nonempty $\mathcal I_\pi$, preserve the sum of outer products of $(a_i,P_{\mathcal X}w_i)$ using selected units with positive coefficients $\lambda_i$.
Write $N_{\mathrm{occ}}(q)$ for the number of nonempty such groups and $b_{\mathcal X}=(\rho_{\mathcal X}+1)(\rho_{\mathcal X}+2)/2$.

\begin{lem}[Selection within a fixed pattern]\label{lem:compression-selection}
Let $q_{i,\mathcal X}(\sigma)=(a_i(\sigma),P_{\mathcal X} w_i(\sigma))$ for the original network at prefix $\sigma$.
In each nonempty $\mathcal I_\pi$, one can choose $1\le |J_\pi|\le b_{\mathcal X}$ original units and coefficients $\lambda_i>0$ such that simultaneously at all prefixes
\begin{equation}\label{eq:compression-selection}
 \sum_{i\in\mathcal I_\pi}q_{i,\mathcal X}(\sigma)q_{i,\mathcal X}(\sigma)^\top
   =\sum_{i\in J_\pi}\lambda_i q_{i,\mathcal X}(\sigma)q_{i,\mathcal X}(\sigma)^\top .
\end{equation}
\end{lem}
\begin{proof}
The symmetric operators on $\R\oplus V_{\mathcal X}$ form a vector space of dimension $b_{\mathcal X}$.
At the root the conic Carath\'eodory theorem gives the positive representation \citep{bayer2006proof}.
For the finite set here, start with all coefficients equal to one. If more than $b_{\mathcal X}$ remain, take a nonzero relation $\sum_i c_i q_{i,\mathcal X} q_{i,\mathcal X}^\top=0$ and orient it so that some $c_i>0$.
Replace all coefficients by $\lambda_i-tc_i$ with $t=\min_{c_i>0}\lambda_i/c_i$.
This keeps their sum of outer products fixed, leaves all coefficients nonnegative, and eliminates at least one unit. The original sum has positive trace since every unit in the group is active at some $x\in \mathcal X$. At least one coefficient survives.

On an edge for task $\ell$, put $g_\pi=(h/n)\sum_{j=1}^n(\pi)_j(y_{\ell,j}-F_j)x_j$, where $F$ is the original network's training response and $(\pi)_j=\pi(x_j)$.
Since $g_\pi\in V_{\mathcal X}$, projecting \eqref{eq:pattern-linear-step} gives $(a,p)^+=(a+p^\top g_\pi,p+ag_\pi)$ for $p=P_{\mathcal X}w$.
Thus every unit in $\mathcal I_\pi$ uses the restriction of $A(g_\pi)$ to $\R\oplus V_{\mathcal X}$.
Applying $S\mapsto A(g_\pi) S A(g_\pi)^\top$ to both sides of \eqref{eq:compression-selection} propagates the identity to the child. Induction covers the tree.
\end{proof}

Write $R_{\mathcal X}(q)=|C_{\mathcal X}(q)|+N_{\mathrm{occ}}(q)b_{\mathcal X}$.

\begin{prop}[Compressed replay]\label{prop:compression-network}
Positive multiples of selected original units give a network with the same prediction as $q$ at every $x\in \mathcal X$ and every allowed prefix. If $R_{\mathcal X}(q)>0$, its width satisfies
\[
 m'\le\min\{m,R_{\mathcal X}(q)\}.
\]
This network takes the usual gradient steps of size $hm'$ on $X$. If $R_{\mathcal X}(q)=0$, the minimum positive width is one.
\end{prop}
The crossing set for this width bound includes changes at the additional inputs $X'$, even though the loss uses only the training inputs $X$.

\begin{proof}
Retain each crossing unit with $\lambda_i=1$ and use Lemma~\ref{lem:compression-selection} in each nonempty fixed-pattern group with nonzero pattern.
For the resulting set $J_{\mathrm{keep}}$, take $m'=|J_{\mathrm{keep}}|$ and initialize the retained units at
\begin{equation}\label{eq:compression-units}
 q'_i=\alpha_i q_i,\qquad \alpha_i=\sqrt{m'\lambda_i/m}\quad(i\in J_{\mathrm{keep}}).
\end{equation}
Scale the entire original vector, including the component of $w_i$ perpendicular to $V_{\mathcal X}$.
If $R_{\mathcal X}(q)>0$ the selected set is nonempty and satisfies the claimed cardinality bound.

For $x\in \mathcal X$ put $g_x(a,w)=a(w^\top x)_+$. Let $S^{\mathcal X}_\pi$ denote the left side of \eqref{eq:compression-selection} at a prefix $\sigma$. Since $w^\top x=(P_{\mathcal X}w)^\top x$,
\[
 \sum_{i\in\mathcal I_\pi}g_x(q_i(\sigma))=\pi(x)\langle(1,0),S^{\mathcal X}_\pi(0,x)\rangle .
\]
Equation~\eqref{eq:compression-selection} gives the same sum from the selected units with coefficients $\lambda_i$.
The fixed-pattern group inactive on all of $\mathcal X$ contributes zero and every crossing unit is retained.
Since $g_x(\alpha_i q)=\alpha_i^2g_x(q)$, the candidate parameters $\alpha_i q_i(\sigma)$ have prediction
\[
 \frac{1}{m'}\sum_{i\in J_{\mathrm{keep}}}g_x(\alpha_i q_i(\sigma))
  =\frac{1}{m}\sum_{i\in J_{\mathrm{keep}}}\lambda_i g_x(q_i(\sigma))=F_q(\sigma,x).
\]
At the root these candidates are the compressed parameters.
If they are the parameters at $\sigma$, their training predictions agree with the original predictions at $X$, and so do the residuals for either next task.
Positive scaling preserves the current pattern. With pattern and residuals fixed, the update is linear in the retained unit's parameters $(a_i,w_i)$. The width in the step size cancels the inverse width in the output.
The compressed unit therefore reaches $\alpha_i q_i(\sigma\ell)$, even if its pattern changes at the child. This proves the induction.
If $R_{\mathcal X}(q)=0$, every unit is inactive on $\mathcal X$, hence stationary on $X$, and $q$ predicts zero on $\mathcal X$ at every prefix. Keep any one unit $i_0$ with coefficient $\lambda_{i_0}=1$. Then $m'=1$, and \eqref{eq:compression-units} gives $q'_{i_0}=q_{i_0}/\sqrt m$. This width-one network is inactive on $\mathcal X$, stays fixed under the steps of size $hm'=h$, and gives the same zero predictions at every prefix. Under a convention allowing an empty network of identically zero output this case also has a width-zero realization.
\end{proof}

\begin{appcor}[Width for grid witnesses]\label{cor:compression-grid}
Let $L_{\mathcal X}$ count the realizable nonzero patterns on $\mathcal X$. Put
$\chi_{\star,\mathcal X}=\max_\theta\min_{q\in\mathcal G_\theta}|C_{\mathcal X}(q)|$.
If $\mathcal X$ contains a nonzero input, each member admits a grid witness with exact replay on $\mathcal X$ at width at most $\min\{m,\chi_{\star,\mathcal X}+L_{\mathcal X}b_{\mathcal X}\}$.
\end{appcor}
The witness is an original-width grid point, while the selected positive multiples can have real coordinates off the grid.

\begin{proof}
Each finite grid ball contains the rounded initialization.
Choose a minimizer in public order before the curriculum is selected.
It has $|C_{\mathcal X}(q)|\le\chi_{\star,\mathcal X}$ and $N_{\mathrm{occ}}(q)\le L_{\mathcal X}$.
Proposition~\ref{prop:compression-network} gives the bound for $R_{\mathcal X}(q)>0$ and width one for $R_{\mathcal X}(q)=0$. This width fits the bound since $w=x$ realizes a nonzero pattern for nonzero $x\in \mathcal X$, giving $L_{\mathcal X}\ge1$.
For a public coordinate box $\mathcal B$ containing every rounded initialization, minimize $|C_{\mathcal X}(q)|$ anew over $q\in\mathcal G_\theta\cap\mathcal B$ in each ball. The width bound then uses $\max_\theta\min_{q\in\mathcal G_\theta\cap\mathcal B}|C_{\mathcal X}(q)|$ in place of $\chi_{\star,\mathcal X}$.
If $\mathcal X$ consists entirely of zeros, the prediction is identically zero. One unit suffices under the positive-width convention, and the empty network attains the displayed bound under the empty-network convention.
\end{proof}
\counterwithout{theorem}{section}
\counterwithin{theorem}{subsection}
\clearpage
\section{Lower bounds at fine accuracy}\label{app:fixed}

\paragraph{Proof roadmap for Theorem~\ref{thm:lower}.}
We separate the predictions of two scalar witnesses by steering the depth
through successive thresholds.

\begin{enumerate}
\setlength{\itemsep}{0pt}
\setlength{\parskip}{0pt}
\item \textbf{Choose a depth (Lemma~\ref{lem:steer-depth}).}

\item \textbf{Put thresholds within reach (Lemma~\ref{lem:reachable-thresholds}).}

\item \textbf{Keep the readout group active in just one witness (Lemma~\ref{lem:separate-readout-group}).}

\item \textbf{Read a prediction (Lemma~\ref{lem:small-scale}).}

\item \textbf{Fix the crossing set for every real witness (Lemmas~\ref{lem:scalar-cone}, \ref{lem:nine-negative-steps}, \ref{lem:carrier-pairs}, and Proposition~\ref{prop:carrier-scalar}).}

\item \textbf{Lift to two inputs (Lemma~\ref{lem:three-scalar-moments}, Proposition~\ref{prop:carrier-plane}, and Lemma~\ref{lem:carrier-rotation}).}
\end{enumerate}

\noindent\textbf{Order of choices} (Table~\ref{tab:carrier-order}).
\subsection{Reading a digit with three stages}\label{app:blocks}

Fix $x=1$, task labels $+1,-1$ for $\taskA,\taskB$, and step coefficient
$0<h\le1/16$. For the single-input digit family, Lemma~\ref{lem:small-scale}
separates witnesses in distinct members' sufficiently small balls by three
stages and a positive-label readout.

\paragraph{Choosing the depth by reordering labels.}
Let $u_i=(a_i+w_i)/2$, $v_i=(a_i-w_i)/2$ be unit $i$'s initial half-sum
and half-difference. Starting at one, $U,V$ accumulate $1+s,1-s$, respectively,
with $s=h(y_\ell-F)$ on task $\ell$. While $1\pm s>0$ and $i$ remains active,
its current half-sum and half-difference are $u_iU,v_iV$.
The reference multipliers $U^0,V^0$ set $F=0$. Define
\[
 \mathbf x=(\ln(U/U^0),\ln(V/V^0)),\qquad
 z=\tfrac12\ln(V/U)=z^0+(\mathbf x_2-\mathbf x_1)/2,\qquad
 \Delta_h=\operatorname{artanh}h .
\]
Here $z^0=\tfrac12\ln(V^0/U^0)$. The reference depth increases by $\Delta_h$ on $\taskB$
and decreases by $\Delta_h$ on $\taskA$. With positive multipliers, a unit
with $u_i>v_i>0$ switches off the first time $z\ge z_i^*=\tfrac12\ln(u_i/v_i)$.
It then stays frozen. For a root scale $\lambda>0$ and a set of active units $\mathcal S$,
let $(P,Q)=(m\lambda^2)^{-1}\sum_{i\in\mathcal S}(u_i^2,v_i^2)$ be its normalized root half-sum and half-difference moments. Its response is
\begin{equation}
 F=\lambda^2\{P(U^0)^2\mathrm{e}^{2\mathbf x_1}-Q(V^0)^2\mathrm{e}^{2\mathbf x_2}\}.
 \label{eq:fixed-feedback}
\end{equation}

Stage 1 uses $n_1$ blocks, each $\mathtt{+-+-}$ or $\mathtt{++--}$, then one
negative label. At entry to stage $\iota=2,3$, choose the least $n_\iota$
with $U^0(1+h)^{n_\iota}\ge1$. Use $n_\iota$ positive labels, $n_\iota$
blocks ($\mathtt{-+-}$ or $\mathtt{+--}$), then one negative label. In each
stage the block choice is $0$ for the first form and $1$ for the second. After stage 3
use positive labels until $U^0\ge1$. All choices have the same horizon $T$
and each stage ends at $z^0=\iota\Delta_h$. The block-boundary ratios of
$(U^0)^2$ are $r_1=(1-h^2)^4$ in stage 1 and $r_2=r_3=[(1+h)(1-h)^2]^2$
in stages 2 and 3, all in $(0.8,1)$. Each stage-1 block multiplies $U^0,V^0$ by $(1-h^2)^2$.
In later stages both multipliers equal their entry values times $(1-h^2)^{2n_\iota}$
just before the last label. Taking logarithms gives $n_2,n_3\asymp_h n_1$.
Choose $n_1=\lceil C_{\mathrm{blk}}(h)\ln m\rceil$ large enough that
$U^0,V^0<m^{-30}$ at the end of stage 1 and $r_\iota^{n_\iota}<m^{-20}$
in all stages. This gives $T=O_h(\log_2 m)$.

For a block-choice string $\boldsymbol\xi$, define the smooth endpoint
$X_{\boldsymbol\xi}(\mathbf x,P,Q)$ by holding the entry moments
fixed in~\eqref{eq:fixed-feedback}, setting $Q=0$ in stages 2 and 3.
Write $Z_{\boldsymbol\xi}$ for the resulting terminal depth. Completing given first choices by all $0$s or all $1$s gives the two ends of their \emph{reachable interval}. All norms
of log multipliers below are maximum norms. At each step the increment is
\[
 \mathbf d_\ell(F)=\left(\ln\frac{1+hy_\ell-hF}{1+hy_\ell},\ \ln\frac{1-hy_\ell+hF}{1-hy_\ell}\right).
\]

\begin{lem}[Steering the terminal depth]\label{lem:steer-depth}
Fix $0<h\le1/16$ and take $\lambda>0$ sufficiently small.
At each stage suppose $1/4\le P\le2$, $0\le Q\le2$ and
$\|\mathbf x\|=O_h(\lambda^2)$ at entry.
Over the stages and readout, $\sum_{t=0}^T \mathcal E_t\le C_h$ for $\mathcal E_t=(U_t^0)^2+(V_t^0)^2$.
From stage 2 through readout, $V_t^0=O_h(m^{-30})$.
Every smooth stage prefix satisfies $\|\mathbf x\|\le C_h\lambda^2$.
The smooth displacement $X_{\boldsymbol\xi}-\mathbf x$ and its first two
derivatives in the entry variables are $O_h(\lambda^2)$.
For any two strings sharing their first $i$ choices, the displacement difference
and its first derivatives are $O_h(\lambda^2 r_\iota^i)$.
In stages 2 and 3 the terminal depth satisfies $\partial_P Z_{\boldsymbol\xi}\gtrsim_h\lambda^2$.

In each stage $\iota$, take an entry and a prefix of fixed length $M_\iota$.
The interval between the smooth terminal depths of its all-zero and all-one
completions has width $w_\iota^z\asymp_h\lambda^2 r_\iota^{M_\iota}$ for all large $m$.
Any target in its middle half is within $O_h(m^{-15})$ of a completion's depth.
Suppose a second entry changes each completion's depth by at most $C/m$.
For each such target and fixed $\lambda$, extend the prefix to length $i$
with $r_\iota^i=O(1/m)$. At either entry, completions of this common prefix
reach every point within $1/m$ of the target to accuracy $O_h(m^{-15})$.
\end{lem}

\begin{proof}
The first-stage reference squares decay
geometrically at block boundaries. In each later stage $(U^0)^2$ grows
geometrically to $[1,(1+h)^2)$ and then decays geometrically. The
multiplier $V^0$ decreases on the initial positive run and grows at
block boundaries by $(1-h)(1+h)^2$. Its last block-boundary value is
at most its stage-entry value. Within each block the factors are bounded.
Thus $V^0=O_h(m^{-30})$ throughout the later stages and readout. On
the final positive run the growing $(U^0)^2$ again has bounded sum.

The increment $\mathbf d_\ell$ vanishes at zero and has bounded first three
derivatives on $|F|\le1/2$.
While $\|\mathbf x\|\le1$, the increment and its derivatives through
order three are $O_h(\lambda^2 \mathcal E_t)$ by~\eqref{eq:fixed-feedback}.
Summation keeps $\|\mathbf x\|=O_h(\lambda^2)<1$ at every prefix.
With $P,Q$ carried as constant coordinates, each step Jacobian differs
from the identity by $O_h(\lambda^2 \mathcal E_t)$,
so their product differs by at most $\exp(C_h\lambda^2\sum_t \mathcal E_t)-1=O_h(\lambda^2)$.
The second-derivative chain rule adds the step Hessian applied to two
bounded first derivatives, a term of order $O_h(\lambda^2 \mathcal E_t)$.
After $i$ shared
choices the remaining reference squares used in the smooth feedback sum
to $O_h(r_\iota^i)$, with only $(U^0)^2$ present in stages 2 and 3.
The same estimates on the two tails give the shared-prefix bound.

The depth increment has derivative $h/(1-h^2)$ at $F=0$ for both
labels. Linearize at $F=0$ using reference multipliers in the linear term.
The error and its $P,Q$ derivatives at fixed $\mathbf x$ are $O_h(\lambda^4 \mathcal E_t)$. Consequently in stages 2 and 3
\[
 \partial_P Z_{\boldsymbol\xi}
 =\frac{h\lambda^2}{1-h^2}\sum_t(U_t^0)^2+O_h(\lambda^4)
 \gtrsim_h\lambda^2 ,
\]
since a term at the end of the initial positive run is at least one.
Changing block choice $i$ from zero to one exchanges a neighboring
$\mathtt{-+}$ for $\mathtt{+-}$. The first-order difference comes from
the second step of the exchanged pair and equals
\[
 \frac{4h^2\lambda^2}{1-h^2}\{P(U_{t_b}^0)^2+Q(V_{t_b}^0)^2\},
\]
where $t_b$ is the time just before the first label of the pair. The braces equal
$r_1^i[P(1+h)^2+Q(1-h)^2]$ in stage 1, and $r_\iota^i P$ times
the squared multiplier at the positive-run endpoint in the later stages.
The error on the exchanged steps is $O_h(\lambda^4r_\iota^i)$.
Thereafter the reference multipliers coincide, and the derivative of
the remaining displacement is $O_h(\lambda^2)$. Acting on the
$O_h(\lambda^2r_\iota^i)$ difference of the two log multipliers gives
the same error order. Thus for small $\lambda$ the depth increment from this choice is in
$[0.9D_{\mathrm{blk}}r^i,1.1D_{\mathrm{blk}}r^i]$, where $r=r_\iota$ and
$D_{\mathrm{blk}}\asymp_h\lambda^2$ depends only on the entry data.

Associate to each prefix of $i$ block choices the interval between its all-zero
and all-one completions. Monotonicity orders these endpoints. With $n_\iota$
block choices in the stage, its width lies between $0.9$ and $1.1$ times
$D_{\mathrm{blk}} r^i(1-r^{n_\iota-i})/(1-r)$. Trim a fraction $c_{\mathrm{trim}}$ from
each end, with $c_{\mathrm{trim}}=1/6$ or $1/8$. The trimmed children cover the trimmed
parent whenever more than a fixed number of choices remain. In fact the
children share the parent's outer endpoints and their left endpoints
are at most $1.1D_{\mathrm{blk}}r^i$ apart. If their lengths are
$\ell_0,\ell_1$, then
\begin{equation}\label{eq:steering-cover}
 \ell_0-c_{\mathrm{trim}}(\ell_0+\ell_1)\ge
 (0.9-2.2c_{\mathrm{trim}})D_{\mathrm{blk}}r^{i+1}\frac{1-r^{n_\iota-i-1}}{1-r}
 >1.1D_{\mathrm{blk}}r^i ,
\end{equation}
using $r>0.8$. The trimmed children overlap. Following a target in
the trimmed parent down to a fixed remaining length gives terminal
depth error $O_h(D_{\mathrm{blk}}r^{n_\iota})$, hence $O_h(m^{-15})$.

At the first entry follow the target through $1/6$-trimmed intervals
until $D_{\mathrm{blk}}r^i/(1-r)\asymp1/m$. Choose the constant so the
interval width $w_{\mathrm{loc}}$ satisfies $w_{\mathrm{loc}}/24>(C+1)/m$.
The number of remaining block choices tends to infinity. Each trimmed endpoint
moves by at most $C/m$ at the other entry by convexity. Since
$1/6-1/8=1/24$, the target's $1/m$-neighborhood lies in both
$1/8$-trimmed intervals. Following any point in it to a completion at
either entry gives the claimed accuracy and shared prefix.
\end{proof}

\paragraph{Encoding triples.}
With $\delta_h\in(0,1/100)$ chosen after the prefix lengths as in
Lemma~\ref{lem:reachable-thresholds}, set $k_0(h)=\lceil2/\delta_h\rceil$.
For $k_0(h)\le k\le m$ let $G=\lfloor\delta_h k\rfloor$ and $N_m=\lfloor\sqrt m\rfloor$.
At threshold $z_i^*$ take $u_i>0$ and $v_i=u_i\mathrm e^{-2z_i^*}$.
For member $\boldsymbol\omega\in\{0,\ldots,N_m-1\}^G$, the normalized root weights
$u_i^2/\lambda^2$ in encoding triple $j$ are, in order of increasing threshold,
\begin{equation}
 1+\delta^{(j)},\quad 1-2\delta^{(j)},\quad 1+\delta^{(j)},\qquad
 \delta^{(j)}=\omega_j/(8N_m).
 \label{eq:fixed-triple}
\end{equation}
There is one amplifier unit and a readout group of $N$ units, all of
normalized root weight one. For $k\le m/2$ take $N=k-3G-1$ and fill the
other $m-k$ positions with diagonal units, for which $a=w$ and $(u,v)=(\lambda,0)$. For $k>m/2$ take
$N=\lfloor k/4\rfloor$, add $k-3G-1-N$ units of normalized root weight one at
threshold $6\Delta_h$, and fill the remaining positions with
$(a,w)=(\lambda,-\lambda)$. Thus $N\asymp k$, and at least $m/3$
units form a common group, diagonal or at the highest threshold.

To compute the reference root moments $P_0,Q_*$, give each unit active at the root on $x=1$ normalized root weight one.
Temporarily use threshold $\Delta_h$ for all $3G$ units in the encoding triples, $2\Delta_h$ for the amplifier and $3\Delta_h$ for the readout group. In each stage fix
$M_\iota$ initial block choices to zero, with $M_3=0$.
Start with $\bar{\mathbf x}_0=0$. At
$(\bar{\mathbf x}_{\iota-1},P_0)$, using $Q_*$ in stage 1,
average the endpoints for all remaining choices zero or all one to obtain
$\bar{\mathbf x}_\iota$. Let $\bar z_\iota,w_\iota^z$ be the midpoint and width
of the interval between their depths.
Set the amplifier and readout thresholds to $z_{\mathrm{a}}^*=\bar z_2$ and
$z_{\mathrm{r}}^*=\bar z_3$. Map the \emph{encoding band}
$[\bar z_1-w_1^z/16,\bar z_1+w_1^z/16]$ by $z\mapsto \mathrm{e}^{-4z}$.
Divide its image into $3G+1$ equal parts. The $3G$ interior points,
pulled back and ordered by increasing threshold, give the $G$ triples.
On each triple the normalized root weights sum to three and the three values of
$\mathrm{e}^{-4z}$ have zero second difference. Hence $\sum u_i^2$ and
$\sum v_i^2$ are separately fixed on that triple. For positive inputs $x,x'$, the initial function is
$f_\theta(x)=\lambda^2(P-Q)x$ and the initial NTK is
$K_\theta(x,x')=2\lambda^2(P+Q)xx'/m$. Units with negative input weight
are common to all members, and inputs of opposite signs share no active
unit. Thus the initial functions agree on $\mathbb R$ and the NTKs on $\mathbb R^2$.

Lemma~\ref{lem:steer-depth} gives $\bar z_\iota=\iota\Delta_h+O_h(\lambda^2)$
and $w_\iota^z\asymp_h\lambda^2r_\iota^{M_\iota}$. Since $|(\mathrm{e}^{-4z})'|$
is bounded above and away from zero on the band, consecutive unperturbed encoding
thresholds are at least $b_{\mathrm{gap}}\lambda^2r_1^{M_1}/G$ apart for
some $b_{\mathrm{gap}}>0$ depending only on $h$. Perturbing coordinates by
$\zeta\le\lambda/m$ changes each normalized squared root half-coordinate by
$O_h(\zeta/\lambda)$. Each unit assigned a finite threshold in the member
has $u_i,v_i,w_i\asymp_h\lambda$. Its threshold moves by $O_h(\zeta/\lambda)$
and lies in $(\Delta_h/2,7\Delta_h)$ after perturbation for small $\lambda$ and large $m$.

\begin{lem}[Reachable encoding and readout thresholds]\label{lem:reachable-thresholds}
Fix $0<h\le1/16$. One can choose $M_2$, then $M_1,\delta_h$, then
$\lambda_*>0$, all depending only on $h$, with the following properties.
Fix $0<\lambda\le\lambda_*$. For all sufficiently large $m$ and all integers
$k$ in $[k_0(h),m]$, allow perturbations of size $\zeta\le\kappa/m$ with $0<\kappa\le\lambda$.
Fix the first $M_\iota$ block choices in stage $\iota$ to zero, with $M_3=0$.
At each actual entry, take the interval between the smooth terminal depths
obtained by completing this prefix with all zeros or all ones.
In stage 1 its middle half contains the encoding band.
After every stage-1 string with the prescribed prefix, the middle half of
the stage-2 interval contains the nominal amplifier threshold $z_{\mathrm a}^*$.
After every pair of stage-1 and stage-2 strings with their prescribed prefixes,
the middle half of the stage-3 interval contains the nominal readout threshold $z_{\mathrm r}^*$.

For arbitrary block choices in all three stages, compare the actual endpoint
vector with $X_{\boldsymbol\xi}$ for the same entry and stage string $\boldsymbol\xi$.
The vectors agree in stage 1 and differ by at most $m^{-12}$ in maximum
norm in stages 2 and 3. The same bounds hold
for terminal depth. In stage 1 a unit can switch off only on the last update.
In each stage a finite-threshold unit active at entry stays active through the stage precisely when
its actual threshold exceeds the terminal depth. Previously inactive units stay frozen.

At every actual prefix through the positive-label readout,
$0\le F<1/2$ and $\|\mathbf x\|\le C_h\lambda^2$.
The common diagonal units for $k\le m/2$ and the group placed at
$6\Delta_h$ for $k>m/2$ stay active throughout. The coordinates stay
bounded, and the output weights stay positive. At switch-off both
updated coordinates are $O_{h,\lambda}(m^{-30})$.
\end{lem}

\begin{proof}
The root moments of the active units can only decrease, so $P,Q\le2$. While $\|\mathbf x\|\le1$,
\eqref{eq:fixed-feedback} gives $|F|\le2\mathrm e^2\lambda^2 \mathcal E_t<1/2$
for small $\lambda$, since $\sum_t \mathcal E_t\le C_h$ by Lemma~\ref{lem:steer-depth}.
Summing $\|\mathbf d_\ell(F)\|\le C_h|F|$ from the root keeps
$\|\mathbf x\|\le C_h\lambda^2<1$ at the next prefix. The
multipliers are positive and $z\le3\Delta_h+O_h(\lambda^2)$.
For a unit that was diagonal in the member, $u_i\ge\lambda-\zeta$ and
$|v_i|\le\zeta$ at the perturbed root. Hence
$|v_i|V/(u_iU)=(|v_i|/u_i)\mathrm e^{2z}=O_h(\zeta/\lambda)<1$
for large $m$, so $u_iU\pm v_iV>0$ and the unit stays active.
The group at $6\Delta_h$ also stays active. Finite-threshold
units keep positive output weight even at switch-off, and inactive units
freeze. This gives nonnegativity on the whole line and uniform
coordinate bounds along these curricula, since $U^0,V^0$ are bounded.

Before the last negative label in stage 1, $z^0\le0$, so
$z\le C_h\lambda^2<\Delta_h/2$ lies below the perturbed thresholds
of all units assigned finite thresholds in the member.
Even the last update uses the full root moments, giving exactly $X_{\boldsymbol\xi}$.
Each later stage starts by decreasing the true depth.
With $b'$ blocks left, the reference depth within the block is at most
its entry depth for the stage minus $(b'-2)\Delta_h$. A unit active
at entry can therefore switch off only in the last $O_h(1)$ blocks or
on the final label. Both reference multipliers there are $O_h(m^{-30})$,
as they also are at the switch-off step of stage 1. Since $\|\mathbf x\|=O_h(\lambda^2)$,
both updated coordinates $u_iU\pm v_iV$ are $O_{h,\lambda}(m^{-30})$ at
switch-off. Readout only decreases the depth since $s=h(1-F)>0$.

In stages 2 and 3, holding $P$ at its entry value after units switch off
changes the feedback by $O_h(m^{-60})$ per remaining step. The omitted $Q$ term has the same bound at
every step by Lemma~\ref{lem:steer-depth}. Since $\mathbf d_\ell$ is Lipschitz
on $|F|\le1/2$, \eqref{eq:fixed-feedback} propagates the vector errors by at
most $\prod_t(1+C_h\lambda^2 \mathcal E_t)=O_h(1)$. Their sum at the endpoint is
$O_h(Tm^{-60})\le m^{-12}$ in maximum norm, which also bounds the depth error.
Each final reference depth exceeds
all previous depths in that stage by at least $\Delta_h$. Taking the
actual correction below $\Delta_h/4$ makes the final depth determine
the status of every finite-threshold unit active at entry.

Put $r_{\iota,\mathrm{pre}}=r_\iota^{M_\iota}$. At the root,
$P-P_0=O_h(\zeta/\lambda)$ and $Q-Q_*=O_h(\lambda^2+\zeta/\lambda)$
by the threshold locations and matching. For all block choices through stage 2,
$z^0\le2\Delta_h$, so $z\le2\Delta_h+O_h(\lambda^2)$. The perturbed
readout thresholds are $3\Delta_h+O_h(\lambda^2+\zeta/\lambda)$.
Thus only the $3G$ units in the encoding triples and the amplifier can have switched off
at either later entry, giving
$|P-P_0|\le C_h(\delta_h+m^{-1}+\zeta/\lambda)$. The common group
keeps $P\ge1/4$. Let $\delta_\iota$ bound the errors of both actual and
smooth endpoints at these entries from the reference endpoint of the
same string. The moment derivative bound in Lemma~\ref{lem:steer-depth} gives
$\delta_1\le C_h(\lambda^4+\lambda\zeta)$. Sharing $M_\iota$ initial choices
puts a reference endpoint within $C_h\lambda^2r_{\iota,\mathrm{pre}}$ of
$\bar{\mathbf x}_\iota$. At the next stage the entry $\mathbf x$
and $P$ have derivative bounds $1+C_h\lambda^2$ and $C_h\lambda^2$.
Adding $m^{-12}$ for the actual endpoint and applying these bounds twice
gives, with $R_m=m^{-1}+\zeta/\lambda+m^{-12}/\lambda^2$,
\[
 \frac{(\delta_1,\delta_2,\delta_3)}{\lambda^2}
 \ \le\ C_h\bigl(\lambda^2+R_m,\,
 \lambda^2+R_m+r_{1,\mathrm{pre}}+\delta_h,\,
 \lambda^2+R_m+r_{1,\mathrm{pre}}+r_{2,\mathrm{pre}}+\delta_h\bigr)
\]
componentwise. For some $b_{\mathrm{width}}\in(0,1]$, $w_\iota^z\ge b_{\mathrm{width}}\lambda^2 r_{\iota,\mathrm{pre}}$.
First choose $M_2$ so $C_hr_{2,\mathrm{pre}}<b_{\mathrm{width}}/100$, then $M_1,\delta_h$ so
$C_h(r_{1,\mathrm{pre}}+\delta_h)<b_{\mathrm{width}}r_{2,\mathrm{pre}}/100$.
Choose a positive scale bound $\lambda_*$ with $C_h\lambda_*^2<b_{\mathrm{width}}\min_\iota
r_{\iota,\mathrm{pre}}/100$. For each fixed $\lambda\le\lambda_*$, increasing $m$
gives the same bound on $C_hR_m$. Thus $\delta_\iota<w_\iota^z/8$.
Each boundary of the middle half is a convex combination of the two depths,
so it moves by at most $\delta_\iota$ for every history with the prescribed prefixes.
The encoding band and the later targets lie in the middle halves of
the corresponding smooth intervals at the actual entries, with a
positive margin independent of $m,k$.
\end{proof}

\begin{lem}[Separating the readout group]\label{lem:separate-readout-group}
Fix the encoding triples in Lemma~\ref{lem:reachable-thresholds}.
Take sufficiently small $\kappa>0$ at fixed $\lambda$. For any witnesses in two distinct members'
closed $\kappa/m$ balls there is a common three-stage curriculum. At the
second endpoint both witnesses have lost all $3G$ units in the encoding
triples and retain all $N$ readout units. At the third endpoint both
amplifiers are inactive. One witness retains all the readout units and the other retains none.
\end{lem}

\begin{proof}
Write $\zeta=\kappa/m$ and let $\Delta$ denote witness 1's value minus
witness 2's. At each entry the common group keeps $P\ge1/4$, and $P,Q$
are bounded by their root values, both at most two. Lemma~\ref{lem:reachable-thresholds}
gives the entry bound on $\mathbf x$.

Take the first unit of a triple $j$ where the digits differ, $\omega_j$ in the member of witness 1 and $\omega_j'$ in that of witness 2. Its unperturbed
threshold $z^*$ lies in the middle half of the stage-1 reachable interval by Lemma~\ref{lem:reachable-thresholds}.
Fix $0<a_{\mathrm{iso}}\le1$ with $a_{\mathrm{iso}}/m$ below a tenth of the
unperturbed encoding threshold spacing. At witness 1's root,
Lemma~\ref{lem:steer-depth} extends the $M_1$ initial zeros to a prefix of
length $i_1$ with $r_1^{i_1}=O(1/m)$. It has completions $E_1^-,E_1^+$
whose depths approximate $z^*-a_{\mathrm{iso}}/(2m)$ and $z^*+a_{\mathrm{iso}}/(2m)$,
respectively, to within $O_h(m^{-15})$.
Each actual endpoint vector equals the smooth one at the full root moments
by Lemma~\ref{lem:reachable-thresholds}. Those moments match across members
and shift by $O_h(\zeta/\lambda)$, so the moment derivative in
Lemma~\ref{lem:steer-depth} gives $\|\Delta\mathbf x\|=O_h(\lambda\zeta)$
at either ending. Including the $O_h(\zeta/\lambda)$ threshold shifts,
for small $\kappa$ and large $m$ the errors total
less than $a_{\mathrm{iso}}/(4m)$. In each witness only the chosen unit
changes status, staying active under $E_1^-$ and switching off under $E_1^+$.

Write $(\mathbf x_r^\nu,P_r^\nu)$ for witness $r$'s entry after ending $\nu$.
All four entries are $O(1/m)$ apart. Within a witness the vector difference
is $O_h(\lambda^2r_1^{i_1})$ by Lemma~\ref{lem:steer-depth}. For $P$, triples with all three units still active have equal unperturbed sums, at most one partial triple
contributes $O(1/m)$, and the perturbations total $O_h(\zeta/\lambda)$.
Taking $\Delta$ after $E_1^-$ minus $\Delta$ after $E_1^+$ gives
\begin{equation}
 \|\Delta\mathbf x^{E_1^-}-\Delta\mathbf x^{E_1^+}\|=O(m^{-2}),
 \qquad |\Delta P^{E_1^-}-\Delta P^{E_1^+}|
 =\frac{|\omega_j-\omega_j'|}{8mN_m}+O(m^{-2}).
 \label{eq:fixed-digit-difference}
\end{equation}
Lemma~\ref{lem:steer-depth} bounds the derivative of $X_{E_1^-}-X_{E_1^+}$
by $O_h(\lambda^2r_1^{i_1})$. Multiplying by $O_h(\zeta/\lambda)$ gives
the vector bound. In witness $r$ only the selected unit contributes to
$P_r^{E_1^-}-P_r^{E_1^+}$. Its contribution is $(1+\omega_j/(8N_m))/m$
in witness 1 and $(1+\omega_j'/(8N_m))/m$ in witness 2,
up to $O_h(\zeta/(m\lambda))$.

For any fixed stage-2 completion, its smooth terminal depths at
witness 1's two entries differ by $O(1/m)$.
Apply Lemma~\ref{lem:steer-depth} after the $M_2$ fixed choices at the nominal
threshold $z^*_{\mathrm a}$, in the middle half by Lemma~\ref{lem:reachable-thresholds}.
This gives a common stage-2 prefix of length $i_2$ with $r_2^{i_2}=O(1/m)$.
Write $z^*_{\mathrm a,r}$ for witness $r$'s actual threshold.
For each completion $\boldsymbol\xi$ of the common prefix and prior ending $\nu$, put
\[
 \Delta_{\mathrm{amp}}^\nu(\boldsymbol\xi)=
 Z_{\boldsymbol\xi}(\mathbf x_1^\nu,P_1^\nu,0)-
 Z_{\boldsymbol\xi}(\mathbf x_2^\nu,P_2^\nu,0)-(z^*_{\mathrm a,1}-z^*_{\mathrm a,2}).
\]
This is the margin difference of Section~\ref{sec:lower}: witness 1's smooth terminal
depth minus its own amplifier threshold, minus the same quantity for witness 2.
Depth is affine in the endpoint vector, so Lemma~\ref{lem:steer-depth}
bounds the first two derivatives of $Z_{\boldsymbol\xi}$. Expand at witness 2's
entry after $E_1^-$. The threshold difference cancels between endings, and
\eqref{eq:fixed-digit-difference} bounds the linear term in the actual vectors, giving
\begin{equation}
 \Delta_{\mathrm{amp}}^{E_1^-}(\boldsymbol\xi)-\Delta_{\mathrm{amp}}^{E_1^+}(\boldsymbol\xi)
 =\partial_P Z_{\boldsymbol\xi}(\mathbf x_2^{E_1^-},P_2^{E_1^-},0)
 (\Delta P^{E_1^-}-\Delta P^{E_1^+})+O(m^{-2}).
 \label{eq:fixed-mixed-depth}
\end{equation}
At either ending $\Delta_{\mathrm{amp}}^\nu$ varies by $O(m^{-2})$ over
these completions. Their depth maps differ in derivative by $O_h(\lambda^2r_2^{i_2})$,
and the witness entries are $O(1/m)$ apart.
Since $\partial_P Z_{\boldsymbol\xi}\gtrsim_h\lambda^2$ and the digits
differ, \eqref{eq:fixed-digit-difference} and~\eqref{eq:fixed-mixed-depth}
give one ending with $|\Delta_{\mathrm{amp}}^\nu|\ge c'/(mN_m)$ and a fixed
sign for every completion, since $m^{-2}=o(1/(mN_m))$.

Keep that ending. Aim $E_2^-$ below $z^*_{\mathrm a,1}$ and $E_2^+$ above
it by $c'/(4mN_m)$ in witness 1. Both targets are within $1/m$ of $z^*_{\mathrm a}$ for small
$\kappa$ and $c'<1$. The steering error $O_h(m^{-15})$ and the actual
endpoint error $m^{-12}$ from Lemma~\ref{lem:reachable-thresholds} preserve
both margins. Only witness 1 changes amplifier status. In both witnesses
the terminal depth $2\Delta_h+O_h(\lambda^2)$ is above the encoding
band and below the readout thresholds for either ending.

At entry to stage 3 only the amplifier status can differ. Thus $P$
differs by $O(1/m)$ between witnesses after either ending and between
endings in either witness. The entry and shared-prefix bounds in
Lemma~\ref{lem:steer-depth} give the same order for the smooth vectors.
The derivative of $X_{E_2^-}-X_{E_2^+}$ is $O_h(\lambda^2r_2^{i_2})$ on
witness entries $O(1/m)$ apart, giving a four-term difference of $O(m^{-2})$.
Using actual vectors adds at most $2m^{-12}$ in norm to a difference of
two entries and $4m^{-12}$ to the four-term difference
(Lemma~\ref{lem:reachable-thresholds}). The four-term difference
of $P$ now has magnitude at least $1/(2m)$, since it equals the normalized root weight of witness 1's amplifier,
$1+O_h(\zeta/\lambda)$, divided by $m$.

Both histories use the prescribed prefixes in stages 1 and 2. Thus at
witness 1's actual entries after $E_2^-$ and $E_2^+$, the middle half of
each stage-3 interval contains $z_{\mathrm r}^*$ by Lemma~\ref{lem:reachable-thresholds}.
For every fixed stage-3 completion, the entry derivative bound in
Lemma~\ref{lem:steer-depth} gives an $O(1/m)$ difference in smooth depth
between these entries. Its two-entry clause therefore gives a common prefix for $z_{\mathrm r}^*$.
For a fixed completion $\boldsymbol\xi$, expand at witness 2's entry after
$E_2^-$ as in~\eqref{eq:fixed-mixed-depth}. The four-term depth difference
equals $\partial_P Z_{\boldsymbol\xi}$ times the four-term difference of $P$,
up to $O(m^{-2})$. Since
$\partial_P Z_{\boldsymbol\xi}\gtrsim_h\lambda^2$, at one ending the witness
depths differ by at least a constant times $1/m$. On the common prefix
the depth maps differ in derivative by $O(1/m)$. Since the witness entries
at this ending are $O(1/m)$ apart, changing the completion changes their
depth difference by $O(m^{-2})$. Thus its sign is fixed and its magnitude is
at least $c''/m$ on every completion. The remainders are uniform as $\kappa$
decreases, so fix $0<c''<1$ before shrinking $\kappa$. Aim witness 1 at
$z_{\mathrm r}^*+c''/(4m)$ if its terminal depth exceeds witness 2's, and at $z_{\mathrm r}^*-c''/(4m)$ otherwise. With threshold shifts below $c''/(10m)$ and endpoint errors
$O(m^{-12})$, the actual depths bracket every readout threshold.
Both exceed the amplifier threshold of their respective witness.
\end{proof}

\paragraph{The positive-label readout.}
Take the witnesses and curriculum of Lemma~\ref{lem:separate-readout-group},
with $\zeta=\kappa/m$ and $\Delta$ again denoting witness 1 minus witness 2.
At entry to readout, only one witness retains the $N$
readout units. Each has normalized root weight $1+O_h(\zeta/\lambda)$, and the
units still active in both witnesses contribute $O_h(\zeta/\lambda)$ to $\Delta P$.
For $N\ge1$ and small $\kappa/\lambda$ this gives
\begin{equation}
 N/(2m)\le |\Delta P|\le 2N/m .
 \label{eq:fixed-survivor-gap}
\end{equation}

To bound the entry vector, start at the exact stage-1 endpoint of
Lemma~\ref{lem:reachable-thresholds}. The full root moments match across
members, so their perturbations and the moment derivative in
Lemma~\ref{lem:steer-depth} give $\|\Delta\mathbf x\|\le C_h\lambda\zeta$.
The interval between the two depths, extended by the threshold shifts,
has width at most $C_h(\lambda+2/\lambda)\kappa/m$. Take
$C_h(\lambda+2/\lambda)\kappa<b_{\mathrm{gap}}\lambda^2r_1^{M_1}$.
This interval is shorter than the encoding threshold spacing. Only triples
cut by an endpoint can give a partial sum. The complete triples match, so $|\Delta P|\le C_0/m+C_h\zeta/\lambda$
at entry to stage 2, with $C_0$ absolute. At entry to stage 3 only the
amplifier status can differ, giving the same bound. In each of these stages
Lemma~\ref{lem:steer-depth} propagates the entry differences with coefficients
$1+C_h\lambda^2$ for $\mathbf x$ and $C_h\lambda^2$ for $P$.
Lemma~\ref{lem:reachable-thresholds} adds at most $2m^{-12}$ in norm for
the two actual endpoints. Applying these bounds twice gives
\begin{equation}
 \|\Delta\mathbf x_{\mathrm{in}}\|\le C_h(\lambda^2/m+\lambda\zeta+m^{-12}).
 \label{eq:fixed-preread}
\end{equation}

Consider a common positive-label run with the same reference multipliers
and fixed root moments $P,Q\le2$ for the active units in each trajectory. If $\sum_t \mathcal E_t\le C_h$
and both vectors satisfy $\|\mathbf x\|\le C_h\lambda^2$ at every prefix,
then for small $\lambda$
\begin{equation}
 \|\Delta\mathbf x_{\mathrm{end}}\|\le C_h\left[
 \|\Delta\mathbf x_{\mathrm{in}}\|+\lambda^2\sum_t\bigl((U_t^0)^2|\Delta P|
                  +(V_t^0)^2|\Delta Q|\bigr)\right].
 \label{eq:positive-readout}
\end{equation}
By~\eqref{eq:fixed-feedback}, $|F|<1/2$ throughout. Differentiating that
formula and $\mathbf d_\ell(F)$ multiplies the old difference by at most
$1+C_h\lambda^2 \mathcal E_t$ and adds at most $C_h\lambda^2$ times the summand.
The product of the factors is bounded by $\exp(C_h\lambda^2\sum_t \mathcal E_t)$.

\begin{lem}[Readout gap and bounds on the rounded trees]\label{lem:small-scale}
Use the single-input digit family with step coefficient $h=\eta$, where
$0<\eta\le1/16$. There are $M_2,M_1,\delta_\eta$ and $\lambda_*>0$ depending only on $\eta$. For each fixed $0<\lambda\le\lambda_*$ one can choose positive $\kappa,c,\coordbound$
and a starting width. For every larger $m$
and $k_0(\eta)\le k\le m$, the same $N_m^G$ members have the following properties.
Given any pair of witnesses in the closed $\kappa/m$ balls of distinct
members, one three-stage curriculum followed by positive labels separates
their terminal responses by more than $2ck/m$. In both witnesses every
unit in the encoding triples is inactive by the end of stage 2. Throughout this curriculum
the coordinates have magnitude at most $\coordbound$ and the function is
nonnegative on $\mathbb R$. A unit that switches off has positive output
weight and both coordinates $O_{\eta,\lambda}(m^{-30})$ at switch-off along this curriculum.
For each grid spacing $0<\zeta\le\kappa/m$, the members and their
rounded initializations have coordinates bounded by $\coordbound$,
positive output weights, responses at $x=1$ in $[0,1]$, and exactly the $k$
finite-threshold units crossing on their full trees. The member root
responses have a common positive lower bound independent of $m,k$.
\end{lem}

\begin{proof}
Take $h=\eta$ and append the positive run to the curriculum of
Lemma~\ref{lem:separate-readout-group}. Lemma~\ref{lem:reachable-thresholds}
gives bounded coordinates, positive output weights and the stated
switch-off bound. Thus the function is nonnegative on $\mathbb R$.
At each readout prefix the same lemma gives $0\le F<1/2$ and
$\|\mathbf x\|\le C_h\lambda^2$. Hence $s>0$, depth decreases and the
set of active units does not change. Lemma~\ref{lem:steer-depth} gives $\sum_t \mathcal E_t\le C_h$
and $\sum_t(V_t^0)^2=O_h(Tm^{-60})$. Since $|\Delta Q|\le2$,
equations~\eqref{eq:fixed-survivor-gap}--\eqref{eq:positive-readout}
give $\|\Delta\mathbf x_{\mathrm{end}}\|\le C_h(\lambda^2N/m+\lambda\zeta+m^{-12})$.
Take $C_h$ to cover the prefix bound as well. Choose $\lambda_*$, then
$\kappa$ at fixed $\lambda$, then $m$ so $C_h\lambda_*^2$, $C_h\lambda\kappa$
and $C_hm^{-11}$ are each below $1/512$. Thus $\|\Delta\mathbf x_{\mathrm{end}}\|<N/(64m)$. The factors
$\mathrm{e}^{2\mathbf x_{r,1}}$ lie in $[1/2,2]$. Their difference is at most
$4\|\Delta\mathbf x_{\mathrm{end}}\|$. Since $P_r\le2$,
\[
 |P_1\mathrm{e}^{2\mathbf x_{1,1}}-P_2\mathrm{e}^{2\mathbf x_{2,1}}|
 \ge |\Delta P|/2-8\|\Delta\mathbf x_{\mathrm{end}}\|\ge N/(8m).
\]
At this endpoint $U^0\in[1,1+h)$ and $V^0=O_h(m^{-30})$.
Equation~\eqref{eq:fixed-feedback} gives, for small $c>0$,
\begin{equation}\label{eq:fixed-readout-gap}
 |\Delta F|\ge \lambda^2 N/(16m)>2ck/m .
\end{equation}

For the full tree of any witness, its root energy
$(2m)^{-1}\sum_i(a_i^2+w_i^2)$ is $O_h(\lambda^2)$.
Lemma~\ref{lem:scalar-cone} therefore gives $|F|\le1$ and $|s|\le2h$
on every branch for small $\lambda$. Put
$\momU_{\mathcal S}(t)=m^{-1}\sum_{i\in\mathcal S}(u_i U)^2$ and
$\momV_{\mathcal S}(t)=m^{-1}\sum_{i\in\mathcal S}(v_i V)^2$ on the
current set of active units. Since $UV\le1$ and the initial half-coordinates are $O_h(\lambda)$,
the geometric mean of the two moments is $O_h(\lambda^2)$. Their
difference is $F$, so both moments are bounded on the full tree.

Truncation preserves the diagonal $a=w$ and perturbs each finite threshold
by $O_h(\zeta/\lambda)$. For $k>m/2$ the threshold $6\Delta_h$ exceeds the others by a fixed
positive margin and remains the highest after truncation.
For the members and their rounded initializations the active
half-coordinates are nonnegative and the half-sum is positive at
every update. Thus output weights stay positive, including after
switch-off, and the whole function is nonnegative. Whenever any
unit is active, the common diagonal or highest-threshold group is
active. Its size is at least $m/3$, its root half-sums are at least
$\lambda/2$, and $\momU_{\mathcal S}(t)=O_h(1)$. Consequently $\lambda U=O_h(1)$.
Every active half-difference is bounded by its half-sum, so both
coordinates are bounded. Each newly frozen unit grows by a factor
of at most $1+2h$ at that step. The common group gives $S_T\ge F_0\gtrsim_h\lambda^2$ at the root,
and the full-tree bound gives $S_T\le1$.
Throughout all-negative curricula the depth increases by at least
$\Delta_h$ at each step. Thus every finite-threshold unit switches
off. On the full tree the remaining diagonal units stay active at $x=1$,
and the units with negative initial input weight stay inactive there.

All upper restrictions on $\lambda_*$ involve only $h$ and the previously
chosen $M_2,M_1,\delta_h$. For each fixed $0<\lambda\le\lambda_*$ the positive threshold spacings and
comparison margins determine $\kappa$, and $N\asymp k$ gives a positive
gap coefficient $c$. The required width may depend on $\lambda$.
\end{proof}

\begin{figure}[ht]
\centering
\includegraphics[width=\linewidth]{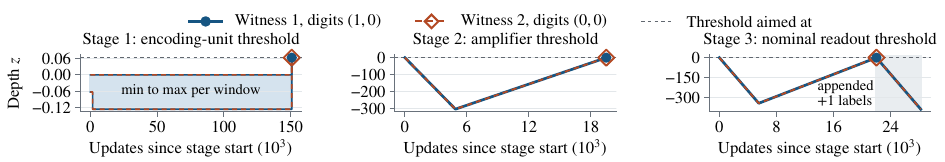}
\caption{Depth $z$ in the numerical run of Figure~\ref{fig:three-stage}, with $m=10^4$, $h=1/16$, $\lambda=2^{-10}$, $k=400$, and tolerance $\varepsilon=\lambda^2k/(256m)\approx1.49\times10^{-10}$. Two members with digits $(1,0)$ and $(0,0)$ are their own witnesses, so the run does not test the witness radius. Each witness takes $198{,}626$ updates, computed in decimal arithmetic with $112$ significant digits. Each panel shows one stage and the threshold it aims at. The depths of the two witnesses overlap at this scale. The Stage-1 band spans the minimum and maximum, over each plotting window, of the depth, which oscillates from step to step. The Stage-3 shading marks the appended $+1$ labels.}\label{fig:three-stage-run}
\end{figure}

\paragraph{The numerical run of Figure~\ref{fig:three-stage}.}
For the two digit sequences $(1,0)$ and $(0,0)$, we use the shifted background and common rotation of Appendix~\ref{app:carrier}.
With $\kappa_{\mathrm{shift}}=2^{-40}$, each of the $m-k$ background units is
$(\lambda-\kappa_{\mathrm{shift}}/(4m),\lambda+\kappa_{\mathrm{shift}}/(4m))$.
In both members we apply the same Givens rotations to the two parameter columns on the first $k$ units, moving each coordinate by less than $\kappa_{\mathrm{shift}}/(64m)$. Each member serves as its own witness. The run computes in decimal arithmetic with $112$ significant digits. Figure~\ref{fig:three-stage-run} shows the depth of both witnesses over the run.

Stage 1 uses $C_{\mathrm{blk}}(h)=4096$. Its two endings put both witnesses about $1.2\times10^{-12}$ below and above the nominal threshold of the first triple's encoding unit, respectively.
After $E_1^+$, the two stage-2 endings put witness 1 about $2.25\times10^{-14}$ below and above its amplifier threshold, respectively. Both endings put witness 2 above its own amplifier threshold.
After $E_2^-$, the stage-3 terminal depth is about $4.8\times10^{-11}$ above the nominal readout threshold $z_{\mathrm r}^*$ for witness 1 and $1.5\times10^{-10}$ below it for witness 2.
As predicted, the Stage-1 four-term difference rounds to the digit gap $1.25\times10^{-7}$ and the Stage-2 one to $1/m=1.00\times10^{-4}$. The final predictions differ by $4.19\times10^{-8}$, about $140$ times $2\varepsilon$ for $\varepsilon=\lambda^2k/(256m)\approx1.49\times10^{-10}$. Under its hypotheses, Lemma~\ref{lem:small-scale} separates any two witnesses from distinct member balls.

\subsection{One crossing unit with a varying background}\label{app:threshold-family}

\begin{lem}[A threshold shared by a fixed number of units]\label{lem:one-crossing-family}
Fix $0<h\le1/16$ and train on $x=1$ with labels $+1,-1$.
There are $0<\gamma_h<1/4$ and positive $\lambda,\kappa,c,\coordbound$
depending only on $h$ with the following property. For each fixed positive
integer $k$, all sufficiently large $m$, and each $0<\zeta_0\le\kappa/m$,
there is a matched family of $\lfloor m^{\gamma_h}\rfloor$ members on the
$\zeta_0$-grid and a full tree of horizon $T=O_h(\log_2 m)$.
The members have different noncrossing backgrounds and a common root
response of at least $\lambda^2/2$.

Every real witness in a member's closed $\zeta_0$-ball has positive output weights,
coordinates of magnitude at most $\coordbound$, and responses at $1$ in $[0,1]$
throughout the tree. Exactly the first $k$ units cross, all switched off by
$\taskB\taskB$. For each pair of distinct members, one curriculum separates the terminal
responses of any two witnesses in their respective balls by more than $2ck/m$.
The original members' responses at any common prefix differ by at most $64k/m$.
Taking $k=1$ and $\zeta_0=\kappa/m$ gives one family with $S_T=\Theta_h(1)$ and
$\bits_T(\varepsilon)=\lceil\log_2|\mathcal M|\rceil=\Theta_h(\log_2 m)$
simultaneously for $0<\zeta\le\kappa/m$ and $0\le\varepsilon\le c/m$.
\end{lem}

\begin{proof}
We steer the depth between two members' thresholds, then read the
contribution of the $k$ units still active with positive labels.

\emph{Choosing the thresholds.}
Use stage 1 of Lemma~\ref{lem:steer-depth} with auxiliary size
$n_{\mathrm{th}}$ in place of $m$. The first stage consists of
$L_{\mathrm{blk}}=\lceil C_{\mathrm{blk}}(h)\ln n_{\mathrm{th}}\rceil$ blocks, each
$\mathtt{+-+-}$ or $\mathtt{++--}$, followed by one negative label.
Its terminal reference multipliers are
$U^0=b_+=(1-h)(1-h^2)^{2L_{\mathrm{blk}}}$ and
$V^0=b_-=(1+h)(1-h^2)^{2L_{\mathrm{blk}}}$.
The readout multiplies $U^0$ by $1+h$ per positive label, stopping at the
first $U^0\ge1$. Hence $T=O_h(1+\ln n_{\mathrm{th}})$. Fix $0<\gamma_h<1/4$
small enough that $n_{\mathrm{th}}=\lfloor m^{\gamma_h}\rfloor$ gives
\begin{equation}
 [(1+2h)/(1-2h)]^T\le m^{1/2}
 \label{eq:threshold-horizon}
\end{equation}
at all sufficiently large widths. From $\mathbf x=0$, $(P,Q)=(1,0)$,
the all-zero and all-one strings give the endpoints of the reachable interval.
The first stage ends at $z^0=\Delta_h$, so the displacement and empty-prefix width
bounds in Lemma~\ref{lem:steer-depth} give midpoint
$z_{\mathrm{mid}}=\Delta_h+O_h(\lambda^2)$ and width $w_{\mathrm{th}}\asymp_h\lambda^2$.
Place the targets
\[
 z_j^{\mathrm{tar}}=z_{\mathrm{mid}}+
 \left(j-\frac{n_{\mathrm{th}}+1}{2}\right)\frac{w_{\mathrm{th}}}{4n_{\mathrm{th}}},
 \qquad 1\le j\le n_{\mathrm{th}} .
\]
They lie in the middle half of the interval. For any $i<j$ the coverage
conclusion of the same lemma therefore gives a choice of blocks whose smooth terminal
depth differs from $(z_i^{\mathrm{tar}}+z_j^{\mathrm{tar}})/2$ by at most $C_h n_{\mathrm{th}}^{-15}$.

\emph{The members and their balls.}
Take $0<\zeta_0\le\kappa/m$, where $\kappa\le\lambda$.
Write $[t]_{\zeta_0}$ for the closest grid point, choosing the smaller
one at a tie. Set
\[
 v_*=[\lambda \mathrm{e}^{-2\Delta_h}]_{\zeta_0},\qquad
 u_{\mathrm{base}}=[\lambda]_{\zeta_0},\qquad
 u_j=[v_* \mathrm{e}^{2z_j^{\mathrm{tar}}}]_{\zeta_0}.
\]
Form a multiset with $k$ copies of each $u_j$ and
$m-kn_{\mathrm{th}}$ copies of $u_{\mathrm{base}}$, which fits at large $m$.
Member $j$ assigns $(u_j,v_*)$ to its first $k$ units.
Assign the remaining half-sums to the other units in a fixed order
and set their half-differences to zero. All coordinates $u\pm v$ lie
on the construction grid.

For small $\lambda$ and large $m$, the member half-sums lie in
$[\lambda/2,2\lambda]$ and $v_*\asymp_h\lambda$. On this scale the derivatives
of $\tfrac12\ln(u/v)$ are $O_h(1/\lambda)$ for the first $k$ units.
Rounding and then perturbing within a $\zeta_0$-ball puts each threshold
within $O_h(\zeta_0/\lambda)$ of $z_j^{\mathrm{tar}}$, in $[3\Delta_h/4,5\Delta_h/4]$.
This displacement is
$o(w_{\mathrm{th}}/n_{\mathrm{th}})$, so the $u_j$ are distinct. Removing
$k$ copies of different values leaves different background multisets.
Every input weight $w_i=u_i-v_i$ is positive throughout these balls.

The members have common normalized root moments $P_{\mathrm{th}},Q_{\mathrm{th}}$.
Indeed the half-sum multiset is fixed and $\sum_i v_i^2=kv_*^2$.
With positive input weights the initial function at $x$ is
$\lambda^2(P_{\mathrm{th}}-Q_{\mathrm{th}})x_+$ and the NTK at $(x,x')$ is
$2\lambda^2(P_{\mathrm{th}}+Q_{\mathrm{th}})x_+x'_+/m$, by the gradient
formula in Section~\ref{sec:setting}. This gives full-domain matching.
At most $kn_{\mathrm{th}}$ half-sums differ from $u_{\mathrm{base}}$, so
\[
 |P_{\mathrm{th}}-1|\le C_h(kn_{\mathrm{th}}/m+\zeta_0/\lambda),
 \qquad Q_{\mathrm{th}}\le C_h k/m .
\]
In particular the member root response is at least $\lambda^2/2$ at large $m$.
A ball perturbation changes each half-coordinate by at most $\zeta_0$.
Expanding its square bounds the change of either normalized root
moment by $C_h\zeta_0/\lambda$.

\emph{All branches of every witness.}
At any root in a member ball, $m^{-1}\sum_i(a_i^2+w_i^2)=O_h(\lambda^2)\le1$
for small $\lambda$. Lemma~\ref{lem:scalar-cone} gives $|F|\le1$
throughout the tree. Thus $|s|\le2h$ and all factors $1\pm s$ are positive.
For each background unit, $u_i\ge\lambda/3$ and $|v_i|\le\zeta_0$.
By~\eqref{eq:threshold-horizon}, at every prefix
\begin{equation}
 \frac{|v_i|V}{u_iU}\le\frac{3\zeta_0}{\lambda}
 \left(\frac{1+2h}{1-2h}\right)^T
 \le\frac{3\zeta_0 m^{1/2}}{\lambda}<\frac12 .
 \label{eq:threshold-survivors}
\end{equation}
Even at a first putative switch-off, both $u_iU\pm v_iV$ are positive,
so the background stays active.
The first $k$ units have positive half-coordinates up to and including
any switch-off step, after which they freeze. All output weights are
therefore positive and the function is nonnegative on the whole line.
At least $m/2$ background units each contribute
$(u_iU)^2-(v_iV)^2\ge3(\lambda U/3)^2/4$ to $mF$.
Since $F\le1$, this bounds $\lambda U$ uniformly. Every active unit
has $u_i=O_h(\lambda)$ and $|v_i|V<u_iU$, so both coordinates are
bounded. On the step that freezes a unit, the update increases its
maximum coordinate magnitude by a factor of at most $1+2h$.
Along $\taskB\taskB$ each increment of depth is
$\operatorname{artanh}(h(1+F))\ge\Delta_h$. By the second step
the depth has passed all $k$ thresholds.

\emph{A common first stage for both balls.}
For $i<j$ use the first stage chosen for their midpoint, initially holding a witness's full
root moments fixed. Put $\mathcal E_t=(U_t^0)^2+(V_t^0)^2$. From one block boundary
to the next both squares are multiplied by $(1-h^2)^4$, and within a
block each changes by at most a constant factor. Hence $\sum_t \mathcal E_t\le C_h$
over the first stage. On the readout $(U^0)^2$ grows geometrically to
$[1,(1+h)^2)$ and $(V^0)^2$ decays geometrically from $b_-^2$,
so the same sum is bounded there.

For $0\le P,Q\le2$ and $\|\mathbf x_t\|\le1$, \eqref{eq:fixed-feedback}
gives $|F_t|\le2\mathrm e^2\lambda^2 \mathcal E_t\le1/2$ at small $\lambda$.
The increment $\mathbf d_\ell(F_t)$ of the log multipliers vanishes at
$F_t=0$ and has bounded derivative on $[-1/2,1/2]$. Thus
$\|\mathbf x_{t+1}-\mathbf x_t\|\le C_h\lambda^2\mathcal E_t$.
Summing from $\mathbf x_0=0$ up to a first exit from $\|\mathbf x\|\le1$
would give $\|\mathbf x\|\le C_h\lambda^2<\min\{1,\Delta_h/2\}$ even at
that exit. This prefix bound holds also with the root moments of the active units on the
readout, since removing units only decreases $P,Q$.
Before the last negative label of the first stage, each block has had at least
as many positive labels as negative ones at every prefix, so $z^0\le0$.
The depth correction $(\mathbf x_2-\mathbf x_1)/2$ has magnitude less
than $\Delta_h/2$, below the first possible threshold $3\Delta_h/4$.
Together with~\eqref{eq:threshold-survivors} this rules out an earlier
switch-off. The actual first stage thus uses the full root moments through
its last update.

For two calculations on the same labels, write $\Delta$ for their
difference. On the log-multiplier range just proved, \eqref{eq:fixed-feedback}
and the derivative bound for $\mathbf d_\ell$ give
\[
 \|\Delta\mathbf x_{t+1}\|
 \le(1+C_h\lambda^2 \mathcal E_t)\|\Delta\mathbf x_t\|
    +C_h\lambda^2 \mathcal E_t\bigl(|\Delta P|+|\Delta Q|\bigr).
\]
The product of the factors is at most $\exp(C_h\lambda^2\sum_t \mathcal E_t)$.
Starting from the same $\mathbf x=0$, replacing $(1,0)$ by any witness's
root moments therefore changes the terminal depth of the first stage by at most
$C_h\lambda^2(kn_{\mathrm{th}}/m+\zeta_0/\lambda)$.
Adding the midpoint approximation error and the threshold displacement gives total error
\[
 C_h\bigl(n_{\mathrm{th}}^{-15}
 +\lambda^2(kn_{\mathrm{th}}/m+\zeta_0/\lambda)+\zeta_0/\lambda\bigr)
 =o(w_{\mathrm{th}}/n_{\mathrm{th}}),
\]
since at fixed $\lambda,k$ we have $kn_{\mathrm{th}}^2/m\to0$ and
$n_{\mathrm{th}}\zeta_0\to0$.
The midpoint is at least $w_{\mathrm{th}}/(8n_{\mathrm{th}})$ from either
target. Thus on its last step the first stage switches off all $k$ units
throughout the lower-threshold ball and keeps them all active throughout
the higher-threshold ball.

\emph{Reading the units still active.}
Subtract the lower-ball witness values from the higher-ball values.
The full witness root moments differ by $O_h(\zeta_0/\lambda)$ because
the members' root moments match. The same first-stage comparison gives
$\|\Delta\mathbf x_{\mathrm{in}}\|\le C_h\lambda\zeta_0$ at readout entry.
There $\Delta P$ equals the full root difference plus
$(m\lambda^2)^{-1}\sum_{i=1}^k u_i^2$ for the lower-ball witness.
Each removed $u_i$ is at least $\lambda/3$, and its half-difference
is $O_h(\lambda)$. Taking $\kappa/\lambda$ sufficiently small gives
an absolute $a_0>0$ such that
\begin{equation}
 a_0 k/m\le\Delta P\le C_h k/m,\qquad |\Delta Q|\le C_h k/m .
 \label{eq:threshold-moment-gap}
\end{equation}
On the positive readout $s=h(1-F)\ge0$, so depth cannot increase
and each set of active units stays the same. The comparison on this suffix gives
$\|\Delta\mathbf x_{\mathrm{end}}\|\le C_h(\lambda\zeta_0+\lambda^2 k/m)
=O_h(\lambda^2 k/m)$ by~\eqref{eq:threshold-moment-gap}.
At the endpoint $1\le U^0<1+h$ and $V^0\le b_-$. After division by
$\lambda^2$, the $\Delta P$ term in \eqref{eq:fixed-feedback} is at least
$(a_0 k/m)\mathrm{e}^{-2C_h\lambda^2}$. The exponential factors differ
by $O_h(\|\Delta\mathbf x_{\mathrm{end}}\|)$, and the $\Delta Q$ term is
$O_h(b_-^2 k/m)$. Thus
\[
 \Delta F_{\mathrm{end}}/\lambda^2\ge
 \frac{k}{m}\bigl(a_0\mathrm{e}^{-2C_h\lambda^2}
                  -C'_h\lambda^2-C''_h b_-^2\bigr).
\]
All constants in the parentheses are uniform at small scales. Fix
$\lambda$ so the first two terms sum to more than $a_0/2$, then choose
$\kappa$ as above and $0<c<a_0\lambda^2/8$. For large $m$,
$C''_h b_-^2<a_0/4$, which gives the strict gap $>2ck/m$ for every
pair of witnesses on this one curriculum.

\emph{Comparing original members.}
At any prefix the $m-k$ diagonal units contribute a half-sum moment
$\momU\ge(\lambda U)^2/8$ to $F$, since $m-k\ge m/2$ and $u_i\ge\lambda/2$.
Each other unit contributes between zero and $(2\lambda U)^2/m$. Thus
$1\le F/\momU\le1+32k/m$. On task $\ell$ the increment of $\ln\momU$ is
$2\ln(1+h(y_\ell-F))$, whose derivative in $\ln F$ is
$-2hF/(1+h(y_\ell-F))\in[-1,0]$ for $0<F\le1$.
For two members, the mean value theorem and $\ln F=\ln\momU+\ln(F/\momU)$
therefore express $\Delta\ln\momU^+$ as a convex combination of
$\Delta\ln\momU$ and $-\Delta\ln(F/\momU)$. The latter is bounded in magnitude
by $\ln(1+32k/m)$. At the root $F_0$ is common, so the bound holds for
$|\Delta\ln\momU_0|$ too. Induction gives
$|\Delta F|\le|\Delta\ln F|\le2\ln(1+32k/m)\le64k/m$ throughout the tree.

Constructing at $\zeta_0=\kappa/m$ preserves the gap on all smaller balls.
At error $\varepsilon\le ck/m$ their disjoint intervals require distinct
messages, and the member index attains exact replay. This includes $k=1$.
\end{proof}
\subsection{Three common scalar moments for two-input training}\label{app:joint-active}

\begin{lem}[Three common moments on the threshold units]\label{lem:three-scalar-moments}
Fix $0<h\le1/16$ and use the scalar tasks with step coefficient $\eta=h/2$.
The construction uses a fixed scale $0<\lambda\le1/100$, a cutoff $k_1(h)$,
a radius coefficient $\kappa_{\mathrm{mom}}>0$ and a gap coefficient
$c_{\mathrm{dig}}>0$, all depending only on $h$.
For sufficiently large $m$ and $k_1(h)\le k\le m$ there are $N_{\mathrm{sep}}$
scalar members with $\log_2 N_{\mathrm{sep}}=\Theta_h(k\log_2 m)$.
With scalar weights $(\bar a_i,\bar w_i)$, the common set $J$ of $k$
finite-threshold units satisfies
\begin{equation}\label{eq:joint-three-sums}
 \sum_J \bar a_i^2,\quad\sum_J \bar a_i\bar w_i,\quad\sum_J \bar w_i^2
 \quad\text{are common},\qquad
 \lambda/2\le\bar a_i\le3\lambda,\quad 0<\bar w_i<\bar a_i .
\end{equation}
Off $J$, $(\bar a_i,\bar w_i)=(\lambda,\lambda)$
if $k\le m/2$ and $(\bar a_i,\bar w_i)=(\lambda,-\lambda)$ if $k>m/2$. Any two witnesses in different
members' closed $\kappa_{\mathrm{mom}}/m$ balls admit a three-stage
curriculum and a positive-label readout of total length $O_h(\log_2 m)$
with terminal responses more than $2c_{\mathrm{dig}}k/m$ apart.
\end{lem}

\begin{proof}
In Lemma~\ref{lem:small-scale} take step coefficient $\eta$ and $\lambda\le1/100$.
Denote its radius and gap constants by $\kappa_{\mathrm{dig}},c_{\mathrm{dig}}$.
It gives $N_m^G$ members with $N_m=\lfloor\sqrt m\rfloor$ and
$G=\lfloor\delta_\eta k\rfloor$. For any witnesses in distinct members' $\kappa_{\mathrm{dig}}/m$ balls,
a common three-stage curriculum and positive-label readout give a terminal gap $>2c_{\mathrm{dig}}k/m$.
On $J$, $(\bar a_i,\bar w_i)=(u_i+v_i,u_i-v_i)$ with $u_i,z_i^*>0$
and $v_i=u_i\mathrm e^{-2z_i^*}$.

In encoding triple $j$, put $t_{ji}=\mathrm{e}^{-2z_{ji}^*}$ for $1\le i\le3$.
The three $t_{ji}^2$ form a strictly spaced arithmetic progression.
The normalized root weights $u_i^2/\lambda^2$ are $(1+\delta^{(j)},1-2\delta^{(j)},1+\delta^{(j)})$, with
$\delta^{(j)}=\omega_j/(8N_m)$, so the sums of $u_i^2$ and $v_i^2$ on $J$
are independent of the digits. To fix $\sum_J u_iv_i$ as well, put
$A_j=t_{j1}-2t_{j2}+t_{j3}<0$ by strict concavity of the square root.
The variable part of this sum is $\lambda^2\sum_j A_j\delta^{(j)}$.
Choose $j_\star$ maximizing $|A_{j_\star}|$. The normalized sum $\sum_j A_j\delta^{(j)}/A_{j_\star}$
lies in $[0,G/8]$. Divide this interval into bins of width $\xi_{\mathrm{bin}}/m$ and
choose one value of the normalized sum in a bin of largest occupancy.
For each sequence in that bin, add the chosen value minus
$\sum_j A_j\delta^{(j)}/A_{j_\star}$ to its real parameter $\delta^{(j_\star)}$. This fixes
$\sum_J u_iv_i$ throughout the bin. Each modified member keeps its
original digit sequence as its index. The normalized root weights
still lie in $[1/2,3/2]$ for large $m$. Each original scalar coordinate
moves by at most $C\lambda\xi_{\mathrm{bin}}/m$, since the derivative of the square
root is bounded there and $0<t_{j_\star i}<1$. Fix $\xi_{\mathrm{bin}}>0$ so this cost is at
most $\kappa_{\mathrm{dig}}/(4m)$. Every ball of radius
$\kappa_{\mathrm{mom}}/m$, where $\kappa_{\mathrm{mom}}=\kappa_{\mathrm{dig}}/2$, around
a modified member lies inside its original ball. For two witnesses in different modified balls,
Lemma~\ref{lem:small-scale} gives one separating curriculum. By the end of
stage 2 all $3G$ units in the encoding triples are off in each witness.
The three fixed sums and the coordinate bounds above give~\eqref{eq:joint-three-sums}.

There are at most $2+Gm/(8\xi_{\mathrm{bin}})$ bins. Take $k_1(h)\ge k_0(\eta)$ large
enough that $G\ge24$ whenever $k\ge k_1(h)$. For large $m$,
binning costs at most $3\log_2 m$ bits and $\log_2 N_m\ge(\log_2 m)/3$, so the
chosen bin contains at least $N_m^{G/2}$ sequences.
The modified members are distinct because the original closed
$\kappa_{\mathrm{dig}}/m$ balls are disjoint.
Keeping the entire bin gives $N_m^{G/2}\le N_{\mathrm{sep}}\le N_m^G$.
\end{proof}
\subsection{Families that vary on precisely the crossing units}\label{app:carrier}

\begin{theorem}[A common set of crossing units]\label{thm:carrier-appendix}
Fix $0<h\le1/16$. Consider either the scalar training input $x=1$ with labels
$+1,-1$, or the ordered orthonormal inputs $e_1,e_2$ in the plane with
label vectors $(1,-1),(-1,-1)$ for $\taskA,\taskB$, respectively.
There exist $\kappa_h,c_h,H_h,W>0$ depending only on $h$ with the
following property. For each sufficiently large $m$ and each integer
$2\le k\le m$, there is a finite matched family $\mathcal M$, a set $J$ of
$k$ unit indices, and a full tree of horizon
$T\le H_h(1+\log_2 m)$. Each member's initial coordinates have magnitude at most $W$. For distinct members,
\[
       \{i:\theta_i\ne\theta'_i\}=J .
\]
For every $0<\zeta\le\kappa_h/m$, every $\theta\in\mathcal M$, and every
real witness $\vartheta\in B_\infty(\theta,\zeta)$, one has $C^\cup(\vartheta)=J$.
In the plane every unit of $J$ in each such witness is strictly active
on both inputs at the root and has strictly negative projection on $e_2$
after either first task. The same family and horizon satisfy
\[
  \bits_T(\varepsilon)=\lceil\log_2|\mathcal M|\rceil
          =\Theta_h(k\log_2 m)
     \qquad (0<\zeta\le\kappa_h/m,\quad 0\le\varepsilon\le c_hk/m).
\]
If only one unit may vary across a matched family, the costs for arbitrary
horizon, radius and absolute tolerance are at most one bit on the single
input and zero bits on the two inputs. The scalar bound is attained
simultaneously for $0<\zeta\le\kappa_{\mathrm{var}}/m$ and $0\le\varepsilon\le c_{\mathrm{var}}/m$.
One may take $(\kappa_{\mathrm{var}},c_{\mathrm{var}})=(\kappa_h,c_h)$.
\end{theorem}

\begin{prop}[One variable unit]\label{prop:single-variable-unit}
Under the respective input and label choices of
Theorem~\ref{thm:carrier-appendix}, suppose all units except one are
common across a matched family. The one-unit bounds in that theorem
hold. The scalar one-bit example has two members and $T=1$. Every witness in either member's
closed ball has the variable unit as its unique crossing unit.
\end{prop}
\begin{proof}
For the scalar unit $(a,w)$ subtract the common units from $mf(1)$ and
$m^2K(1,1)$. If one member has $w\le0$, the remaining kernel diagonal
is zero, so every member has $w\le0$. This unit stays frozen on the
training input. All members have the same responses. Otherwise the two
remainders fix $aw$ and $a^2+w^2$, hence the sum and product of $a^2,w^2$.
There are at most two choices for $w^2$. Each fixes $w>0$ and then $a$.
An index for the pair exactly replays the member.

For $m\ge2$ take the variable unit to be $(1,1+h)$ or $(1+h,1)$.
Give each other unit parameters $(1,w_{\mathrm{bg}})$, where
\[
 w_{\mathrm{bg}}=\frac{m(1+1/h)-(1+h)}{m-1}.
\]
All input weights are positive. On positive inputs the function and NTK
match because the swap preserves $a_iw_i$ and $a_i^2+w_i^2$. The function is zero at nonpositive
inputs, as is the NTK if either input is nonpositive. The common root
response is $1+1/h$. The scalar update on an active unit is
$(a,w)\mapsto(a+s w,w+s a)$, with $s=-1$ on $\taskA$ and
$s=-1-2h$ on $\taskB$. Under $\taskB$ the two candidate projections
of the variable unit are $-h$ and $-3h-2h^2$. Under $\taskA$ they
are $h$ and $-h$, giving contributions $-h^2/m$ and zero.
All common units have projection at least $w_{\mathrm{bg}}-1-2h>0$ after either
task. These strict projection margins are bounded below in magnitude by a
positive constant depending only on $h$. The root coordinates are
bounded in terms of $h$. A coordinate perturbation of at most $\zeta$
changes the average of the root products by $O_h(\zeta)$ and hence
changes the residual factor $s=h(y_\ell-F)$ on either first task by $O_h(\zeta)$. The update and
positive part then change either child response by at most $L_h\zeta$,
with $L_h$ independent of $m$. Choose $\kappa_{\mathrm{var}},c_{\mathrm{var}}>0$ with
$2L_h\kappa_{\mathrm{var}}+2c_{\mathrm{var}}<h^2$ and preserve the strict projection margins. At
$\zeta\le\kappa_{\mathrm{var}}/m$ the two responses to $\taskA$ differ by more than
$2c_{\mathrm{var}}/m$ for every pair of witnesses, and $\taskB$ crosses the variable unit.

In the plane write $K_{\mathrm{var}}$ for the remaining kernel. Its diagonal gives
\[
 m^2K_{\mathrm{var}}(x,x)=\ind{w^\top x>0}\big[(w^\top x)^2+a^2\|x\|^2\big].
\]
If this diagonal vanishes identically then $w=0$ in every member, as one sees
by evaluating at $x=w$. Such a unit stays frozen. Otherwise the
strictly positive set of the diagonal gives the oriented half-space and hence
$e=w/\|w\|$. At a unit vector $z\perp e$, the limit of $m^2K_{\mathrm{var}}(x,x)$
from $e^\top x>0$ gives $a^2$. At $e$ this scaled diagonal equals
$a^2+\|w\|^2$, and
the remaining function value at $e$ gives $a\|w\|/m$. Thus the active
case specifies both $a$ and $w$, including when $a=0$. In either
case a single prediction table replays every member.
\end{proof}

\begin{lem}[Scalar responses and permanently active units]\label{lem:scalar-cone}
Fix $0<\eta\le1/16$. Use the scalar input $x=1$ and labels $\pm1$. If the root satisfies
$2E_0^{\mathrm{par}}=m^{-1}\sum_i(a_i^2+w_i^2)\le1$, then $|F|\le1$
at every prefix. Each unit with $w_i>|a_i|$ at the root keeps this
strict inequality on the full tree.
\end{lem}
\begin{proof}
On task $\ell$ write $s=\eta(y_\ell-F)$. As long as earlier steps have $|s|\le2\eta$,
the multipliers $U=\prod(1+s)$ and $V=\prod(1-s)$ are positive and
$UV\le1$. An inactive unit is frozen. For the current set of active units
$\mathcal S$, each unit's current half-sum and half-difference are $u_iU,v_iV$
as in Appendix~\ref{app:blocks}. Their current squared
moments $\momU,\momV$ (sums over $\mathcal S$ divided by $m$) satisfy
$F=\momU-\momV$. The arithmetic-geometric mean inequality for the
two root square sums gives $4\sqrt{\momU\momV}\le2E_0^{\mathrm{par}}$.
The current active energy therefore obeys
$2(\momU+\momV)\le2|F|+2E_0^{\mathrm{par}}$.

At the root $|F|\le E_0^{\mathrm{par}}$. Suppose now $|F|\le1$ and vary
the next coefficient continuously from $0$ to $s$. Each old active
unit contributes $(a+\gamma w)(w+\gamma a)_+/m$ at coefficient
$\gamma$. Its derivative times $m$ is $a^2+w^2+2\gamma aw$ on
the positive branch and zero on the negative branch. On the whole
segment the contribution is continuous and the derivative where defined
lies between zero and $(1+2\eta)(a^2+w^2)/m$. Thus the response moves
toward $y_\ell$ by at most $\eta(1+2\eta)(2+2E_0^{\mathrm{par}})|y_\ell-F|\le|y_\ell-F|$.
Induction bounds the response and ensures that $1\pm s>0$ at every
step. For an active unit $w+a,w-a$ are multiplied by $1+s,1-s$,
respectively. Initial strict positivity of both quantities persists.
\end{proof}

\begin{lem}[Nine negative labels]\label{lem:nine-negative-steps}
Fix $0<\eta\le1/16$ on the scalar training input $x=1$. Suppose the tree
contains $\taskB^9$ with label $-1$, and consider roots satisfying
\[
 E_0^{\mathrm{par}}(1+5\eta)^{18}<4,\qquad
 \min_i(a_i-|w_i|)\ge-\delta_m,\qquad \delta_m\ge0,\quad \delta_m=o(1).
\]
For all sufficiently large $m$, every unit with root half-coordinates
$u_i>v_i>0$ and threshold $z_i^*=\tfrac12\ln(u_i/v_i)<7\Delta_\eta$,
where $\Delta_\eta=\operatorname{artanh}\eta$, crosses on $\taskB^9$.
\end{lem}
\begin{proof}
After $t$ steps, $|F|\le E_t^{\mathrm{par}}=(2m)^{-1}\sum_i(a_i(t)^2+w_i(t)^2)$. While $E_t^{\mathrm{par}}\le4$,
$|s|\le5\eta$ and the active coordinate update has operator norm at
most $1+5\eta$. The energy stays below four through step nine by
induction. The two coordinates $a\pm w$ of an active unit are
multiplied by $1\pm s$ and frozen units stay fixed. Thus both are
at least $-\delta'_m=-\delta_m(1+5\eta)^9$ throughout. A negative response
contribution requires $a<0<w$, in which case $|a|,w\le \delta'_m$.
Hence $F\ge-(\delta'_m)^2$ on this curriculum. At each step the depth
$z=\tfrac12\ln(V/U)$ increases by
$\operatorname{artanh}(\eta(1+F))\ge\Delta_\eta-o(1)$ uniformly.
By step nine it exceeds $7\Delta_\eta$. A unit that stayed active
until its threshold is reached now has projection $u_iU-v_iV\le0$.
\end{proof}

\begin{lem}[Pairs with a variable switch-off threshold]\label{lem:carrier-pairs}
Fix $0<\eta\le1/16$ and an integer $k_1\ge3$. There are constants
$0<\lambda\le1/100$ and $\kappa_{\mathrm{pair}},c_0>0$, depending only on $\eta,k_1$,
with the following property. For every sufficiently large $m$ and every
$2\le k<k_1$, the single-input problem has $N_m=\lfloor\sqrt m\rfloor$
matched members with a common set $J$ of $k$ indices. At each member
write $u_i=(a_i+w_i)/2$ and $v_i=(a_i-w_i)/2$. Off $J$,
$(u_i,v_i)=(\lambda,-\lambda/m)$. On $J$, $\lambda/2\le u_i\le2\lambda$
and $0<v_i<u_i$, so $a_i>w_i>0$. The sums
$\sum_J a_i^2,\sum_J a_iw_i,\sum_J w_i^2$ are common to all members.
Every witness $\vartheta$ in every closed $\kappa_{\mathrm{pair}}/m$ ball has $C^\cup(\vartheta)=J$ on the full tree of
horizon $T=O_\eta(1+\log_2 m)$. For any two witnesses from different
members' balls, a common curriculum separates their terminal responses
by more than $2c_0 k/m$.
\end{lem}
\begin{proof}
Use the first stage of Appendix~\ref{app:blocks}, with
$\lceil C_{\mathrm{blk}}(\eta)\ln N_m\rceil$ blocks in place of
$\lceil C_{\mathrm{blk}}(\eta)\ln m\rceil$. Append one negative label after the blocks, then
positive labels until the reference multiplier $U^0$ first returns
to $[1,1+\eta)$. Both block choices have the same label counts, hence the same terminal
$U^0,V^0$ and horizon. In the
response~\eqref{eq:fixed-feedback}, the denominator of each normalized
root moment remains $m\lambda^2$.

With initial log-multiplier deviation $\mathbf x=0$ and normalized
moments $(P,Q)=(1,0)$, write $\bar z_1$ and $w_1^z$ for the midpoint
and width between the all-zero and all-one block-choice endpoints.
The smooth displacement bound and the sum of the geometric block
increments in Appendix~\ref{app:blocks} give
$\bar z_1=\Delta_\eta+O_\eta(\lambda^2)$ and
$w_1^z\asymp_\eta\lambda^2$. Space $N_m$ possible thresholds equally
across $[\bar z_1-w_1^z/8,\bar z_1+w_1^z/8]$, including its endpoints.
To realize one such threshold $z^*$, rotate the two column vectors
\[
 u=\lambda(1,1)^\top,\qquad
 v=\lambda(\mathrm{e}^{-2\bar z_1},\mathrm{e}^{-3\Delta_\eta})^\top
\]
by the same plane rotation of angle $\alpha$, with first row
$(\cos\alpha,-\sin\alpha)$. At $\alpha=0$ the first threshold
is $\bar z_1$ and its derivative is
$(\mathrm{e}^{2\bar z_1-3\Delta_\eta}-1)/2$. As $\lambda$ decreases this
derivative tends to $(\mathrm{e}^{-\Delta_\eta}-1)/2\ne0$. By continuity it
is bounded away from zero throughout a fixed neighborhood of $\alpha=0$
for all sufficiently small $\lambda$. At zero angle the two thresholds
tend to $\Delta_\eta$ and $3\Delta_\eta/2$ as $\lambda\to0$.
Shrink the neighborhood so both rotated half-sums lie in
$[\lambda/2,2\lambda]$, the first threshold lies in
$(\Delta_\eta/2,5\Delta_\eta/4)$ and the second in
$(5\Delta_\eta/4,7\Delta_\eta/4)$. For each of the two rotated units,
$v_i/u_i=\mathrm{e}^{-2z_i^*}$, so $0<v_i<u_i$ and $v_i/\lambda$
is bounded below by a positive constant depending only on $\eta$.
For small $\lambda$ the full
interval of desired first thresholds is in the image of this
neighborhood. Use the same angle in $r=\lfloor k/2\rfloor$ pairs.
For odd $k$ add one unit with $(u,v)=(\lambda,\lambda \mathrm{e}^{-3\Delta_\eta})$.
These are the units of $J$. Every remaining unit has
$(u,v)=(\lambda,-\lambda/m)$. On each pair of units the rotation preserves
the Gram matrix of the columns $u$ and $v$. Since $(a,w)=(u+v,u-v)$,
all three sums on $J$ are common to the members. All input weights are initially positive,
so the sums of $aw$ and $a^2+w^2$ determine $f,K$ on the whole line.

For a witness $\vartheta$ in a closed $\kappa_{\mathrm{pair}}/m$ ball, each half-coordinate changes by
at most $\kappa_{\mathrm{pair}}/m$. Take $\kappa_{\mathrm{pair}}<\lambda/2$. Off $J$ one then has
$w>|a|$. The root energy is $O(\lambda^2)$, so for small $\lambda$
Lemma~\ref{lem:scalar-cone} keeps these units active.
On $J$ every actual threshold is in $(0,2\Delta_\eta)$ and differs
from its member's threshold by at most $C_\eta\kappa_{\mathrm{pair}}/(m\lambda)$.
Moreover $a_i-|w_i|\ge-O((\lambda+\kappa_{\mathrm{pair}})/m)$ throughout the ball.
Take $\lambda$ small enough for
$E_0^{\mathrm{par}}(1+5\eta)^{18}<4$ as well. The horizon includes
$\taskB^9$ for large $m$. Lemma~\ref{lem:nine-negative-steps}
gives $C^\cup(\vartheta)=J$.

For the separating curriculum, choose two different thresholds
$z_-^*<z_+^*$ and arbitrary witnesses in their balls. At the member roots
the all-active moments are $P=1$ and $Q=O(k/m+m^{-2})$, both
independent of $z^*$. Perturbing the coordinates changes either moment
by $O_\eta(\kappa_{\mathrm{pair}}/(m\lambda))$. At $\mathbf x=0$, $(P,Q)=(1,0)$, Lemma~\ref{lem:steer-depth} gives a string
with smooth terminal depth within $O_\eta(N_m^{-15})$ of $(z_-^*+z_+^*)/2$. For the two
all-active computations, the endpoint derivatives with respect to
$P,Q$ are $O_\eta(\lambda^2)$. Including the threshold perturbations,
the total comparison error in depth is at most
\[
 C_\eta\big[N_m^{-15}+\lambda^2(k/m+m^{-2})+\kappa_{\mathrm{pair}}/(m\lambda)\big]
       =o(w_1^z/N_m).
\]
Here $\lambda,\kappa_{\mathrm{pair}},k_1$ are fixed before $m$ increases. The threshold
spacing is $w_1^z/[4(N_m-1)]$.

Through every block prefix the reference depth is at most zero.
The all-active recursion has $\|\mathbf x\|_\infty=O_\eta(\lambda^2)$
at every such prefix. Indeed, while $\|\mathbf x\|_\infty\le1$,
\eqref{eq:fixed-feedback} gives $|F_t|\le C_\eta\lambda^2 \mathcal E_t$ with
$\mathcal E_t=(U_t^0)^2+(V_t^0)^2$. The one-step log increments
$\mathbf d_\ell(F_t)$ have norm at most $C_\eta|F_t|$, and
$\sum_t \mathcal E_t\le C_\eta$ since both reference multipliers decay by
$(1-\eta^2)^2$ per block. Summation closes the induction. Every
finite threshold exceeds $\Delta_\eta/2$, so actual and all-active
multipliers agree up to and including the extra negative step.
At its endpoint the depth is $\Delta_\eta+O_\eta(\lambda^2)$.
It stays below the second threshold in each pair and the additional
threshold for odd $k$. The first unit of each of the $r$ pairs switches off only in the lower-threshold
witness. On the positive readout $s=\eta(1-F)\ge0$ by Lemma~\ref{lem:scalar-cone}.
Depth cannot increase, so the set of active units stays the same in each witness.

Subtract the lower-threshold witness's quantities from those of the
higher-threshold witness. The first-stage multipliers use the full
root moments on both sides, so their entry difference for readout is
$\|\Delta\mathbf x_{\mathrm{in}}\|_\infty\le C_\eta\lambda\kappa_{\mathrm{pair}}/m$.
Each deleted unit has $u_i/\lambda\ge1/2-o(1)$. The difference of the
full root moments is $O_\eta(\kappa_{\mathrm{pair}}/(m\lambda))$. Reduce $\kappa_{\mathrm{pair}}/\lambda$
so that for the root moments of the active units, with an absolute $a_0>0$,
\[
 a_0r/m\le\Delta P\le C_\eta r/m,\qquad |\Delta Q|\le C_\eta r/m .
\]
The readout starts with $V^0=O_\eta(N_m^{-30})$. Its reference
multiplier $V^0$ decreases and $U^0$ grows geometrically to
$[1,1+\eta)$, so again $\sum_t \mathcal E_t\le C_\eta$ and
$\|\mathbf x_t\|_\infty\le C_\eta\lambda^2$. By
\eqref{eq:fixed-feedback}, on this domain the increment
$\mathbf d_\ell(F)$ has derivatives of order $O_\eta(\lambda^2 \mathcal E_t)$ in
$\mathbf x,P,Q$. Consequently
\[
 \|\Delta\mathbf x_{t+1}\|_\infty
 \le(1+C_\eta\lambda^2 \mathcal E_t)\|\Delta\mathbf x_t\|_\infty
       +C_\eta\lambda^2 \mathcal E_t r/m .
\]
Iteration gives $\|\Delta\mathbf x_{t_f}\|_\infty\le
C_\eta(\lambda\kappa_{\mathrm{pair}}+\lambda^2 r)/m$ at the final step $t_f$. Using
$P,Q\le2$ and $(U_{t_f}^0)^2\ge1$ in~\eqref{eq:fixed-feedback} yields
\[
 \frac{\Delta F_{t_f}}{\lambda^2}\ge
 \mathrm{e}^{-2C_\eta\lambda^2}\frac{a_0r}{m}
 -C_\eta\frac{\lambda\kappa_{\mathrm{pair}}+\lambda^2r}{m}
 -C_\eta(V_{t_f}^0)^2\frac{r}{m}.
\]
The constants in these estimates depend only on the normalized
coordinate bounds and the reference geometric sums. Fix
$0<\lambda\le1/100$ sufficiently small, then fix $\kappa_{\mathrm{pair}}/\lambda>0$
sufficiently small. Since $k<k_1$, one lower bound on $m$ suffices
for all these choices of $k$. Thus $\Delta F_{t_f}/\lambda^2\ge a_0r/(2m)$.
Since $r\ge k/3$, any
$0<c_0<a_0\lambda^2/12$ gives the stated strict separation.
\end{proof}

\paragraph{Common cutoff.}\label{par:carrier-cutoff}
For $0<h\le1/16$, take the cutoff in Lemma~\ref{lem:three-scalar-moments}
at $\eta=h/2$ and round it up to an integer. Let $k_1=k_1(h)$ be the
maximum of this integer, $8$, and the single-input cutoff $k_0(h)$
from Appendix~\ref{app:blocks}.

\begin{prop}[Scalar families with a common background]\label{prop:carrier-scalar}
Fix $0<h\le1/16$. For every sufficiently large $m$ and $2\le k\le m$
there is a finite matched scalar family, identical off a common set
$J$ of $k$ units, with $\log_2|\mathcal M|=\Theta_h(k\log_2 m)$ and root
coordinates bounded in terms of $h$. There are positive constants
$\kappa_{\mathrm{sc}},c_{\mathrm{sc}}$ depending only on $h$ such that every
real witness $\vartheta$ in every closed $\kappa_{\mathrm{sc}}/m$ ball has
$C^\cup(\vartheta)=J$ on a full tree of horizon $T=O_h(1+\log_2 m)$.
On this tree any two witnesses from different balls have a common
terminal observation with gap greater than $2c_{\mathrm{sc}}k/m$.
\end{prop}
\begin{proof}
Use the \hyperref[par:carrier-cutoff]{common cutoff} $k_1$.
For $2\le k<k_1$, Lemma~\ref{lem:carrier-pairs} applies with $\eta=h$.
Here $\log_2 N_m=\Theta_h(k\log_2 m)$ since $k_1$ depends only on $h$.

For $k_1\le k\le m$, use all $N_m^G$ digit sequences of
Appendix~\ref{app:blocks}, where $G=\lfloor\delta_h k\rfloor$.
The finite-threshold set $J$ consists of the $3G$ units in the encoding triples,
one amplifier and $N$ readout units, together with the units at
$6\Delta_h$ when $k>m/2$. For $k\le m/2$, $N=k-3G-1$.
For $k>m/2$, $N=\lfloor k/4\rfloor$. In both ranges $N\ge k/8$.
In the construction of Lemma~\ref{lem:small-scale}, fix
$M_2,M_1,\delta_h$ and the resulting scale bound $\lambda_*(h)$
before choosing the scale $\lambda$. At the reference entries $P_0=1$ if $k\le m/2$, and $P_0=k/m>1/2$
if $k>m/2$. In stage 1, $0\le Q_*\le P_0$. Stages two and three use $Q=0$ in the smooth recursion.
Lemma~\ref{lem:steer-depth} bounds the smooth endpoint displacements
by $O_h(\lambda^2)$ in each stage. Their successive midpoints therefore give depths
$\iota\Delta_h+O_h(\lambda^2)$ in stage $\iota$.
All the encoding thresholds lie in the first-stage interval of width
$O_h(\lambda^2)$. At sufficiently small $\lambda$ every finite
threshold lies in $[3\Delta_h/4,6\Delta_h]$.
By~\eqref{eq:fixed-triple} the finite-threshold units have
$3/4\le u_i^2/\lambda^2\le9/8$, $u_i>0$ and $v_i=u_i\mathrm e^{-2z_i^*}$. Hence $u_i,v_i,u_i-v_i$ have upper and
strictly positive lower bounds proportional to $\lambda$, with
constants depending only on $h$.

Fix $0<\lambda\le\lambda_*(h)$ small enough for the threshold bounds
above and for $4\lambda^2(1+5h)^{18}<4$ and $8\lambda^2\le1$.
At this scale let $\kappa,c$ be the radius and gap coefficients of
Lemma~\ref{lem:small-scale} with $\eta=h$, and set $\kappa_{\mathrm{shift}}=\min(\kappa,\lambda)$.
In the closed $\kappa_{\mathrm{shift}}/m$ ball about each original member the finite thresholds shift by
$O_h(\kappa_{\mathrm{shift}}/(m\lambda))$ and lie strictly between zero and $7\Delta_h$.
Every original unit has $a_i\ge|w_i|$, so every witness has
$a_i-|w_i|\ge-2\kappa_{\mathrm{shift}}/m$. Also $E_0^{\mathrm{par}}\le4\lambda^2$ for large $m$.
Indeed $u_i^2+v_i^2$ is at most $9\lambda^2/4$ on $J$ and equals $\lambda^2$ off $J$. The perturbations add $O(\lambda\kappa_{\mathrm{shift}}/m+\kappa_{\mathrm{shift}}^2/m^2)$ per unit.
Take the full tree with the horizon $T=O_h(1+\log_2 m)$ of the three
stages and readout in Appendix~\ref{app:blocks}. For large $m$ it
contains $\taskB^9$, so Lemma~\ref{lem:nine-negative-steps} makes
every unit of $J$ cross in every ball.

For $k\le m/2$, shift each common background unit from $(\lambda,\lambda)$ to
$(\lambda-\kappa_{\mathrm{shift}}/(4m),\lambda+\kappa_{\mathrm{shift}}/(4m))$. For $k>m/2$ keep the
negative background $(\lambda,-\lambda)$. In both cases use closed
balls of radius $\kappa_{\mathrm{shift}}/(16m)$ about these members. A witness $\vartheta$ in a new ball is within $5\kappa_{\mathrm{shift}}/(16m)$ of the original
member with the same digits when $k\le m/2$, and within $\kappa_{\mathrm{shift}}/(16m)$
when $k>m/2$. Thus it lies in that member's closed $\kappa_{\mathrm{shift}}/m$ ball. Replacing the common units changes the function and NTK by the
same amounts at every member. In the smaller balls positive background units
satisfy $w_i>|a_i|$ and stay active by Lemma~\ref{lem:scalar-cone}.
Negative background units stay frozen. Thus $C^\cup(\vartheta)=J$.

Take any two real witnesses from new balls with different digit
sequences. Since $\kappa_{\mathrm{shift}}\le\kappa$, they lie in the closed $\kappa/m$
balls of distinct original members. Lemma~\ref{lem:small-scale}
gives them a common three-stage curriculum followed by positive labels
on which their terminal responses differ by more than $2ck/m$.
The $N_m^G$ digit sequences give $G\log_2 N_m=\Theta_h(k\log_2 m)$.
Take $\kappa_{\mathrm{sc}}$ to be the smaller of $\kappa_{\mathrm{shift}}/16$ and the
radius coefficient of Lemma~\ref{lem:carrier-pairs}, and take
$c_{\mathrm{sc}}=\min(c,c_0)$ with $c_0$ from that lemma.
\end{proof}
\begin{prop}[Two orthonormal inputs]\label{prop:carrier-plane}
Use the planar input pair and the task labels of
Theorem~\ref{thm:carrier-appendix}, with $0<h\le1/16$. For every
sufficiently large $m$ and $2\le k\le m$, there is a finite matched
family identical off a set $J$ of $k$ indices, with
$\log_2|\mathcal M|=\Theta_h(k\log_2 m)$ and bounded root coordinates.
For some $\kappa_2,c_2>0$ depending only on $h$, a full tree of horizon
$T=O_h(1+\log_2 m)$ has the following properties. Every real witness $\vartheta$ in every closed $\kappa_2/m$ ball
has $C^\cup(\vartheta)=J$. The units of $J$ are strictly active on both inputs
at the root and have strictly negative second projection after either
first task. For any two witnesses from distinct members' balls, one
curriculum starting with $\taskB$ separates their terminal responses
at the first input by more than $2c_2k/m$.

Use the scalar step coefficient $\eta=h/2$. For $2\le k<k_1(h)$,
take the scalar members of Lemma~\ref{lem:carrier-pairs}. For
$k\ge k_1(h)$, take those of Lemma~\ref{lem:three-scalar-moments}.
For each scalar member $(\bar a_i,\bar w_i)_{i=1}^m$, set its targets
$(\widehat a_i,\widehat w_i)=(\bar a_i,\bar w_i)$ except on the positive
background for $k_1(h)\le k\le m/2$. There $(\lambda,\lambda)$ has target
$(\lambda,\lambda+\tau_{\mathrm{bg}}/m)$ for some
$0<\tau_{\mathrm{bg}}\le\min(\lambda,\kappa_{\mathrm{mom}}/4)$.

For both ranges of $k$, each scalar member's list of $m$ target pairs
determines the initialization of one planar member. Each negative background unit has
output weight $\lambda$ and input weight $(-\lambda,-\lambda)$ in the
training input basis.
Equation~\eqref{eq:joint-preimage} gives the remaining units with the common
residual factors $s_{\taskB,j}=\eta(y_{\taskB,j}-F_j)=-\eta(1+F_j)\in[-2\eta,-\eta]$
of task $\taskB$, $j\in\{1,2\}$, where $F_1,F_2$
are the initial predictions. At each member initialization, every input weight
on $J$ is a positive multiple of $(1,\eta/8)$ in the training input basis.
All background units, if any, share one nonzero input-weight vector on
a ray distinct from that of $J$. On each occupied ray the sum of squared output weights
is common to all members. For $k\ge k_1(h)$ the initial coordinates have
magnitude at most $8\lambda$, and $F_1\ge\eta\lambda^2/8$.

From each member, one step on $\taskB$ takes unit $i$'s output weight and
first input projection to $(\widehat a_i,\widehat w_i)$. From any real witness
in that member's closed $\kappa_2/m$ ball, the vector of updated pairs lies
in the closed ball about the scalar member $(\bar a_i,\bar w_i)_{i=1}^m$.
Its radius is $\kappa_{\mathrm{pair}}/m$ from Lemma~\ref{lem:carrier-pairs} for $k<k_1(h)$
and $\kappa_{\mathrm{mom}}/m$ from Lemma~\ref{lem:three-scalar-moments} for
$k\ge k_1(h)$. After either first task,
all second projections of the witness are strictly negative.
They stay fixed on every suffix. The first input then follows the
scalar update with step coefficient $\eta$ from child coordinates satisfying
$m^{-1}\sum_i((a_i^+)^2+(w_{i1}^+)^2)\le1$, where $w_{i1}^+$ is the updated first input coordinate.
\end{prop}
\begin{proof}
The reduced scalar update has step coefficient $\eta=h/2$.
Use the \hyperref[par:carrier-cutoff]{common cutoff} $k_1$ and take $m\ge2k_1$.
Let $N_{\mathrm{sep}}$ be the number of scalar members and
$\rho_S,c_{\mathrm{sep}}>0$ their radius and gap coefficients.
For $2\le k<k_1$ take the $N_m$ members of
Lemma~\ref{lem:carrier-pairs} as targets, with $\rho_S=\kappa_{\mathrm{pair}}$ and
$c_{\mathrm{sep}}=c_0$. Off $J$ their half-coordinates
$(u_i,v_i)=(\lambda,-\lambda/m)$ give
$(\bar a_i,\bar w_i)=(\lambda-\lambda/m,\lambda+\lambda/m)$.
On $J$, the lemma gives $\lambda/2\le u_i\le2\lambda$ and
$0<v_i<u_i$, so $\lambda/2\le\bar a_i=u_i+v_i\le4\lambda$ and
$0<\bar w_i=u_i-v_i<\bar a_i$.
For $k_1\le k\le m$ take the targets of
Lemma~\ref{lem:three-scalar-moments}, with the bounds on $J$ in
\eqref{eq:joint-three-sums}. The units off $J$ have
parameters $(\lambda,\lambda)$ for $k\le m/2$, and
$(\lambda,-\lambda)$ for $k>m/2$. In this branch take
$\rho_S=\kappa_{\mathrm{mom}}$ and $c_{\mathrm{sep}}=c_{\mathrm{dig}}$.
In all cases
$\log_2 N_{\mathrm{sep}}=\Theta_h(k\log_2 m)$. By the respective lemmas, the
three sums of $\bar a_i^2,\bar a_i\bar w_i,\bar w_i^2$ over $J$ are
common. The root scale in each branch
can be taken at most $1/100$. For every two witnesses in different
scalar target balls of radius $\rho_S/m$ there is a common
curriculum of length $O_h(1+\log_2 m)$ with terminal gap $>2c_{\mathrm{sep}} k/m$.

\paragraph{A common first step.}
Choose $0<\tau_{\mathrm{bg}}\le\min(\lambda,\rho_S/4)$.
In the range $k_1\le k\le m/2$ change the positive background targets to
$(\widehat a_i,\widehat w_i)=(\lambda,\lambda+\tau_{\mathrm{bg}}/m)$.
Use $(\widehat a_i,\widehat w_i)=(\bar a_i,\bar w_i)$ elsewhere.
Write $w_{i1},w_{i2}$ for the projections of $w_i$ on $e_1,e_2$.
A negative background unit has $(a_i,w_{i1},w_{i2})=(\lambda,-\lambda,-\lambda)$ at the root. For the remaining units choose
trial values $(s_{\taskB,1},s_{\taskB,2})\in[-2\eta,-\eta]^2$ as specified below and let
$\rho_{\mathrm{in}}=\eta/8$. Put $t_i^{\mathrm{inv}}=-s_{\taskB,1}-\rho_{\mathrm{in}}s_{\taskB,2}$ on $J$
and $t_i^{\mathrm{inv}}=-s_{\taskB,1}$ on the positive background. Set
\begin{equation}\label{eq:joint-preimage}
 \binom{a_i}{w_{i1}}
 =\frac1{1+s_{\taskB,1}t_i^{\mathrm{inv}}}\begin{pmatrix}1&t_i^{\mathrm{inv}}\\ -s_{\taskB,1}&1\end{pmatrix}
       \binom{\widehat a_i}{\widehat w_i},\quad
 w_{i2}=\begin{cases}
       \rho_{\mathrm{in}}w_{i1},&i\in J,\\
       -\lambda,&i\text{ in the positive background}.
     \end{cases}
\end{equation}
The inverse maps preserve positivity. Each is the inverse of
$M_i=\left(\begin{smallmatrix}1&-t_i^{\mathrm{inv}}\\s_{\taskB,1}&1\end{smallmatrix}\right)$,
where $-s_{\taskB,1},t_i^{\mathrm{inv}}\le1/8$. Each inverse has maximum row sum at most two.
Consequently the root coordinates have magnitude at most $8\lambda$.
For each trial $(s_{\taskB,1},s_{\taskB,2})$, both $a_i$ and $w_{i1}$ on $J$ are fixed linear
combinations of $\bar a_i,\bar w_i$. Each of $\sum_J a_i^2$,
$\sum_J a_i w_{i1}$ and $\sum_J w_{i1}^2$ is therefore a linear combination
of the three common target sums, with coefficients shared by all members. Write $F_1,F_2$ for the two resulting root
responses. The contributions of $J$ to $mF_1,mF_2$ are
$\sum_J a_i w_{i1}$ and $\rho_{\mathrm{in}}\sum_J a_i w_{i1}$.
The background is common. Therefore the equation
\[
             (s_{\taskB,1},s_{\taskB,2})=-\eta(1+F_1,1+F_2)
\]
is the same vector fixed-point equation for all members.

Both responses lie in $[0,64\lambda^2]$, so this map preserves
the closed rectangle. For two trial pairs at maximum-norm distance $\delta_{\mathrm{pair}}$,
$\|M_i-M_i'\|_\infty\le2\delta_{\mathrm{pair}}$. The inverse difference
identity gives $\|M_i^{-1}-(M_i')^{-1}\|_\infty\le8\delta_{\mathrm{pair}}$.
Thus the coordinates differ by at most $32\lambda\delta_{\mathrm{pair}}$
and either mean product by at most $512\lambda^2\delta_{\mathrm{pair}}$. Since $512\eta\lambda^2<1/2$, the map
contracts. Use its unique fixed point in~\eqref{eq:joint-preimage}.

At each member, $w_i=b_i p$ on $J$ with $p=(1,\rho_{\mathrm{in}})$
and $b_i=w_{i1}>0$. The contributions of these units to $mf(x)$ and
$m^2K(x,x')$ are respectively
\begin{align}
 &(p^\top x)_+\sum_J a_i b_i,\nonumber\\
 &(p^\top x)_+(p^\top x')_+\sum_J b_i^2+
 \ind{p^\top x>0}\ind{p^\top x'>0}\langle x,x'\rangle\sum_J a_i^2 .
 \label{eq:carrier-ray}
\end{align}
The common Gram matrix on $J$ and common parameters off $J$ prove
full-domain matching. If the background is nonempty it occupies a
single additional ray and has a common sum of squared output weights
there. Inverting the same nonsingular map on $J$ preserves the number
$N_{\mathrm{sep}}$ of distinct members.

\paragraph{Witnesses through either first task.}
For $s_j=\eta(y_j-F_j)$ the exact update is
\[
 \begin{aligned}
 a_i^+&=a_i+s_1(w_{i1})_++s_2(w_{i2})_+,\\
 w_{i1}^+&=w_{i1}+s_1a_i\ind{w_{i1}>0},&
 w_{i2}^+&=w_{i2}+s_2a_i\ind{w_{i2}>0}.
 \end{aligned}
\]
At a member both first tasks give $s_2=s_{\taskB,2}$. Task $\taskB$ also
gives $s_1=s_{\taskB,1}$, so its child has
$(a_i^+,w_{i1}^+)=(\widehat a_i,\widehat w_i)$ on all units, including
the frozen negative background. On $J$ equation~\eqref{eq:joint-preimage}
gives $a_i\ge\bar a_i$, $w_{i1}\ge-s_{\taskB,1}\bar a_i$ and $a_i\ge w_{i1}$.
For the last inequality, subtract the two numerators to obtain
$(1+s_{\taskB,1})(\bar a_i-\bar w_i)-\rho_{\mathrm{in}}s_{\taskB,2}\bar w_i>0$.
At the root each $i\in J$ has $w_{i1}\ge\eta\lambda/2$ and
$w_{i2}\ge\rho_{\mathrm{in}}\eta\lambda/2$. After either first task,
\begin{equation}\label{eq:carrier-first-gates}
 w_{i2}^+=\rho_{\mathrm{in}}w_{i1}+s_{\taskB,2}a_i\le-(\eta-\rho_{\mathrm{in}})\lambda/2
 \quad(i\in J).
\end{equation}
Positive background units have $w_{i1}\ge\widehat w_i\ge\lambda$ and
$w_{i2}=-\lambda$. Negative background units have $w_{i1}=w_{i2}=-\lambda$.
For $k_1\le k\le m/2$, at least half the units are positive background
units with $a_i,w_{i1}\ge\lambda$. For $k>m/2$ in the large-$k$ branch,
each unit of $J$ has $a_i\ge\lambda/2$ and $w_{i1}\ge\eta\lambda/2$.
All contributions to $F_1$ are nonnegative, so $F_1\ge\eta\lambda^2/8$
in both cases.

Let a real witness $\vartheta$ differ from its member by at most $\zeta\le\kappa_2/m$
in each of the $3m$ original coordinates, with $\kappa_2\le\lambda$.
For large $m$ the witness and the member have the same initial activation
patterns. Their initial coordinates have magnitude below one, so their
initial predictions differ by at most $2\zeta$ on each input. Each residual factor $s_j$ changes by at most $2\eta\zeta$ from its member
value of magnitude at most $2\eta$. Hence the updated coordinates differ
by at most $L_\eta\zeta$, where $L_\eta=1+8\eta$. Thus all second
projections are strictly negative after either first task
by~\eqref{eq:carrier-first-gates}. They stay fixed on all suffixes.
The first input now follows exactly the scalar recursion with step coefficient
$\eta$. In particular the $2m$ coordinates $(a_i^+,w_{i1}^+)_{i=1}^m$
after $\taskB$ lie within $(\tau_{\mathrm{bg}}+L_\eta\kappa_2)/m$ of
the scalar member $(\bar a_i,\bar w_i)_{i=1}^m$. Take
\begin{equation}\label{eq:carrier-child-radius}
               \tau_{\mathrm{bg}}+L_\eta\kappa_2<\rho_S .
\end{equation}
Each projected child lies in the corresponding scalar ball. For two
witnesses from distinct planar members' balls, choose a common curriculum
separating their projected children and prepend $\taskB$. Its terminal gap on $e_1$ is
$>2c_{\mathrm{sep}} k/m$. Take $c_2$ to be the smaller of the two
branches' gap coefficients $c_{\mathrm{sep}}$.

Each unit of $J$ crosses on either first edge. To prove $C^\cup(\vartheta)=J$,
it remains to check the background. Negative background units are frozen from the root.
At the unperturbed initialization a positive background unit satisfies
\[
 w_{i1}-a_i=\frac{\widehat w_i-\widehat a_i}{1-s_{\taskB,1}}
 =\frac{\delta_{\rm bg}}{m(1-s_{\taskB,1})},\qquad
 \delta_{\rm bg}=
 \begin{cases}
  2\lambda,&2\le k<k_1,\\
  \tau_{\mathrm{bg}},&k_1\le k\le m/2 .
 \end{cases}
\]
Reduce $\kappa_2$ so $2\kappa_2<\delta_{\rm bg}/(1+2\eta)$ as well.
Then $w_{i1}-a_i,w_{i1}+a_i>0$ throughout the root ball.
At either first task these quantities acquire the factors
$1-s_1,1+s_1$, both positive since $|F_1|<1$ at the root.
Every first child of a member has coordinate bound
$8\lambda(1+4\eta)$. The bound for witnesses increases by only
$L_\eta\zeta$ and is below $1/4$ for large $m$. Thus at either child of every witness,
$m^{-1}\sum_i((a_i^+)^2+(w_{i1}^+)^2)<2(1/4)^2<1$. Lemma~\ref{lem:scalar-cone} preserves all
positive background units on either suffix tree. This proves the
crossing claim, including $k=m$ when the background is empty.
One first step increases the scalar horizon by one. For any ordered
orthonormal pair in the plane, transform the inputs and member
weights by the same orthogonal map. A coordinate perturbation of
size $\zeta$ has projection at most $\sqrt2\,\zeta$ on either
rotated axis. Dividing the radius coefficient by $\sqrt2$ gives the
same conclusions in the original parameter coordinates.
\end{proof}

\begin{lem}[Distinct parameters at every crossing unit]\label{lem:carrier-rotation}
Suppose $k\ge2$ and a finite family of distinct members is identical
off a $k$-element set $J$. At every member write $w_i=b_i p$ on $J$,
where $p\ne0$ is the same vector and every $b_i>0$. Given any $\tau_{\mathrm{rot}}>0$,
one rotation $R\in SO(k)$ applied to the two columns $(a_i)_{i\in J}$
and $(b_i)_{i\in J}$ moves each member by less than $\tau_{\mathrm{rot}}$ in original
coordinate sup norm, preserves its full-domain function and NTK,
and makes every pair of members differ on every unit of $J$.
\end{lem}
\begin{proof}
In a neighborhood of the identity the rotated coefficients $Rb$ are
positive for every member, since the family is finite. The rotation
preserves each member's Gram matrix of the two columns. Thus the
unit contributions in~\eqref{eq:carrier-ray}, summed on $J$, are
unchanged for every input and input pair.

For each pair of distinct members choose a nonzero difference
vector $z$ from one of its two columns on $J$. For a fixed index $i$
the condition $(Rz)_i\ne0$ defines an open dense subset of $SO(k)$.
Indeed, if $(Rz)_i=0$, some component $(Rz)_j$ is nonzero. Left
multiplication by an arbitrarily small nonzero rotation in the
$(i,j)$ plane makes the $i$th component nonzero. Intersect these
open dense sets over all pairs and all $i\in J$. The intersection is
dense since there are only finitely many conditions. It meets the
identity neighborhood where $Rb>0$ and every member moves by less
than $\tau_{\mathrm{rot}}$, which exists by continuity. Use the same $R$ for every
member. Each selected column difference is now nonzero at every index
of $J$, and every unit off $J$ still has identical parameters.
\end{proof}

\begingroup
\renewcommand{\proofname}{Proof of Theorem~\ref{thm:carrier-appendix}}
\begin{proof}
Use the scalar and planar families of
Propositions~\ref{prop:carrier-scalar} and~\ref{prop:carrier-plane}.
In either proposition denote the established radius coefficient
by $\kappa_b$ and its gap coefficient by $c_b$.
On $J$ the scalar input weights are positive, so $p=1$. In the planar
input frame, \eqref{eq:joint-preimage} gives $w_{i2}=\rho_{\mathrm{in}}b_i$,
hence $p=(1,\rho_{\mathrm{in}})$. Apply Lemma~\ref{lem:carrier-rotation} with
$\tau_{\mathrm{rot}}=\kappa_b/(4m)$ in original parameter coordinates. The closed
$\kappa_b/(2m)$ ball about each rotated member is contained in
its former $\kappa_b/m$ ball. Thus every witness keeps the exact
crossing set $J$, including the specified planar first-edge behavior.
For any two such witnesses from different balls a common observation
still separates their responses by more than $2c_bk/m$.
The bound on the displacement of each member preserves a uniform root coordinate
bound. The family and rotation may depend on $m,k,h$ and are chosen
before either $\zeta$ or $\varepsilon$.

At $\varepsilon\le c_bk/m$, fix the witnesses used by any candidate
code, one per member as in~\eqref{eq:code-correctness}. Two different
members would require disjoint closed prediction intervals at their
common separating observation. Hence distinct members need distinct
messages. Conversely, their finite public indices replay the members
exactly, including at $\varepsilon=0$. This yields
$\bits_T(\varepsilon)=\lceil\log_2|\mathcal M|\rceil$.
The one-unit assertion is Proposition~\ref{prop:single-variable-unit}.
Take the minima of the positive radius and gap coefficients over the
finitely many branches, including the scalar one-bit example, and the maxima
of the horizon coefficients and coordinate bounds.
\end{proof}
\endgroup

\begin{table}[htbp]
\centering\small
\begin{tabular}{@{}p{.19\linewidth}p{.39\linewidth}p{.36\linewidth}@{}}
\hline
Branch & Parameter choices in order & Uniform estimate used to choose the next parameter\\
\hline
Paired scalar units &
Fix $\eta,k_1$, then a small $\lambda$, then a small $\kappa_{\mathrm{pair}}/\lambda$.
Increase $m$ with $k<k_1$. &
Threshold error
$O_\eta(N_m^{-15}+\lambda^2(k/m+m^{-2})+\kappa_{\mathrm{pair}}/(m\lambda))$
is $o(w_1^z/N_m)$.\\[3pt]
Encoding triples &
Fix $h$, then $M_2,M_1,\delta_h$ and $\lambda_*$. Fix $0<\lambda\le\lambda_*$ for
the threshold and energy bounds. Take $\kappa,c$ at that scale, set
$\kappa_{\mathrm{shift}}=\min(\kappa,\lambda)$, then take $m$ large. &
Each new ball lies within $5\kappa_{\mathrm{shift}}/(16m)$ of the original member.
Lemma~\ref{lem:small-scale} gives a terminal gap $>2ck/m$ for
witnesses from different members' balls.\\[3pt]
Two inputs &
Use the scalar targets at $\eta=h/2$ with fixed $\lambda,\rho_S,c_{\mathrm{sep}}$.
Choose $\tau_{\mathrm{bg}}$, then $\kappa_2$, then take $m$ sufficiently large. &
After $\taskB$ the projected child differs from its scalar target by
at most $(\tau_{\mathrm{bg}}+L_\eta\kappa_2)/m<\rho_S/m$.\\[3pt]
Individual unit differences &
Fix the finite family for $m,k,h$, then choose one $R$ for all
members. Use radius $\kappa_b/(2m)$ before choosing $\zeta,\varepsilon$. &
Each member moves by less than $\kappa_b/(4m)$. The two-witness
separation remains strictly greater than $2c_bk/m$.\\
\hline
\end{tabular}
\caption{Order of the choices and comparison errors in
Theorem~\ref{thm:carrier-appendix}.}\label{tab:carrier-order}
\end{table}
\subsection{Identification from the initial function and neural tangent kernel}\label{app:identification}

\begin{prop}[Identification at a fixed width]\label{prop:identification}
Let $d\ge2$. Among networks of the same width, the initial function and
NTK on the whole input space identify every network in general position
up to a permutation of its units.
\end{prop}
Proposition~\ref{prop:identification} assumes general position only for the input weights of the network being identified. Its output weights can take any real values, including zero.

\citet{phuong2020functional} consider architectures whose widths never increase, with at least two units in the last hidden layer and one output. For each such architecture and each nonempty bounded open domain, they construct a target ReLU network such that any network of the same architecture satisfying their genericity conditions and agreeing with it on that domain differs only by permutations and positive rescalings.

For irreducible single-output, single-hidden-layer $\tanh$ networks, the function determines the weights up to permutations and sign flips \citep{sussmann1992uniqueness}. For shallow ReLU networks, positive collinear augmented input weights obstruct local identifiability \citep{stock2023embedding}. For deep fully connected ReLU networks under conditions on their linear regions and neuron boundaries, the boundaries of activation regions identify hidden-layer weights and biases up to permutations and positive rescalings, outside a measure-zero set of such networks \citep{rolnick2020reverse}.

\begin{proof}
For a nonzero input weight put $r_i=\|w_i\|_2$ and $n_i=w_i/r_i$ in this proof. For a unit direction $n$, write $J_n(x)=\ind{n^\top x>0}$. Direct differentiation of the two parameter blocks gives
\begin{align}
 mf_\theta(x)&=\sum_i a_i r_i(n_i^\top x)_+, \nonumber\\
 m^2 K_\theta(x,y)&=\sum_i r_i^2(n_i^\top x)_+(n_i^\top y)_+
      +(x^\top y)\sum_i a_i^2J_{n_i}(x)J_{n_i}(y).
 \label{eq:identifying-kernel}
\end{align}
Both sums omit units with $w_i=0$, by the derivative convention at zero.

First recover the oriented rays of the input weights. For each unit direction $n$ form its \emph{ray matrix}
\[
 \mathsf A_n=\sum_{i:n_i=n}(r_i^2 nn^\top+a_i^2 I_d),
\]
with value zero on a missing ray. Consider two networks with equal kernels. Choose a point on $n^\perp$ outside all other activation hyperplanes of both networks. The excluded intersections are finitely many proper subspaces of $n^\perp$. For fixed $y$, \eqref{eq:identifying-kernel} is linear in $x$ on each open region. At the chosen point the change in the coefficient of $x$ in $m^2K_\theta(x,y)$, from $n^\top x<0$ to $n^\top x>0$, is $\mathsf A_n y$ for $n^\top y>0$, and $-\mathsf A_{-n}y$ for $n^\top y<0$. If the ray $n$ occurs, then $n^\top\mathsf A_n y>0$ throughout the first half-space. Equality of the kernels therefore forces a unit on the same oriented ray in the other network. The two ray matrices agree because their linear maps agree on an open set. Applying the argument from both networks recovers exactly the same rays.

For a unit tangent vector $t\perp n$, $t^\top\mathsf A_n t$ gives the sum of $a_i^2$ on the ray. Subtracting this value from $n^\top\mathsf A_n n$ gives the sum of $r_i^2$. The network being identified has $m$ distinct oriented rays, so at width $m$ the other network also has one unit per ray. The two sums thus determine $w_i$ and $|a_i|$. The gradient jump of $mf_\theta$ across the same point, from the negative to the positive side, is $a_i r_i n$. This fixes the sign when $a_i\ne0$.
\end{proof}
\subsection{Approximate matching in general position}\label{app:general-crossings}

\begin{prop}[Fine accuracy in general position]\label{prop:general-crossings}
Take $X=(e_1,e_2)$ in $\R^2$, $y_{\taskA}=(1,-1)$, $y_{\taskB}=(-1,-1)$
and $0<h\le1/16$. There are positive $C,c,\kappa$ depending only on $h$
with the following property. For all sufficiently large $m$, every
$1\le k\le m$ and every $0<\zeta\le\kappa/m$, there is a finite family
$\mathcal M$ in general position with uniformly bounded root coordinates.
It contains a reference $\theta_*$ such that, writing $\mathbb B_2$ for
the closed Euclidean unit ball, every $\theta\in\mathcal M$ satisfies
\begin{equation}\label{eq:general-matching}
 \sup_{x\in\mathbb B_2}|f_\theta(x)-f_{\theta_*}(x)|\le C\zeta,
 \qquad
 \sup_{x,y\in\mathbb B_2}m|K_\theta(x,y)-K_{\theta_*}(x,y)|\le C(\zeta+1/m).
\end{equation}
The effective-kernel error is at most $C\zeta$ for $k<k_1(h)$, with the cutoff $k_1(h)$ of the constructions below. On a full tree of horizon $T=O_h(\log_2 m)$ with $S_T=\Theta_h(1)$, all real witnesses in the members' closed $\zeta$-balls have the same $k$ crossing units. These units switch off at $e_2$ after either first task. For any two witnesses from distinct members' closed
$\zeta$-balls, a common nonempty curriculum gives responses at $e_1$
more than $2ck/m$ apart. Thus $\chi_\star=k$, and for
$0\le\varepsilon\le ck/m$ the full tree requires
$\bits_T(\varepsilon)=\lceil\log_2|\mathcal M|\rceil=\Theta_h(k\log_2 m)$.
The same bit count holds for residual-relative tolerance with $0<c_{\mathrm{res}}\le ck/m$ and any $s_{\mathrm{res}}>0$.
At $\varepsilon\ge C\zeta$ one message suffices for all root predictions.
\end{prop}

Throughout this subsection use the inputs, labels and step coefficient $h$
of Proposition~\ref{prop:general-crossings}, and write $\eta=h/2$.
In \eqref{eq:identifying-kernel} each unit contributes a continuous
product and a product of two indicators with coefficient
$a^2\langle x,y\rangle$ to $m^2K(x,y)$. Let $W_{\mathrm{rot}}$ bound $|a|$ and
$\|w\|_2$ in the constructions below. Rotating each nonzero $w$ by at
most $\zeta/[4(1+W_{\mathrm{rot}})]$ moves it by at most $\zeta/4$ in Euclidean norm.
On the unit ball each activation then changes by at most $\zeta/4$.
Summing the product differences bounds the change in the function by
$W_{\mathrm{rot}}\zeta/4$ and in the continuous NTK term by $W_{\mathrm{rot}}\zeta/(2m)$. The indicator
term can jump at a moved activation hyperplane.

\begin{lem}[Splitting the rays of the inverse image]\label{lem:general-coarse}
For sufficiently large $m$ and $k_1(h)\le k\le m$, take the planar
family with the adjusted scalar targets in Proposition~\ref{prop:carrier-plane}.
There is a $\kappa>0$ depending only on $h$ such that for every
$0<\zeta\le\kappa/m$ the input weights can be perturbed to give a
family $\mathcal M$ in general position. On the unit ball the pairwise function
error is $O_h(\zeta)$, and on its square the pairwise effective-kernel
error is $O_h(\zeta+1/m)$. Its size satisfies $\log_2|\mathcal M|=\Theta_h(k\log_2 m)$,
and its root coordinates are uniformly bounded.

On the full tree of Proposition~\ref{prop:carrier-plane}, every witness in
every closed $\zeta$-ball has the same crossing set $J$ of size $k$.
The units of $J$ switch off at $e_2$ after either first task.
Any two witnesses from distinct members' balls admit a common curriculum
starting with $\taskB$ whose terminal responses at $e_1$ differ by more
than $2c_2 k/m$, with $c_2$ from Proposition~\ref{prop:carrier-plane}.
The output scale satisfies $S_T=\Theta_h(1)$. Each witness has predictions
in $[-1,1]$ on both training inputs throughout the tree.
\end{lem}

\begin{proof}
By Proposition~\ref{prop:carrier-plane}, the units of $J$ lie on one
ray and the background, if present, occupies a second common ray.
On each ray the total mass $\sum a_i^2$ is the same across members.
The unrotated family is matched. Its kernel indicator terms agree by
\eqref{eq:identifying-kernel}, since both the ray directions and their
masses agree. Subtraction gives equality of the continuous kernel terms
as well.

For each original ray direction choose an angular interval of positive length
less than $\pi$ within angle $\zeta/[4(1+W_{\mathrm{rot}})]$ of it.
Use the same intervals for all members and choose them disjoint modulo
$\pi$. This is possible even for antipodal rays by placing their
intervals on opposite sides of the shared angle modulo $\pi$.
On each interval distribute its common total mass uniformly. In each
member partition the interval into consecutive pieces of masses $a_i^2$
for the units of positive mass. Rotate each such input weight to the
midpoint of its piece, preserving its length and the output weight.
For zero-mass units choose distinct unused directions inside the interval,
also when the entire ray has zero mass. All input weights remain nonzero
and their new directions are distinct modulo $\pi$.

Fix $x,y$ in the unit ball. A zero input makes the indicator product in~\eqref{eq:identifying-kernel} vanish.
Otherwise each input's active directions form an open semicircle. On an interval
shorter than $\pi$, each semicircle cuts out at most one subinterval. Their
intersection gives the directions active at both inputs. Every partition piece wholly inside or outside this subinterval
contributes the same mass before and after concentrating its mass at its
midpoint. Only the pieces cut by the two endpoints can contribute an error.
The discrepancy is at most $2W_{\mathrm{rot}}^2$, including when a
midpoint is exactly on a strict activation boundary. This bound is
independent of the interval length. Since there are at most two angular intervals, comparing both members
with the same uniform measure on each interval bounds their total
discrepancy by $8W_{\mathrm{rot}}^2$. Since $|\langle x,y\rangle|\le1$,
the pairwise difference of the indicator terms in $mK$ is at most
$8W_{\mathrm{rot}}^2/m$. Multiplying the continuous NTK bound by $m$ gives $W_{\mathrm{rot}}\zeta/2$
for the change in $mK$'s continuous term. The function bound likewise
gives $O_h(\zeta)$ between members.

Each rotated initialization is within $\zeta/4$ of the original initialization in the
coordinate sup norm. Take $5\kappa/4\le\kappa_2$. Every closed $\zeta$-ball about a
rotated initialization then lies in the original $\kappa_2/m$ ball. Apply
Proposition~\ref{prop:carrier-plane} there to obtain the claimed crossing
set, the first-edge signs and the strict separation. In particular two
different original members cannot yield the same rotated initialization, since
it would be a witness in both balls. Thus all original members remain distinct. The input weight lengths and
output weights are unchanged, so the root coordinates remain uniformly bounded.

Proposition~\ref{prop:carrier-plane} gives $F_1\ge\eta\lambda^2/8$
before rotation. The $O_h(\zeta)$ rotation error leaves a positive
lower bound depending only on $h$ for large $m$. Every witness in a
contained ball has root coordinates of magnitude at most
$8\lambda+\kappa_2/m<1$, so both root predictions have magnitude below
one. After either first task the same proposition gives zero response
on the second input and the scalar recursion at step $\eta$ on the first.
Its initial energy satisfies $m^{-1}\sum_i((a_i^+)^2+(w_{i1}^+)^2)\le1$.
Lemma~\ref{lem:scalar-cone} bounds the absolute first response by one
on either suffix tree. These bounds on all witnesses and the lower
bound at the member roots give $S_T=\Theta_h(1)$.
\end{proof}

\begin{lem}[One-step separation in general position]\label{lem:general-bounded}
There exists $\kappa=\kappa(h)>0$ such that for all sufficiently large $m$,
every $1\le k<k_1(h)$ and $0<\zeta\le\kappa/m$ admit a family in general position with
$1+\lfloor m/(2k)\rfloor$ members. Its function and NTK errors on the
unit ball are $O_h(\zeta)$. The one-step tree has exactly the same $k$
crossing units in every closed $\zeta$-ball, and the responses after
$\taskB$ in distinct balls are separated by a positive constant times $k/m$.
\end{lem}

\begingroup
\renewcommand{\proofname}{Proof of Lemma~\ref{lem:general-bounded} and Proposition~\ref{prop:general-crossings}}
\begin{proof}
Use $G_1=\lfloor(m-k)/12\rfloor$
groups of twelve units. For each member $\psi=jk/m$,
$0\le j\le\lfloor m/(2k)\rfloor$, assign $t=\psi,-\psi,-\psi$
to the directions $(1,1),(2,-1),(-1,2)$, respectively, and $-t$ to each
opposite direction. On each ray pair output weights $+1,-1$ with the
direction vector multiplied by $\ell_+(t),\ell_-(t)$, respectively, where
\[
 \ell_\pm(t)=(\sqrt{1-t^2}\pm t)/2 .
\]
Add $k$ copies of $(1,1/2,\eta/8)$ and fill with $(0,-1,-1)$.
The factors satisfy $\ell_+-\ell_-=t$ and $\ell_+^2+\ell_-^2=1/2$.
Each pair of opposite directions gives a linear contribution to $mf(x)$.
These contributions sum to zero in each group because $(1,1)=(2,-1)+(-1,2)$. Both terms of \eqref{eq:identifying-kernel}
have fixed sums on each ray. The common root responses are
$F_1=k/(2m)$ and $F_2=k\eta/(8m)$.

For either first task $\ell$, the residual factors $s_j=\eta(y_{\ell,j}-F_j)$
satisfy $|s_j|\le2\eta$. Every group projection has
magnitude at least $(\sqrt3-1)/4>2\eta$ at the root. Its sign survives
the step since the output weights have magnitude one. The $k$ specified
units keep positive first projections and their second projections
become at most $\eta/8-\eta<0$. The filler units stay inactive.
For group unit $i$ with input projections $w_{i1},w_{i2}$ and $w_{i1}>0$,
its contribution to $mF_\theta(\taskB,1)$ is
\[
 (1+s_1^2)a_iw_{i1}+s_1(a_i^2+w_{i1}^2)
   +s_2 w_{i1}(w_{i2})_+ +s_1s_2 a_i(w_{i2})_+ .
\]
In each group $\sum_{i:\,w_{i1}>0}a_iw_{i1}=0$. The sum of $a_i^2+w_{i1}^2$
over units active at $e_1$ and that of $w_{i1}w_{i2}$ over jointly active units
are fixed on each ray. Joint activity occurs only on $(1,1)$, where $\sum a_iw_{i2}=\psi$.
Thus $F_\theta(\taskB,1)$ has slope $(G_1/m)s_1s_2$ in $\psi$.
For large $m$, $G_1/m\ge1/25$ and $|s_1|,|s_2|\ge\eta$ on $\taskB$,
so adjacent members differ by at least $\eta^2 k/(25m)$.

All root and child signs have uniform strict margins. On a bounded neighborhood with fixed root signs, the root
responses are averages of Lipschitz products with a common coordinate
bound. Thus the changes in the responses and in $s_1,s_2$ are at most a
constant times the root perturbation. The gradient step in
Section~\ref{sec:setting} then gives the same bound for
the child coordinates and their responses, with a constant $L_h$
independent of $m$. The closed $2\kappa/m$ balls therefore preserve the $k$
crossings and reduce the between-member gap by at most $4L_h\kappa/m$.
Take $\kappa$ small enough to retain a gap greater than $\eta^2 k/(50m)$.
Rotate the input weight of each unit to a new direction
common to all members within angle $\zeta/[4(1+W_{\mathrm{rot}})]$, avoiding all collinearities.
The fixed output weights keep the indicator terms equal across members.
The rotation bounds give pairwise errors $O_h(\zeta)$ for $f$ and
$O_h(\zeta/m)$ for the NTK $K$, hence $O_h(\zeta)$ for $mK$. The rotated $\zeta$-balls
lie in the original $2\kappa/m$ balls. On this one-step tree, for bounded $k$,
$\log_2|\mathcal M|=\log_2(1+\lfloor m/(2k)\rfloor)=\Theta_h(k\log_2 m)$.

In this one-step family the root and child coordinates are uniformly
bounded. The extreme parameters $\psi$ are at least $1/4$ apart
for large $m$. The slope at $(\taskB,1)$
therefore gives a width-independent response span, and rotation changes
each response by $O_h(\zeta)$. This proves $S_1=\Theta_h(1)$.
At the separating step the unperturbed first root response is $k/(2m)$.
For large $m$ the $O_h(\zeta)$ change on the witness balls keeps its
magnitude below one, so the absolute residual is at most two.
This gives the bounded-$k$ estimates for the proposition.

For $k\ge k_1(h)$ apply Lemma~\ref{lem:general-coarse}. It gives
$S_T=\Theta_h(1)$ and bounds every witness prediction at the parent
of a separating observation by one in absolute value. Since the label
has magnitude one, each pre-update residual has magnitude at most two.
In either family take any member as $\theta_*$. Use the smaller
radius coefficient and choose $C$ to cover both branches
in \eqref{eq:general-matching}.

For any other ordered orthonormal pair in the plane, use the construction
at radius $\sqrt{2}\,\zeta$. Choose the orthogonal map that sends $e_1,e_2$ to
the new ordered inputs. Apply it to every input weight. A coordinate perturbation of size $\zeta$
pulls back to one of size at most $\sqrt{2}\,\zeta$. Inner products and activation signs are invariant under the map, so the
updates commute with it. Predictions and kernel values agree at
corresponding inputs on the unit ball. Reducing $\kappa$ by a factor $\sqrt{2}$ and enlarging $C$
therefore gives the same bounds in the new coordinates.

Take $4c<\min\{2c_2,\eta^2/50\}$, using the gap coefficients for
$k\ge k_1(h)$ and $k<k_1(h)$, respectively. Decrease $\kappa$ if
necessary so that $C\kappa\le c$. At a separating observation the two
absolute tolerance radii sum to at most $2ck/m$, and the two
residual-relative radii sum to at most $4ck/m$. The separating curriculum is nonempty, so these radii are independent
of the root tolerance scale $s_{\mathrm{res}}$. Strict packing (Appendix~\ref{app:budgets}) requires a distinct
message for each member, and its index permits exact replay. Truncation
toward zero gives a grid witness in each closed ball, where every witness
has the same $k$ crossing units. Thus $\chi_\star=k$. For root predictions
alone the reports $f_{\theta_*}(e_j)$ serve all members at error
$\varepsilon\ge C\zeta$, taking each member as its own witness.
\end{proof}
\endgroup
\counterwithout{theorem}{subsection}
\counterwithin{theorem}{section}
\section{The rank criterion without crossings}\label{app:rank}
\subsection{Member bits without crossings and the rank of the inputs}\label{app:zero-rank}

\paragraph{One step without crossings.}
Write $F_j=f_\theta(x_j)$ and $H=mK_\theta$ for the response and effective kernel at the start of a step on task $\ell$. For each activation pattern $\pi$, the pattern mixed moment $\Omega_\pi$ and the pattern update vector $g_\pi$ are given by
\[
 M_\pi=\frac1m\sum_{i:\pi^{(i)}=\pi}\theta_i\theta_i^\top
 =\begin{pmatrix} A_\pi&\Omega_\pi^\top\\\Omega_\pi&W_\pi\end{pmatrix},
 \qquad
 g_\pi=\frac hn\sum_j(\pi)_j(y_{\ell,j}-F_j)x_j .
\]
Here $M_\pi$ is a $D\times D$ matrix. Empty groups have zero moments. If every unit keeps its pattern, the next response is
\begin{equation}\label{eq:zero-step}
 F_j^+=F_j+\frac hn\sum_{j'=1}^n H(x_j,x_{j'})(y_{\ell,j'}-F_{j'})
       +\sum_{\pi:(\pi)_j=1}(x_j^\top g_\pi)(g_\pi^\top \Omega_\pi).
\end{equation}
Indeed, each unit in the group updates to $(a_i+w_i^\top g_\pi,w_i+a_i g_\pi)$. Multiplying the two new weights and averaging over the group with denominator $m$ gives
$\Omega_\pi^+=\Omega_\pi+(W_\pi+A_\pi I_d)g_\pi+(g_\pi^\top \Omega_\pi)g_\pi$.
Pattern preservation gives $F_j^+=\sum_{\pi:(\pi)_j=1}x_j^\top \Omega_\pi^+$.
Multiplying the inner product of $\nabla_\theta f_\theta(x_j)$ and $\nabla_\theta f_\theta(x_{j'})$ by $m$ gives
$H(x_j,x_{j'})=\sum_\pi(\pi)_j(\pi)_{j'} x_j^\top(W_\pi+A_\pi I_d)x_{j'}$,
which proves \eqref{eq:zero-step}. Two equal-width members with matching responses on $X$ and kernels on $X\times X$ have the same $g_\pi$ for each $\pi$. If both take this step without crossings, their response difference is the difference of the last terms.

\paragraph{A group of twelve units.}
Fix a finite $X$ with $\|x_j\|_2\le1$, choose linearly independent inputs $x=x_{j_x}$ and $x'$ in $X$, and fix $0<h\le1/16$. We construct a matched family whose pattern mixed moments range over a line segment. Write $\mathcal H(z)=z(z^\top x)$ and take $\alpha>0$ small enough that $(x+\alpha x')^\top x>0$. The projection of $d_{x,x'}=\mathcal H(x+\alpha x')-\mathcal H(x)$ onto $x^\perp$ is $\alpha[(x+\alpha x')^\top x]\operatorname{proj}_{x^\perp}x'\ne0$.
Choose $p_1,p_2$ with $p_1^\top x,p_2^\top x>0$ and $p_1^\top x'<0<p_2^\top x'$. Both sign regions are open and nonempty since $p\mapsto(p^\top x,p^\top x')$ is onto. Avoid the hyperplanes orthogonal to nonzero training inputs and, for $p_2$, the hyperplane $d_{x,x'}^\perp$. Choose $d_2>0$ small enough that $p_3=p_1+d_2p_2$ keeps every strict sign of $p_1$. Set $d_1=1$ and $d_3=-1$, so $\sum_i d_i p_i=0$.

For each $i\in\{1,2,3\}$ and sign $\xi\in\{-1,1\}$, two units have input weight $s_0\xi p_i$ and output weights
\begin{equation}\label{eq:zero-twelve}
 a_{\mathrm{sum}}=3s_0+\xi\psi d_i/s_0,\qquad
 a_1=\tfrac12(a_{\mathrm{sum}}-\sqrt{10s_0^2-a_{\mathrm{sum}}^2}),\qquad
 a_2=\tfrac12(a_{\mathrm{sum}}+\sqrt{10s_0^2-a_{\mathrm{sum}}^2}).
\end{equation}
Let $F^0$ be the width-twelve root response at $\psi=0$, where $(a_1,a_2)=(s_0,2s_0)$. It scales as $s_0^2$ and $F^0_{j_x}>0$. Choose $s_0>0$ so that $\|F^0\|_\infty<1/4$. By continuity, some $\psi_0>0$ gives real weights in $[s_0/2,3s_0]$ on all six directions throughout $[0,\psi_0]$. At width $m\ge12$, take $G_0=\lfloor m/12\rfloor$ groups with parameters $\psi_1,\ldots,\psi_{G_0}$ in this interval and fill the remaining positions with $(s_0,s_0 p_1)$. Write $\bar\psi=(\psi_1+\cdots+\psi_{G_0})/G_0$.

\paragraph{Matching on the full input space.}
On each direction, $a_1^2+a_2^2=5s_0^2$ and $s_0(a_1+a_2)=3s_0^2+\xi\psi d_i$. At any $z\in\R^d$ the change in one group's contribution to $mf_\theta(z)$ from $\psi=0$ is
$\psi\sum_i d_i[(p_i^\top z)_+-(-p_i^\top z)_+]=\psi(\sum_i d_i p_i)^\top z=0$.
The contribution from a pair in direction $p=\xi p_i$ to $m^2K_\theta(z,z')$ is
$2s_0^2(p^\top z)_+(p^\top z')_++5s_0^2\ind{p^\top z>0}\ind{p^\top z'>0}z^\top z'$,
including on the activation hyperplanes. Thus all members match.
For every pattern, $A_\pi,W_\pi$ are fixed. Each pair contributes $\psi d_i p_i$ to the change in $m\Omega_\pi$ from zero parameter, for either sign $\xi$. All pattern mixed moments therefore depend affinely on $\bar\psi$. Let $\pi_i$ be the pattern of $p_i$. Only $\pi_1=\pi_3$ and $\pi_2$ are active at $x$, and only $\pi_2$ of these is active at $x'$. For differences between two members this gives
\begin{equation}\label{eq:zero-pattern-line}
 \Delta \Omega_{\pi_2}=-\Delta \Omega_{\pi_1}=(G_0/m)d_2 p_2\,\Delta\bar\psi .
\end{equation}
Taking all parameters equal realizes every $\bar\psi\in[0,\psi_0]$. Since $x^\top p_2>0$, $x^\top \Omega_{\pi_2}$ specifies a point on this nondegenerate segment.

\paragraph{Two tasks that preserve every pattern.}
Let $E_x,E_{x'}$ be the standard basis vectors in label space for the inputs $x,x'$. With a width-independent amplitude $\tau_{\mathrm{lab}}>0$ the public labels are
\begin{equation}\label{eq:zero-labels}
 y_{\taskA}=F^0+\tau_{\mathrm{lab}}(E_x+\alpha E_{x'}),\qquad
 y_{\taskB}=F^0-\tau_{\mathrm{lab}}E_x .
\end{equation}
The common root response is $F_m=F^0+\frac{m-12G_0}{m}(F^{\mathrm{pad}}-F^0)$, where $F^{\mathrm{pad}}$ is the response of a single filling unit. Hence $F_m-F^0=O(1/m)$.
Set $\mu_X=\min_{i,j:x_j\ne0}|p_i^\top x_j|>0$ and $V_X=\max(1,\max_i\|p_i\|_2)$. On both tasks $\|g_\pi\|_2\le h\|F_m-F^0\|_\infty+(h/n)\tau_{\mathrm{lab}}(1+\alpha)$. First choose $\tau_{\mathrm{lab}}$ small enough that the labels have magnitude at most one and the last summand is less than half of $\min(\mu_X/6,1/(4V_X))$. At all sufficiently large widths the full bound is below this minimum. The initial projection magnitude on each nonzero input is at least $s_0\mu_X$. The step changes it by less than $s_0\mu_X/2$, since $a_i\le3s_0$. The new output weight exceeds $s_0/4$, since $\|w_i\|_2\le s_0V_X$. Zero inputs have identically zero projection.

To control a whole witness ball, use the norm $\|(a,w)\|_*=\max(|a|,\|w\|_2)$. A root perturbation of size $\zeta$ in each coordinate moves a unit by at most $\sqrt d\,\zeta$ in this norm. The root signs are preserved if $\sqrt d\,\zeta<\min(1,s_0\mu_X/2,s_0/4)$. Choose $W_0\ge1$ bounding the root unit norms plus one, uniformly in $m$. The product $a(w^\top x_j)_+$ is $2W_0$-Lipschitz on $\|(a,w)\|_*\le W_0$. Thus the root responses change by at most $2W_0\sqrt d\,\zeta$ and each $g_\pi$ by at most $2hW_0\sqrt d\,\zeta$. After either task the perturbed and unperturbed unit parameters differ in this norm by at most $(1+\|g_\pi\|_2+2hW_0^2)\sqrt d\,\zeta\le L_1\sqrt d\,\zeta$, where $L_1=2+2hW_0^2$. Choose $\delta>0$ so that the root signs are preserved at $\zeta=\delta$ and $L_1\sqrt d\,\delta<\min(1,s_0\mu_X/4,s_0/8)$. Every witness at $0\le\zeta\le\delta$ then keeps its pattern and has positive output weights at the root and both children. Its unit norms are at most $W_1=2W_0+1$, and its responses differ from its member's by at most $L\zeta$ at every observation, with $L=2W_1 L_1\sqrt d$.

\paragraph{Reading the mixed moment after one step.}
Write $F(\taskA,j)$ for the response at $x_j$ after one step on $\taskA$. By \eqref{eq:zero-step} and \eqref{eq:zero-pattern-line}, the common task $\taskA$ gives
\begin{equation}\label{eq:zero-slope}
 \Delta F(\taskA,j_x)=(G_0/m)\Lambda_m\,\Delta\bar\psi,\qquad
 \Lambda_m=d_2 p_2^\top[\mathcal H(g_{\pi_2})-\mathcal H(g_{\pi_1})].
\end{equation}
$\Lambda_m$ tends to $\Lambda_\infty=d_2(h\tau_{\mathrm{lab}}/n)^2p_2^\top d_{x,x'}\ne0$, since $g_{\pi_1}\to(h\tau_{\mathrm{lab}}/n)x$ and $g_{\pi_2}\to(h\tau_{\mathrm{lab}}/n)(x+\alpha x')$ by \eqref{eq:zero-labels} and $F_m\to F^0$. For two orthogonal unit inputs $X=(x,x')$, take $\alpha=1$, $p_1=x-x'$, $p_2=x+x'$, and $d_2=1/2$, so $p_3=(3x-x')/2$ and $d_{x,x'}=x'$. If $12\mid m$, then $F_m=F^0$, and both update vectors equal their limits. The residual factor $s$ of Section~\ref{sec:rank} is then $h\tau_{\mathrm{lab}}/2$. In this case
\begin{equation}\label{eq:zero-orthogonal}
 \Delta F(\taskA,j_x)=(h\tau_{\mathrm{lab}}/2)^2 (x')^\top\Delta \Omega_{(1,1)}
                   =\frac{h^2\tau_{\mathrm{lab}}^2}{96}\,\Delta\bar\psi .
\end{equation}
At widths not divisible by twelve, $(G_0/m)\Lambda_m$ tends to $h^2\tau_{\mathrm{lab}}^2/96$ as $m\to\infty$.

\paragraph{Packing the closed witness balls.}
Use members $\theta_{G_+}$ indexed by $G_+=0,\ldots,G_0$. Member $\theta_{G_+}$ sets the first $G_+$ group parameters to $\psi_0$ and the rest to zero. This uses a fixed finite set of unit parameters across widths. With $\Delta_*=\psi_0|\Lambda_\infty|/2$, \eqref{eq:zero-slope} separates the responses of members $\theta_{G_+},\theta_{G_+'}$ at $(\taskA,j_x)$ by at least $|G_+-G_+'|\Delta_*/m$ for all sufficiently large $m$. Set $\kappa=\min(\delta,\Delta_*/(8L))$ and $c=\Delta_*/8$. For every radius $0\le\zeta\le\kappa/m$, $r_{\mathrm{w}}=0$ is a valid bound on $\Sigma_1$, so $k_{\mathrm{c}}=k_{\min}^{\mathbb R}=0$. For $\zeta>0$ we also have $\chi_\star=\chi=0$. At $\zeta=0$ we take $\hat\theta=\theta$, so $\chi=k_{\mathrm{c}}=0$. Every witness has a nonnegative function on $\R^d$ at every node. The unit norm bound gives $S_1\le W_1^2$, and the common member root response $(F_m)_{j_x}\to F^0_{j_x}>0$ bounds $S_1$ away from zero.

Each witness changes its member's response by at most $L\zeta$. At $(\taskA,j_x)$ two distinct members' witnesses therefore differ by at least $3\Delta_*/(4m)$. This exceeds $2\varepsilon$ for $0\le\varepsilon\le c/m$. Their root response magnitudes are below one at all sufficiently large widths. Since the labels have magnitude at most one, each residual-relative tolerance at this observation is at most $2c_{\mathrm{res}}$. For $0<c_{\mathrm{res}}\le c/m$ the two witnesses' report intervals at this observation are likewise disjoint. Strict packing and exact replay by member index give
\begin{equation}\label{eq:zero-bits}
 \bits_1(\varepsilon)=\resbits_1(c_{\mathrm{res}})=\lceil\log_2(G_0+1)\rceil .
\end{equation}
At $\zeta=\kappa/m$ the coordinate alphabet has polynomial size. Take the worst case over families with fixed $n,d$, bounded root coordinates, and at least one grid witness with zero crossings for each member. Then $\chi_\star=0$, so Proposition~\ref{prop:grid-replay} gives the matching $O(\log_2 m)$ upper bound.

\begin{appcor}[Constant one-step error from $(f,K)$]\label{cor:fk-constant-error}
Fix $X$ in the unit ball with $\dim\operatorname{span}X\ge2$ and $0<h\le1/16$, and take the public labels~\eqref{eq:zero-labels} and matched family constructed above on the one-step tree $\Sigma_1=\{\varnothing,\taskA,\taskB\}$. There exist a training input $x=x_{j_x}\in X$, width-independent constants $c_{\mathrm{fk}}>0$ and $\zeta_{\mathrm{fk}}>0$, and an integer $m_0$ such that for every $m\ge m_0$, the two extreme members $\theta_0,\theta_{G_0}$ ($G_0=\lfloor m/12\rfloor$) are full-domain matched and satisfy, for every $0\le\zeta\le\zeta_{\mathrm{fk}}$ and every $\vartheta_0\in B_\infty(\theta_0,\zeta)$ and $\vartheta_{G_0}\in B_\infty(\theta_{G_0},\zeta)$,
\begin{equation}\label{eq:fk-gap}
 |F_{\vartheta_{G_0}}(\taskA,j_x)-F_{\vartheta_0}(\taskA,j_x)|\ge c_{\mathrm{fk}},
 \qquad
 c_{\mathrm{fk}}=\frac{\psi_0d_2}{24}\left(\frac{h\tau_{\mathrm{lab}}}{n}\right)^2 |p_2^\top d_{x,x'}|.
\end{equation}
For each $G_+=0,\ldots,G_0$ and each $0\le\zeta\le\zeta_{\mathrm{fk}}$, all real witnesses in $B_\infty(\theta_{G_+},\zeta)$ have zero crossings on both edges $\taskA,\taskB$. Since $\zeta_{\mathrm{fk}}>0$ is independent of width, $[0,\kappa/m]\subseteq[0,\zeta_{\mathrm{fk}}]$ for all sufficiently large $m$. Consequently, for any deterministic prediction rule that depends only on the public data and the shared full-domain initial function and NTK (even if the one-step task $\taskA$ is announced in advance), at least one of $\theta_0,\theta_{G_0}$ incurs absolute error at least $c_{\mathrm{fk}}/2$ at $(\taskA,j_x)$ on every real witness in its closed $\zeta$-ball.
\end{appcor}

\begin{proof}
For the extreme members $G_+=0$ and $G_+=G_0$, we have $\Delta\bar\psi=\psi_0$. Since $G_0/m\to 1/12$, their response gap at $(\taskA,j_x)$ $d_m=(G_0/m)\psi_0|\Lambda_m|$ converges to $S=\psi_0|\Lambda_\infty|/12=2c_{\mathrm{fk}}$, including widths with filler units. From the witness-ball estimate above, there exist width-independent $\delta,L>0$ such that for all sufficiently large $m$ and all $0\le\zeta\le\delta$, every real witness in each member's closed $\zeta$-ball preserves all activation patterns on both edges and differs from its member's response by at most $L\zeta$ at every observation. Hence any two witnesses $\vartheta_0\in B_\infty(\theta_0,\zeta)$ and $\vartheta_{G_0}\in B_\infty(\theta_{G_0},\zeta)$ satisfy
\[
 |F_{\vartheta_{G_0}}(\taskA,j_x)-F_{\vartheta_0}(\taskA,j_x)|\ge d_m-2L\zeta.
\]
Choose $m_0$ large enough that the ball estimate holds and $d_m\ge 3S/4$ for all $m\ge m_0$, and set $\zeta_{\mathrm{fk}}=\min\{\delta,S/(8L)\}$. Then $d_m-2L\zeta\ge S/2=c_{\mathrm{fk}}$ (and on the inverse-width radii $0\le\zeta\le\kappa/m$, the lower bound $d_m-2L\zeta$ converges to $S=2c_{\mathrm{fk}}$).

Because $\theta_0$ and $\theta_{G_0}$ share the same full-domain initial function and NTK, any deterministic rule using only the public data and $(f,K)$ gives the same prediction $\widehat F$ at $(\taskA,j_x)$. If witnesses $\vartheta_0,\vartheta_{G_0}$ in the respective balls satisfied both $|\widehat F-F_{\vartheta_0}(\taskA,j_x)|<c_{\mathrm{fk}}/2$ and $|\widehat F-F_{\vartheta_{G_0}}(\taskA,j_x)|<c_{\mathrm{fk}}/2$, the triangle inequality would give $|F_{\vartheta_{G_0}}(\taskA,j_x)-F_{\vartheta_0}(\taskA,j_x)|<c_{\mathrm{fk}}$, contradicting \eqref{eq:fk-gap}.
\end{proof}

\paragraph{Extending Theorem~\ref{thm:rank-high} and Corollary~\ref{cor:fk-constant-error} to arbitrary $h>0$.}
Given any $h>0$, set $h_0=\min\{h,1/16\}$ and $Y=h_0/h\in(0,1]$. Take the family and public labels constructed above at step coefficient $h_0$, and scale every unit coordinate $(a_i,w_i)$ by $\sqrt{Y}$ and both label vectors by $Y$ (keeping all label entries in $[-1,1]$). Because $hY=h_0$, one step at coefficient $h$ on the scaled labels sends $\sqrt{Y}q$ to $\sqrt{Y}$ times the result of one step at coefficient $h_0$ from $q$ on the original labels, preserving all strict-positivity indicators and multiplying every response by $Y$ (Lemma~\ref{lem:scaling}). The map $q\mapsto \sqrt{Y}q$ sends $B_\infty(\theta,\zeta)$ bijectively onto $B_\infty(\sqrt{Y}\theta,\sqrt{Y}\zeta)$, preserving full-domain matching and zero crossings across every real witness ball. Rescaling decoder reports by $1/Y$ yields the same exact bit count $\lceil\log_2(G_0+1)\rceil$ for $0\le\zeta\le\kappa_{X,h}/m$ and $0\le\varepsilon\le c_{X,h}/m$ (as well as residual-relative coefficient $0<c_{\mathrm{res}}\le c/m$ for any $s_{\mathrm{res}}>0$), where $\kappa_{X,h}=\sqrt{Y}\kappa$ and $c_{X,h}=Y c$ depend only on $h$ and $X$. Likewise, Corollary~\ref{cor:fk-constant-error} holds at arbitrary $h>0$ with constant separation $Y c_{\mathrm{fk}}$ on all radii $0\le\zeta\le \sqrt{Y}\zeta_{\mathrm{fk}}$.

\paragraph{Rank one and rank zero.}
For collinear inputs, suppose $k_{\mathrm{c}}=0$ and the members match on $X$ and $X\times X$. Their predictions then agree at every prefix for any $h>0$, public tasks, and finite prefix-closed tree $\Sigma$, giving zero member bits for every $\zeta\ge0$. To see this, write $x_j=\alpha_j e$ with $\|e\|_2=1$ and $w_i^\parallel=w_i^\top e$. On each occupied ray $X_\pm=\{x_j:\pm\alpha_j>0\}$, take any $x_j\in X_\pm$. The active units contribute the two sums $f_\pm=m^{-1}\sum_{i:\alpha_j w_i^\parallel>0}a_i w_i^\parallel$ and $H_\pm=m^{-1}\sum_{i:\alpha_j w_i^\parallel>0}(a_i^2+(w_i^\parallel)^2)$. They are recovered from $F_j=\alpha_j f_\pm$ and $H(x_j,x_j)=\alpha_j^2H_\pm$. With $s_\pm=(h/n)\sum_{j:x_j\in X_\pm}(y_{\ell,j}-F_j)\alpha_j$, the group updates to $(a_i+s_\pm w_i^\parallel,w_i^\parallel+s_\pm a_i)$ in these two coordinates. Its sums become $((1+s_\pm^2)f_\pm+s_\pm H_\pm,(1+s_\pm^2)H_\pm+4s_\pm f_\pm)$. These two identities hold algebraically for every real $s_\pm$ and hence for every step coefficient $h>0$. Units inactive on every input stay fixed. With no crossings the groups persist, and induction from the common sums gives identical responses at every prefix. If $X$ has rank zero all responses are zero.

Each original member may serve as its own witness, with any one member supplying the common reports (giving zero member bits under both absolute and residual-relative tolerances for every $\zeta\ge0$). For each $h>0$ and fixed input set in the unit ball, zero member bits suffice for every task pair and every matched family with no crossings at the original members if and only if the input set has rank at most one. For rank at least two, \eqref{eq:zero-bits} and its scaling extension give the counterexample.
\subsection{One step without crossings in general position}\label{app:general-zero}

Fix $X$ in the closed unit ball with $\dim\operatorname{span}X\ge2$, and fix $0<h\le1/16$. For every $m\ge12$ and each construction scale $0<\zeta_{\mathrm{c}}\le\kappa/m$ we construct a family of $G_0+1$ members, where $G_0=\lfloor m/12\rfloor$. The constants $C,c,\kappa>0$ and the two label vectors will depend only on $X,h$.

\paragraph{Choosing the input weights.}
Take independent $x,x'\in X$ and the directions $p_1,p_2,p_3=p_1+d_2 p_2$ from Appendix~\ref{app:zero-rank}. All three have positive projection on $x$. Only $p_2$ has positive projection on $x'$, and $p_1,p_3$ have the same pattern on $X$. Recall that $\mathcal H(z)=z(z^\top x)$, $d_{x,x'}=\mathcal H(x+\alpha x')-\mathcal H(x)$ and $p_2^\top d_{x,x'}\ne0$. The minimum projection magnitude $\mu_X$ over these directions and nonzero training inputs is positive. Recall also that $d_1=1$ and $d_3=-1$, so $\sum_i d_i p_i=0$.

Within each group write $\varsigma\in\{-1,1\}$ for its sign. For each $i\in\{1,2,3\}$ and $\xi\in\{-1,1\}$ put $p=\xi p_i$. Include the two units
\begin{equation}\label{eq:general-zero-pair}
 (a,w)=(\varsigma\xi d_i,p+t_{i\xi}),\qquad
 (a,w)=(\varsigma\xi d_i,p-t_{i\xi}).
\end{equation}
For each $(i,\xi)$ in each group, choose $t=t_{i\xi}$ in the open Euclidean ball of radius $\min(\zeta_{\mathrm{c}},\mu_X/4,1)$ about zero. Exclude $\operatorname{span}(p)$ so that $p+t$ and $p-t$ are nonzero and noncollinear. For each line $V$ spanned by a previously chosen input weight, exclude the two affine lines on which $p+t\in V$ or $p-t\in V$. Since $d\ge2$, these finitely many lines leave an admissible choice in the ball. Give each of the $m-12G_0$ remaining units output weight zero. Choose its input weight in the open ball of the same radius about $p_1$, again avoiding the previously chosen lines. All members share these choices. Member $\theta_j$, $0\le j\le G_0$, assigns sign $+1$ to the first $j$ groups and $-1$ to the rest. Each member is in general position, with uniformly bounded initial coordinates.

\paragraph{Initial function and kernel.}
If all perturbations $t_{i\xi}$ in a group of sign $\varsigma$ were zero, its contribution to $mf(z)$ would be $2\varsigma\sum_i d_i p_i^\top z=0$, using $(p_i^\top z)_+-(-p_i^\top z)_+=p_i^\top z$. On the closed unit ball $\mathbb B_d$, each perturbation changes its unit's contribution to $mf$ by at most $\zeta_{\mathrm{c}}\max_i|d_i|$. Thus any two members satisfy $\sup_{z\in\mathbb B_d}|f_{\theta_j}(z)-f_{\theta_{j'}}(z)|\le C\zeta_{\mathrm{c}}$ with $C=2\max_i|d_i|$.
For each prescribed witness radius $0<\zeta\le\kappa/m$, take $\zeta_{\mathrm{c}}=\zeta$ to obtain the bound $C\zeta$.
For the same family at a smaller witness radius, the function bound remains $C\zeta_{\mathrm{c}}$. At a nonzero training input both perturbed weights keep the strict sign of $p$, so their activations add to twice the activation of $p$. This gives $f_{\theta_j}(z)=0$ for every $z\in X$, including zero inputs.

At any $z,z'\in\R^d$ a unit contributes
\[
 (w^\top z)_+(w^\top z')_+
 +a^2\ind{w^\top z>0}\ind{w^\top z'>0}z^\top z'
\]
to $m^2 K(z,z')$. Each unit has the same $w$ and $a^2$ in all members. Their initial NTKs therefore agree on all input pairs, including those on activation hyperplanes.

\paragraph{A common task that separates all members.}
Take $y_{\taskA}=\tau_{\mathrm{lab}}(E_x+\alpha E_{x'})$ and $y_{\taskB}=-\tau_{\mathrm{lab}}E_x$. Choose $\tau_{\mathrm{lab}}>0$ so that the labels have magnitude at most one and $(h/n)\tau_{\mathrm{lab}}(1+\alpha)\max_i|d_i|\le\mu_X/4$. All root training responses are zero, so $\|g_\pi\|_2\le(h/n)\tau_{\mathrm{lab}}(1+\alpha)$ under either task. Each projection on a nonzero training input has absolute value at least $3\mu_X/4$ at the root. By \eqref{eq:pattern-linear-step}, the update $w_i^+=w_i+a_i g_\pi$ changes it by at most $\mu_X/4$. Every member thus retains its root patterns and has projection magnitude at least $\mu_X/2$ on the nonzero inputs after both possible updates.

Write $\pi_1,\pi_2$ for the patterns of $p_1,p_2$. Flipping one group sign from $-1$ to $1$ changes $m\Omega_{\pi_2}$ by $4d_2 p_2$ and $m\Omega_{\pi_1}$ by $-4d_2 p_2$. Indeed, the two perturbations in \eqref{eq:general-zero-pair} cancel in the sum of input weights, and $d_1p_1+d_3p_3=-d_2 p_2$. The opposite directions are inactive at $x$ and the filling units have pattern $\pi_1$, so only $\pi_1,\pi_2$ contribute there. On task $\taskA$ their update vectors are $g_{\pi_1}=(h\tau_{\mathrm{lab}}/n)x$ and $g_{\pi_2}=(h\tau_{\mathrm{lab}}/n)(x+\alpha x')$. The root and linear terms in \eqref{eq:zero-step} agree across members. The quadratic term changes by $(4d_2/m)p_2^\top[\mathcal H(g_{\pi_2})-\mathcal H(g_{\pi_1})]$ for every flipped group. Choose the training input index $j_x$ with $x_{j_x}=x$. We obtain
\begin{equation}\label{eq:general-zero-gap}
 |F_{\theta_j}(\taskA,j_x)-F_{\theta_{j'}}(\taskA,j_x)|
 = \frac{|j-j'|}{m}\Delta_{\mathrm{gp}},\qquad
 \Delta_{\mathrm{gp}}=4d_2(h\tau_{\mathrm{lab}}/n)^2|p_2^\top d_{x,x'}|>0.
\end{equation}

\paragraph{The closed coordinate balls.}
Measure a unit by $\|(a,w)\|_*=\max(|a|,\|w\|_2)$. Let $W_0\ge1$ bound the root norms plus one for all widths and all choices of $\zeta_{\mathrm{c}}$. An initial coordinate perturbation of radius $\zeta$ moves each unit by at most $\sqrt d\,\zeta$ in this norm. For $\sqrt d\,\zeta<\min(1,\mu_X/4)$ it preserves every sign at a nonzero input. For $z\in X$ the product $a(w^\top z)_+$ is $2W_0$-Lipschitz on the norm ball of radius $W_0$. Thus each root response differs from its member's by at most $2W_0\sqrt d\,\zeta$ and each update vector by at most $2hW_0\sqrt d\,\zeta$. Comparing $(a+w^\top g_\pi,w+a g_\pi)$ before and after perturbing the initial parameters bounds the displacement of each updated unit by $L_1\sqrt d\,\zeta$, where
\[
 L_1=1+(h/n)\tau_{\mathrm{lab}}(1+\alpha)+2hW_0^2.
\]
Choose $\delta>0$ so that $L_1\sqrt d\,\delta<\min(1,\mu_X/4)$. For $\zeta\le\delta$ each witness keeps its root patterns on either step, since the member's projections then have margin at least $\mu_X/2$ and a zero input always has zero projection. The updated unit norms are uniformly bounded by $W_1=1+W_0[1+(h/n)\tau_{\mathrm{lab}}(1+\alpha)]$. Applying the same product bound at the child shows that each witness's response differs from its member's by at most $L\zeta$, where $L=2W_1L_1\sqrt d$.

Set $\kappa=\min(\delta,\Delta_{\mathrm{gp}}/(8L),1/(2W_0\sqrt d))$ and $c=\Delta_{\mathrm{gp}}/8$. For the family constructed at $\zeta_{\mathrm{c}}$, take any witness radius $0\le \zeta\le\zeta_{\mathrm{c}}$. By \eqref{eq:general-zero-gap}, witnesses of distinct members are at least $3\Delta_{\mathrm{gp}}/(4m)$ apart at $(\taskA,j_x)$. This exceeds $2\varepsilon$ for every $0\le\varepsilon\le c/m$. The root response on each witness has magnitude at most $2W_0\sqrt d\,\zeta\le1$. With labels in $[-1,1]$, the two residual-relative tolerances at this child sum to at most $4c/m<3\Delta_{\mathrm{gp}}/(4m)$ when $0<c_{\mathrm{res}}\le c/m$. The packing argument of Appendix~\ref{app:budgets} forces a different message for each member. Conversely, the index $j$ lets the decoder replay that member exactly as its own witness. The one-step tree therefore costs $\lceil\log_2(G_0+1)\rceil=\Theta(\log_2 m)$ member bits.
\section{Fixed absolute error on one input}\label{app:coarse}

A small contribution to the prediction at the current prefix can become visible after more training. At fixed error on one input, varying the initial moment of a group that stays active suffices to attain the worst-case bit cost.

\begin{theorem}[Fixed absolute error on one input]\label{thm:sparse}
Take $x=1$, labels $\pm1$, $0<h\le1/16$ and $\zeta>0$. On the full training tree of any finite horizon $T$, suppose each member has a grid witness whose predictions are nonnegative, whose coordinates have magnitude at most $\coordbound\ge1$ at every prefix, and whose tree contains at most $k$ distinct crossing units. For a constant $C_{\coordbound}$ depending only on $\coordbound$, if $0<\varepsilon\le1$ and $C_{\coordbound} k/m\le\varepsilon$, then
\begin{equation}\label{eq:coarse-main}
 \bits_T(\varepsilon)\le C_{\coordbound}\!\left[1+\log_2(1/\varepsilon)
 +\log_2\!\left(2+\min\!\left\{hT,\ln\!\big(2+m\max\{1,\zeta^{-2}\}\big)\right\}\right)\right].
\end{equation}
\end{theorem}

\paragraph{Why so few bits suffice.}
At a prefix of length $t$ the prediction is $F=\momU-\momV+R$. The moments $\momU=m^{-1}\sum u_{i,t}^2$ and $\momV=m^{-1}\sum v_{i,t}^2$ use the current half-sums and half-differences of the units active throughout the tree, and $R$ is the crossing units' current contribution. The coordinate bound along all-positive and all-negative continuations limits how large the current half-sums and half-differences can be. These two continuations bound $R$ by a small fraction of $\momU$ plus a remainder whose accumulated effect along any branch is $O_{\coordbound}(k/m)$ (Appendix~\ref{app:coarse-grid}).

A short tree needs just the two root moments at absolute precision. On a long tree, zero is a valid report at every prefix if the root half-sum moment vanishes. Otherwise the message records the root prediction and, for each first label, the interval containing the new half-sum moment. It includes the interval for the half-difference moment when the bound on the half-difference moment alone is insufficient. After either first label, the bound on $R$ applies to each witness along every common continuation. Witnesses assigned the same intervals therefore stay within tolerance of each other. For example, when all active units have $a=w$, a positive label sends $0<F\le1$ to $g_+(F)=F[1+h(1-F)]^2$. On this common step the smaller of two witness predictions grows proportionally faster, bringing their ratio closer to one.

\begin{figure}[ht]
\centering
\begin{tikzpicture}[x=1cm,y=1cm,font=\small,>=Stealth]
\node[align=center] at (2.39,2.68) {Logarithmic bins for\\ordinary positive moments};
\node[align=center] at (2.40,1.92) {Each interval covers the same\\ratio of moment values};
\draw[->] (.12,1.13)--(4.95,1.13);
\foreach \x in {.30,1.02,1.74,2.46,3.90,4.62}
 \draw (\x,.99)--(\x,1.27);
\fill[black!14] (1.02,1.13) rectangle (1.74,1.33);
\draw (1.02,1.32)--(1.74,1.32);
\node at (3.18,1.33) {$\cdots$};
\node[below] at (.40,.95) {$m^{-O(1)}$};
\node[below] at (4.54,.95) {$\overline W^2$};
\node at (2.42,.26) {Moment value (log scale)};
\begin{scope}[xshift=6.2cm]
\node at (2.55,2.60) {Separating two ideal predictions};
\draw[->] (.13,.23)--(.13,2.21);
\draw[->] (.13,.23)--(5.06,.23);
\draw[dotted] (.13,1.61)--(4.69,1.61);
\node[left] at (.13,1.61) {level};
\begin{scope}
\clip (.14,.24) rectangle (4.92,2.10);
\foreach \offset/\style in {0/solid,1.53/dashed}{
\begin{scope}[xshift=\offset cm]
\draw[thick,\style] (-1.8,.28) .. controls (-.40,.28) and (.30,.39) .. (.69,.56)
 .. controls (1.10,.74) and (1.52,.97) .. (1.80,1.24)
 .. controls (1.99,1.44) and (2.12,1.55) .. (2.22,1.61)
 .. controls (2.74,1.95) and (3.30,2.00) .. (5.1,2.01);
\end{scope}}
\end{scope}
\draw[densely dotted] (2.22,.24)--(2.22,1.61) (3.75,.24)--(3.75,1.61);
\fill (2.22,1.61) circle (1.7pt); \fill (3.75,1.61) circle (1.7pt);
\draw[<->] (2.22,.56)--(2.22,1.61) node[midway,right,fill=white,inner sep=1pt] {$>2\varepsilon$};
\draw[<->] (2.22,.04)--(3.75,.04) node[midway,below] {$t_{\mathrm{gap}}$};
\node at (2.56,-.56) {Positive steps after the first negative label};
\end{scope}
\end{tikzpicture}
\caption{Left, bins for ordinary positive moments. Right, ideal arrival times are multiples of $t_{\mathrm{gap}}$. The curves illustrate consecutive selected times, and the vertical arrow compares the two predictions at the earlier arrival step.}\label{fig:fixed-error}
\end{figure}
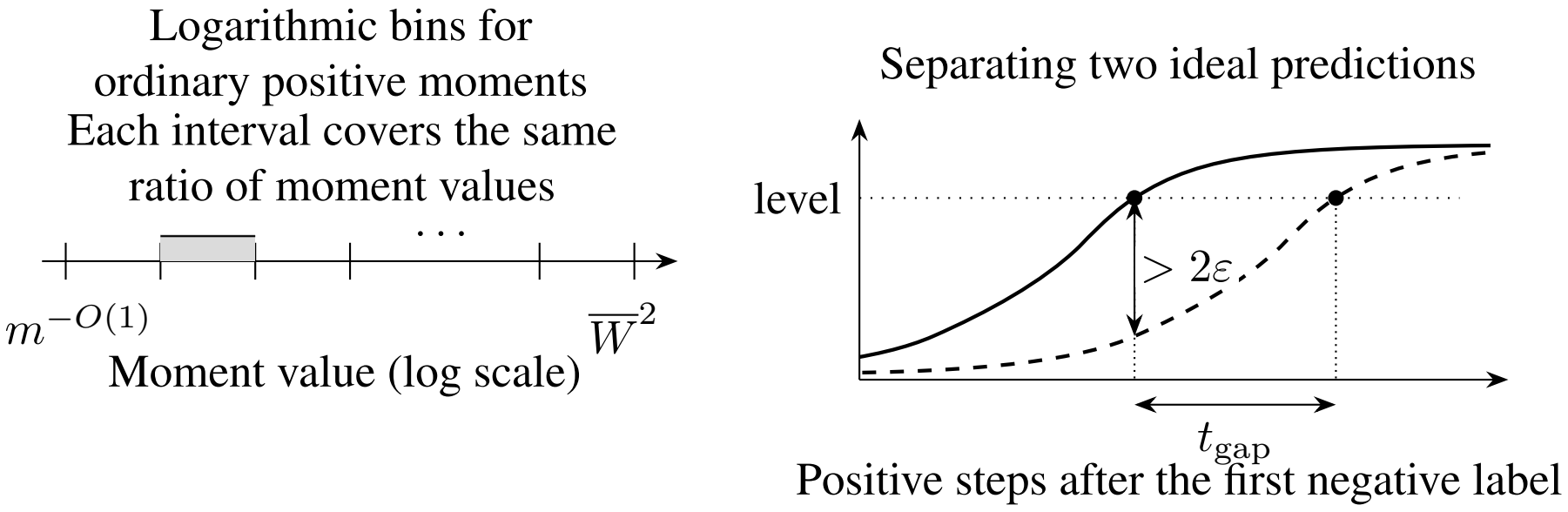

On an inverse-power grid the ordinary positive moments span a polynomial range, so $O(\log_2 m)$ logarithmic bins suffice at fixed error (Figure~\ref{fig:fixed-error}). For each first label the grid permits at most one exceptional near-zero positive half-sum multiplier, which the code flags so it can bin the root half-sum moment instead. A constant number of bin indices and flags costs $O(\log_2\log_2 m)$ bits for $k=o(m)$, uniformly over finite horizons.

\begin{theorem}[A family attaining the fixed-error bound]\label{thm:sparse-lower}
Fix $0<h\le1/16$, $0<\varepsilon<1/2$ and $\zeta=m^{-\beta}$ for fixed $\beta>0$. For each prescribed sequence of nonnegative integers $k=k(m)$ with $k=o(m)$ and all sufficiently large $m$, take the scalar family of Appendix~\ref{app:arrival}. Its arrival times $t_\star$ are the nonnegative multiples of the spacing $t_{\mathrm{gap}}$ satisfying \eqref{eq:arrival-level}. The family is full-domain matched and has $\chi_\star=k$. At horizon $T=1+\max t_\star=\Theta_{h,\varepsilon}(\ln(1/\zeta))$ its cost is $\bits_T(\varepsilon)=\Theta_{h,\varepsilon,\beta}(\log_2\log_2 m)$. In each ball the rounded initialization meets the tree conditions of Theorem~\ref{thm:sparse} with $\coordbound=3$ and has exactly $k$ crossing units.
\end{theorem}

\paragraph{Why this many bits can be necessary.}
In the matched family a negative first label isolates the group with $a=w$, whose ideal prediction then follows $g_+$ under positive labels. A compensating group makes the initial function and NTK agree across members and has input weights that round to zero. The $k$ other units have coordinates of order $\zeta$ and switch off under the negative label even after rounding, giving the prescribed crossing count.

Choose the initial moment of the group that stays active so that the ideal prediction reaches the same level at integer multiples of a fixed spacing $t_{\mathrm{gap}}$. At the earlier arrival the later trajectory is still far below the target. The spacing is chosen so the gap exceeds $2\varepsilon$ even after accounting for the $o(1)$ error of each real witness at that prefix. There are $\Theta(\ln(1/\zeta))$ such arrival times, hence $\Theta(\log_2\log_2 m)$ bits at $\zeta=m^{-\beta}$ (Appendix~\ref{app:arrival}).

\subsection{An upper bound from one admissible grid witness per member}\label{app:coarse-grid}

At the scalar training input $x=1$ take labels $\pm1$, $0<h\le1/16$, $\zeta>0$ and the full tree through $T$ updates. Write $\tau=hT$ and $t=|\sigma|$. Suppose that for each member one grid witness in $\mathcal G_\theta$ has, on its entire tree, nonnegative responses, coordinates of magnitude at most $\coordbound\ge1$, and at most $\rho_{\mathrm{g}} m$ distinct crossing units. When the rounded initializations satisfy these nonnegativity and coordinate bounds on their entire trees, taking them as witnesses gives $\rho_{\mathrm{g}}=\rho$ as in Appendix~\ref{app:family-counts}. We prove \eqref{eq:coarse-main} under these hypotheses for $0<\varepsilon\le1$, $C_{\coordbound}\rho_{\mathrm{g}}\le\varepsilon$. The \emph{admissible grid crossing count} $k_{\coordbound}$ minimizes the count in each ball subject to the first two conditions and takes the largest minimum over members, assigning $+\infty$ to an empty feasible set. One may take $\rho_{\mathrm{g}}=k_{\coordbound}/m$ when finite. In particular the fraction $\chi_\star/m$ suffices when $k_{\coordbound}=\chi_\star$.

\paragraph{The message.}
Select one such witness for each member. Let $\mathcal A$ be the units active at $x=1$ throughout its tree. At a prefix of length $t$, their current half-coordinates are
\[
 u_{i,t}=(a_{i,t}+w_{i,t})/2,\qquad v_{i,t}=(a_{i,t}-w_{i,t})/2.
\]
Write $(\momU_t,\momV_t)=m^{-1}\sum_{i\in\mathcal A}(u_{i,t}^2,v_{i,t}^2)$ for the half-sum and half-difference moments at that prefix. We omit $t$ in single-step calculations. An empty group or $\momU_0=0$ gives one class. Otherwise, fix the bin width $0<b_{\mathrm{bin}}<1/2$ and put $\delta_{\mathrm{g}}=4\coordbound^2\rho_{\mathrm{g}}$. The code records the following quantities.
\begin{itemize}
\item When $\tau\le\tau_0(\coordbound)$, record bins for the two root moments $\momU_0,\momV_0$.
\item When $\tau>\tau_0(\coordbound)$, record a bin for $F_0$. For each possible first label the code identifies the class of $\momU_1$ and, if $\delta_{\mathrm{g}}(1+\tau)\le1$, the class of $\momV_1$.
\end{itemize}
The comparison below fixes $\tau_0$ and bounds the response diameter for each class. We then count the first-step bins in two ways, using the horizon and the grid spacing. Choosing the smaller count gives the minimum in \eqref{eq:coarse-main}.

\paragraph{Permanently active units and pure-label continuations.}
A unit inactive at the root stays inactive. Each other unit outside $\mathcal A$ switches off on some branch. There are at most $\rho_{\mathrm{g}} m$ of them, and each contributes at most $\coordbound^2/m$ in absolute value. Thus
\begin{equation}\label{eq:coarse-count}
 F={\momU}-{\momV}+R,\qquad |R|\le\coordbound^2\rho_{\mathrm{g}},\qquad 0\le {\momU},{\momV}\le\coordbound^2 .
\end{equation}
The response is at most $\coordbound^2\rho_{\mathrm{g}}$ whenever ${\momU}=0$.

Suppose $\mathcal A$ is nonempty. At every nonleaf we have $h(1+F)<1$. Indeed, if $h(1+F)\ge1$, the negative step has $s=-h(1+F)$. A unit that stays active must have $w-|s|a>0$, hence $a<w/|s|$. Since $|s|\ge1$, we have $w/|s|\le |s|w$, so the updated output weight $a-|s|w$ would be negative. At least one unit stays active, and every unit still active would contribute negatively. Thus for either label $y_\ell\in\{-1,1\}$ the residual factor $s=h(y_\ell-F)$ lies in $(-1,h]$. The two positive factors $1+s$ and $1-s$ multiply the half-sum and half-difference of each unit active before the update. In particular
\begin{equation}\label{eq:coarse-mom}
 {\momU}^+=(1+s)^2{\momU},\qquad {\momV}^+=(1-s)^2{\momV},\qquad {\momU}^+{\momV}^+=(1-s^2)^2\momU\momV\le \momU\momV .
\end{equation}
Write $D_T=(1+h)^{-T}$ and $\mathcal D_t=(1+h/2)^{-2(T-t)}$. Along the pure negative curriculum from the root, $1-s\ge1+h$. Thus ${\momV}_0\le\coordbound^2 D_T^2$ and $\momU\momV\le\coordbound^4D_T^2$ on every branch.

At a prefix of length $t$ let $\momU_t^{\mathrm{act}}$ be the half-sum moment of all currently active units. For an active unit with $v_{i,t}<0$, negative labels keep the input weight positive. If $u_{i,t}\ge0$, the positive multipliers keep the half-sum nonnegative and the half-difference negative. If $u_{i,t}<0$, then $w_{i,t}=u_{i,t}-v_{i,t}>0$ gives $|v_{i,t}|>|u_{i,t}|$, and the larger factor multiplies $|v_{i,t}|$ at each step. Boundedness at the end of this continuation gives $v_{i,t}^2\le\coordbound^2(1+h)^{-2(T-t)}\le\coordbound^2 \mathcal D_t$ at the original prefix.

For an active unit with $u_{i,t}>0$, follow positive labels to the first response at least $1/2$ or to the horizon. Each step before stopping has $s>h/2$, and $w_i^+=(1-s)w_i+2su_i>0$. Let $U_{\mathrm{cont}}$ be the product of its factors $1+s$, starting at the given prefix. At stopping the response is at most $U_{\mathrm{cont}}^2 \momU_t^{\mathrm{act}}$, since every unit still active was active at the original prefix. If the threshold is reached, $U_{\mathrm{cont}}^{-2}\le2\momU_t^{\mathrm{act}}$ and the coordinate bound gives $u_{i,t}^2\le2\coordbound^2 \momU_t^{\mathrm{act}}$. Otherwise $U_{\mathrm{cont}}\ge (1+h/2)^{T-t}$, giving $u_{i,t}^2\le\coordbound^2 \mathcal D_t$. These estimates include an empty continuation.

Since $u_{i,t}>v_{i,t}$ on active units, the two sign cases imply $\max(u_{i,t}^2,v_{i,t}^2)\le2\coordbound^2(\momU_t^{\mathrm{act}}+\mathcal D_t)$ for every active unit. Summing over active units outside $\mathcal A$ gives
\[
 \momU_t^{\mathrm{act}}\le {\momU}+(\delta_{\mathrm{g}}/2)(\momU_t^{\mathrm{act}}+\mathcal D_t).
\]
For $\delta_{\mathrm{g}}\le1/64$ this implies $\momU_t^{\mathrm{act}}+\mathcal D_t\le2({\momU}+\mathcal D_t)$. The same unitwise bound on $|u_{i,t}^2-v_{i,t}^2|$ gives $|R|\le\delta_{\mathrm{g}}({\momU}+\mathcal D_t)$. Nonnegativity gives ${\momV}\le (1+\delta_{\mathrm{g}}){\momU}+\delta_{\mathrm{g}} \mathcal D_t$. Multiplication by ${\momV}$ and the bound on $\momU\momV$ yield
\begin{equation}\label{eq:coarse-tail}
 |R|\le\delta_{\mathrm{g}}({\momU}+\mathcal D_t),\qquad
 {\momV}\le\delta_{\mathrm{g}} \mathcal D_t+2\coordbound^2D_T .
\end{equation}
At each prefix of each witness separately, clip $R$ to the interval $[-\delta_{\mathrm{g}} {\momU},\delta_{\mathrm{g}} {\momU}]$ and call the clipped value $(\ell_R-1){\momU}$, taking $\ell_R=1$ if ${\momU}=0$. Then $F=\ell_R {\momU}-{\momV}+R_{\mathrm{tail}}$, where $|\ell_R-1|\le\delta_{\mathrm{g}}$ and $|R_{\mathrm{tail}}|\le\delta_{\mathrm{g}} \mathcal D_t$. Consequently
\begin{equation}\label{eq:coarse-add}
 |F-\ell_R {\momU}|\le B_{\mathrm{tail},t}:=2\delta_{\mathrm{g}} \mathcal D_t+2\coordbound^2D_T,\qquad
 \sum_{t<T}h B_{\mathrm{tail},t}\le2\delta_{\mathrm{g}}+2\coordbound^2\tau D_T .
\end{equation}
Indeed, $\sum_{t<T}h \mathcal D_t\le h/((1+h/2)^2-1)\le1$, so $\sum_{t<T}h|R_{\mathrm{tail},t}|\le\delta_{\mathrm{g}}$ along every path.

\paragraph{Comparing logarithms after the first task.}

For a diagonal group contributing the entire response to a positive label, $F=\momU$ and $g_+(\momU)=\momU[1+h(1-\momU)]^2$. Direct differentiation gives
\[
 \frac{d\ln g_+(\momU)}{d\ln\momU}
 =1-\frac{2h\momU}{1+h(1-\momU)}\in[1-2h,1]\qquad(0<\momU\le1).
\]

Choose $\tau_0$ depending only on $\coordbound$ so that $2\coordbound^2D_T\le1/32$ for $\tau>\tau_0$. This is possible since $D_T\le\exp(-16\tau/17)$. Assume $\tau>\tau_0$ and $\delta_{\mathrm{g}}\le1/64$. At every nonroot prefix, $h\momU<1/4$. At a parent with $\mathcal A\ne\varnothing$, $0\le hF<1-h$. From \eqref{eq:coarse-add}, $B_{\mathrm{tail},t}\le1/16$, and
\[
 h\momU^+\le\frac{(hF+h B_{\mathrm{tail},t})(1+h-hF)^2}{1-\delta_{\mathrm{g}}}
 \le\frac{4(17/16)^3/27+(17/16)^2/16^2}{1-1/64}<\frac14 .
\]
The maximum of $x(1+h-x)^2$ on $[0,1+h]$ is $4(1+h)^3/27$. If $\mathcal A$ is empty, ${\momU}=0$.

Compare two selected grid witnesses after the same first label, both with ${\momU}_1>0$. Along a common continuation let $L_{\momU}=\ln {\momU}$, and let $\Delta$ denote the first witness's value of any quantity minus the second's. First absorb the half-difference moment into the additive error in \eqref{eq:coarse-add}. With $\phi_\ell(L)=2\ln(1+h y_\ell-h\mathrm{e}^L)$ the update is
\[
 L_{\momU}^+=L_{\momU}+\phi_\ell(L_{\momU}+\ln\ell_R)+R_{\mathrm{step},t},\qquad |R_{\mathrm{step},t}|\le4hB_{\mathrm{tail},t}.
\]
Indeed, $h\ell_R {\momU}\le65/256$, so $1+h y_\ell-h\ell_R {\momU}\ge175/256$. Subtracting $h(F-\ell_R {\momU})$ leaves the argument greater than $1/2$. Between the two values of $L_{\momU}+\ln\ell_R$, the derivative $-\phi_\ell'$ lies in $[0,130/175]$. The difference of the updates without $R_{\mathrm{step},t}$ is thus $(1-\omega_{\mathrm{cmp}})\Delta L_{\momU}-\omega_{\mathrm{cmp}}\Delta\ln\ell_R$ for some $0\le\omega_{\mathrm{cmp}}\le1$. Since $|\Delta\ln\ell_R|\le\ln((1+\delta_{\mathrm{g}})/(1-\delta_{\mathrm{g}}))\le3\delta_{\mathrm{g}}$, iteration gives
\begin{equation}\label{eq:coarse-log}
 |\Delta L_{{\momU},t}|\le\max\{|\Delta L_{{\momU},1}|,3\delta_{\mathrm{g}}\}
                  +16\delta_{\mathrm{g}}+16\coordbound^2\tau D_T .
\end{equation}
If $\delta_{\mathrm{g}}(1+\tau)>1$, then $(1+\tau)\tau D_T$ is bounded, so $\tau D_T=O(\delta_{\mathrm{g}})$ and $D_T=O(\delta_{\mathrm{g}})$. Equations~\eqref{eq:coarse-count} and \eqref{eq:coarse-tail} now give $|\Delta F_t|\le C_{\coordbound}(|\Delta L_{{\momU},1}|+\delta_{\mathrm{g}})$, since $|\Delta {\momU}_t|\le\coordbound^2|\Delta L_{{\momU},t}|$.

For $\delta_{\mathrm{g}}(1+\tau)\le1$ retain both moments. Suppose the two positive values of ${\momU}_1$ have logarithms within $b_{\mathrm{bin}}\in(0,1/2)$. Assume also that both ${\momV}_1$ vanish or that they are positive with logarithms within $b_{\mathrm{bin}}$. Write ${\momV}_t,{\momV}'_t$ for the half-difference moments of the first and second witnesses, respectively. Put $\delta^{\momU}_t=|\Delta\ln {\momU}_t|$, $\delta^{\momV}_t=|\Delta\ln {\momV}_t|$, and ${\momV}_t^{\max}=\max({\momV}_t,{\momV}'_t)$. For two zero values take $\delta^{\momV}_t={\momV}_t^{\max}=0$. Positivity and zero are preserved by \eqref{eq:coarse-mom}. At every nonroot step
\begin{align}
 \delta^{\momU}_{t+1}&\le\max(\delta^{\momU}_t,3\delta_{\mathrm{g}})+C_{\coordbound}h({\momV}_t^{\max} \delta^{\momV}_t+\delta_{\mathrm{g}} \mathcal D_t),\nonumber\\
 \delta^{\momV}_{t+1}&\le(1+C_{\coordbound}h {\momV}_t^{\max})\delta^{\momV}_t+C_{\coordbound}h(\delta^{\momU}_t+\delta_{\mathrm{g}}).
 \label{eq:coarse-coupled}
\end{align}
For the first inequality, compare $2\ln(1+h y_\ell+h\momV-h\mathrm{e}^L)$ in $L=\ln(\ell_R {\momU})$ at fixed ${\momV}$. The log argument is at least $1-h-(1+\delta_{\mathrm{g}})/4>2(1+\delta_{\mathrm{g}})/4$. The derivative in $L$ lies between $-1$ and zero, giving the same convex combination as before. Changing ${\momV}$ and restoring $R_{\mathrm{tail}}$ costs $O(h)(|\Delta {\momV}|+\delta_{\mathrm{g}} \mathcal D_t)$, since the intervening log arguments exceed $1/2$. For the second inequality the factors $1-s$ are at least $1-h$, and $|\Delta F|\le C_{\coordbound}(\delta^{\momU}_t+\delta_{\mathrm{g}})+{\momV}_t^{\max} \delta^{\momV}_t$. Here $|\Delta {\momV}|\le {\momV}_t^{\max}\delta^{\momV}_t$ follows by exponentiation.

Equation~\eqref{eq:coarse-tail} gives the following two bounds for iterating \eqref{eq:coarse-coupled}.
\[
 \sum_{1\le t<T}h(1+th){\momV}_t^{\max}\le C_{\coordbound},\qquad
 \max_{1\le t\le T}(1+th){\momV}_t^{\max}\le C_{\coordbound}.
\]
Indeed, the $\delta_{\mathrm{g}} \mathcal D_t$ term of \eqref{eq:coarse-tail} contributes at most $\delta_{\mathrm{g}}(1+\tau)$ to either bound. The other term contributes at most $2\coordbound^2(1+\tau)^2D_T$. Set $A_t=\max\{b_{\mathrm{bin}},3\delta_{\mathrm{g}},\delta^{\momU}_1,\ldots,\delta^{\momU}_t\}$. The products of $1+C_{\coordbound}h {\momV}_t^{\max}$ in the second recursion are bounded by the exponential of the corresponding sum of increments, so $\delta^{\momV}_t\le C_{\coordbound}(1+th)A_t$. Substitution into the first recursion gives
\[
 A_{t+1}\le(1+C_{\coordbound}h(1+th){\momV}_t^{\max})A_t+
                  C_{\coordbound}h\delta_{\mathrm{g}} \mathcal D_t .
\]
Its products are bounded by the first sum above. Hence $A_t\le C_{\coordbound}(b_{\mathrm{bin}}+\delta_{\mathrm{g}})$ for the positive moments with close first-step logarithms (and the separate zero half-difference case). The maximum bound on $(1+th){\momV}_t^{\max}$ gives the same order for $|\Delta F_t|$ at every prefix.

\paragraph{Counting the bins.}

If $\mathcal A$ is empty or ${\momU}_0=0$, then ${\momU}=0$ throughout and all responses lie in $[0,\coordbound^2\rho_{\mathrm{g}}]$. For $\tau\le\tau_0$ we use bins of absolute width $b_{\mathrm{bin}}$ for each root moment. Let $\delta^{\mathrm{abs}}_t=\max(|\Delta {\momU}_t|,|\Delta {\momV}_t|)$ for a common prefix. By \eqref{eq:coarse-count}, $|\Delta F_t|\le2\delta^{\mathrm{abs}}_t+2\coordbound^2\rho_{\mathrm{g}}$. On $|F|\le\coordbound^2$ each factor $(1\pm h(y_\ell-F))^2$ is at most $1+C_{\coordbound}h$ and its derivative in $F$ has modulus at most $C_{\coordbound}h$. Subtracting the two products in each moment update therefore gives
\begin{equation}\label{eq:coarse-short}
 \delta^{\mathrm{abs}}_{t+1}\le(1+C_{\coordbound}h)\delta^{\mathrm{abs}}_t+C_{\coordbound}h\rho_{\mathrm{g}},\qquad
 \delta^{\mathrm{abs}}_t\le \mathrm{e}^{C_{\coordbound}th}(\delta^{\mathrm{abs}}_0+\rho_{\mathrm{g}}).
\end{equation}
The response diameter in each class is $O_{\coordbound}(b_{\mathrm{bin}}+\rho_{\mathrm{g}})$, also for $T=0$.

For $\tau>\tau_0$, we also bin the root response at absolute width $b_{\mathrm{bin}}$. For each first label, the horizon gives one choice of bins for its moments. Put all ${\momU}_1\le b_{\mathrm{bin}}(1+h)^{-2T}$ in a single bin. Its descendants satisfy ${\momU}_t\le b_{\mathrm{bin}}$ and $0\le F_t\le(1+\delta_{\mathrm{g}})b_{\mathrm{bin}}+\delta_{\mathrm{g}}$ by \eqref{eq:coarse-tail}. For other ${\momU}_1$ use bins of width $b_{\mathrm{bin}}$ in $\ln {\momU}_1$. For ${\momV}_1$, combine all values at most $b_{\mathrm{bin}}\exp[-2(1+\coordbound^2)\tau]/(1+\tau)$. In this bin ${\momV}_t\le b_{\mathrm{bin}}/(1+\tau)$, since $1-s\le1+h(1+\coordbound^2)$. For this near-zero bin the first line of \eqref{eq:coarse-coupled} uses the absolute bound $|\Delta {\momV}_t|\le b_{\mathrm{bin}}/(1+\tau)$. This bound contributes $O_{\coordbound}(b_{\mathrm{bin}})$ to the accumulated error and also bounds the final $|\Delta {\momV}_t|$. For larger ${\momV}_1$ use bins of width $b_{\mathrm{bin}}$ in $\ln {\momV}_1$. Thus the diameter on every subtree is $O_{\coordbound}(b_{\mathrm{bin}}+\delta_{\mathrm{g}})$. Each first-step moment requires at most $C_{\coordbound}[2+(1+\tau+\ln(1/b_{\mathrm{bin}}))/b_{\mathrm{bin}}]$ bins, by taking logarithms of the cutoffs.

A second choice bounds the number of bins using the grid spacing $\zeta$. Put $N_{\mathrm{grid}}=2+m\max(1,\zeta^{-2})$. A positive root moment is at least $\zeta^2/(4m)\ge1/(4N_{\mathrm{grid}})$, since each root half-coordinate is a multiple of $\zeta/2$. A positive ${\momV}_1$ is at least $(1-h)^2/(4N_{\mathrm{grid}})$, so it admits logarithmic bins, with a separate bin for zero. For the half-sum moment write ${\momU}_1={\momU}_0 U_1(\ell)^2$, where $U_1(\ell)=1+h(y_\ell-F_0)>0$. When $h<h_{\coordbound}:=1/[2(1+\coordbound^2)]$, we have $U_1(\ell)\ge1/2$. When $h\ge h_{\coordbound}$, the grid condition $F_0\in (\zeta^2/m)\mathbb Z$ separates unequal $U_1(\ell)$ for a fixed first task $\ell$ by at least $h_{\coordbound}/N_{\mathrm{grid}}$. The interval $(0,h_{\coordbound}/(2N_{\mathrm{grid}}))$ therefore contains at most one possible multiplier value for that first label. Give this interval its own flag and bin $\ln {\momU}_0$ there. Two flagged initializations with the same bin satisfy $|\Delta\ln {\momU}_1|=|\Delta\ln {\momU}_0|\le b_{\mathrm{bin}}$. In the other case ${\momU}_1\ge h_{\coordbound}^2/(16N_{\mathrm{grid}}^3)$, and we bin $\ln {\momU}_1$ directly. Every moment is at most $\coordbound^2$, so each first-step moment and its flag together require $O_{\coordbound}(2+(1+\ln N_{\mathrm{grid}})/b_{\mathrm{bin}})$ bins.

Choose $b_{\mathrm{bin}}=c_{\coordbound}\varepsilon$ with $c_{\coordbound}$ sufficiently small. Requiring $\varepsilon\ge C_{\coordbound}\rho_{\mathrm{g}}$ with $C_{\coordbound}$ sufficiently large gives $\delta_{\mathrm{g}}\le1/64$ and makes each class diameter at most $\varepsilon$ at every prefix. The encoder sends the class index. In each class, choose as the bin representative the first grid initialization in a fixed public order that satisfies the nonnegativity, coordinate and crossing bounds for the whole tree. The decoder replays this bin representative for the requested prefix. The original grid witness selected in each member ball certifies correctness on every branch. Taking the smaller of the horizon and grid counts, multiplying over the encoded quantities and taking the binary logarithm rounded up gives
\[
 \bits_T(\varepsilon)\le C_{\coordbound}\big[1+\log_2(1/\varepsilon)
             +\log_2(2+\min\{\tau,\ln N_{\mathrm{grid}}\})\big].
\]
For $\zeta\ge m^{-O(1)}$, $\ln N_{\mathrm{grid}}=O(\ln(3+m))$. At fixed positive tolerance the bound is constant for bounded $\tau$ and is $O(\log_2\log_2(3+m))$ uniformly over finite horizons once $\rho_{\mathrm{g}}$ is sufficiently small. For fixed $\varepsilon>1$ and $C_{\coordbound}\rho_{\mathrm{g}}\le1$, the bound at tolerance one also suffices.

\subsection{A matched family with different arrival times}\label{app:arrival}

Fix $h\in(0,1/16]$, $0<\varepsilon<1/2$, and an integer $0\le k\le m/2$. For sufficiently large $m$ and sufficiently small $\zeta>0$ we construct a matched family with $k_{\min}^{\mathbb R}=\chi_\star=\chi_{\star,0}=\chi=k$. For each member, the root moment of the group that stays active determines an ideal scalar trajectory after a negative first label. Its arrival time $t_\star$ counts the positive steps needed for that trajectory to reach a common level.

For a diagonal group with $a=w$ whose moment $F$ supplies the whole response, a positive task multiplies both coordinates by $1+h(1-F)$. Its ideal moment therefore follows $g_+(F)=F[1+h(1-F)]^2$ on $[0,1]$. It fixes both endpoints, exceeds $F$ in the interior, and has derivative $(1+h-hF)(1+h-3hF)>0$. Put $f_{\mathrm{tar}}=(1+2\varepsilon)/2$. Since $g_+^{-t_\star}(f_{\mathrm{tar}})$ decreases to zero, some integer $t_{\mathrm{gap}}\ge1$ satisfies $g_+^{-t_{\mathrm{gap}}}(f_{\mathrm{tar}})<f_{\mathrm{tar}}-2\varepsilon$. Put $\gamma_{\mathrm{m}}=\lfloor m/4\rfloor/m$ and $\gamma_{\mathrm{d}}=1-\gamma_{\mathrm{m}}-k/m\ge1/4$. Index the members by all nonnegative multiples $t_\star$ of $t_{\mathrm{gap}}$ for which
\begin{equation}\label{eq:arrival-level}
 \zeta^{3/2}\le \momU^{\mathrm{diag}}_{0,t_\star}=(1-h)^{-2}g_+^{-t_\star}(f_{\mathrm{tar}})\le\gamma_{\mathrm{m}}\zeta/8.
\end{equation}
For sufficiently large $m$ and sufficiently small $\zeta$, this yields $\Theta_{h,\varepsilon}(\ln(1/\zeta))$ members and $T=1+\max t_\star=\Theta_{h,\varepsilon}(\ln(1/\zeta))$. For every integer $t\ge0$, the decrement $\ln g_+^{-t}(f_{\mathrm{tar}})-\ln g_+^{-(t+1)}(f_{\mathrm{tar}})$ lies between $2\ln(1+h(1-f_{\mathrm{tar}}))>0$ and $2\ln(1+h)$. The interval in \eqref{eq:arrival-level} has logarithmic length $\tfrac12\ln(1/\zeta)+O(1)$, and restricting to multiples of $t_{\mathrm{gap}}$ changes the spacings by a fixed factor.

The first $\gamma_{\mathrm{d}}m$ units of member $t_\star$ have parameters $(a_{t_\star}^{\mathrm{diag}},a_{t_\star}^{\mathrm{diag}})$, where $a_{t_\star}^{\mathrm{diag}}=\sqrt{\momU^{\mathrm{diag}}_{0,t_\star}/\gamma_{\mathrm{d}}}$. The next $\gamma_{\mathrm{m}}m$ units all have parameters $(a_{t_\star},w_{t_\star})$ given by
\[
 a_{t_\star}^2+w_{t_\star}^2=1-2\momU^{\mathrm{diag}}_{0,t_\star}/\gamma_{\mathrm{m}},\qquad a_{t_\star}w_{t_\star}=\zeta/4-\momU^{\mathrm{diag}}_{0,t_\star}/\gamma_{\mathrm{m}},\qquad a_{t_\star}>w_{t_\star}>0.
\]
To obtain the solution take the positive roots for $a_{t_\star}+w_{t_\star}$ and $a_{t_\star}-w_{t_\star}$. The prescribed product lies in $[\zeta/8,\zeta/4]$, and the prescribed sum of squares tends to one. Thus $a_{t_\star}=1+O(\zeta)$ and $0<w_{t_\star}<\zeta/2$. Give each of the remaining $k$ units parameters $(A_h\zeta,2\zeta)$ with $A_h=\lceil8/h\rceil+1$. The first two groups together have normalized sum of products $\gamma_{\mathrm{m}}\zeta/4$ and normalized sum of squares $\gamma_{\mathrm{m}}$. The last group is common. All projections are positive at $x=1$, so the initial function at $z\in\R$ is $(z)_+\sum_i a_iw_i/m$. The initial NTK at $z,z'\in\R$ is $(z)_+(z')_+\sum_i(a_i^2+w_i^2)/m^2$, and the effective kernel is $m$ times this value. This proves matching on all inputs and input pairs.

Both the members and their rounded initializations have responses in $[0,1]$ on the full tree. The root response is $O_h(\zeta)$ and the active units have $a\ge w>0$. If $0\le F\le1$, then $|s|\le2h$ and $a^+-w^+=(1-s)(a-w)\ge0$. On a negative step both positive coordinates decrease in every unit that stays active, and a unit switching off loses its nonnegative contribution. On a positive step $s\ge0$, all active units stay active. Writing $H=m^{-1}\sum_{w_i>0}(a_i^2+w_i^2)$, expansion gives
\[
 F^+=F+(1-F)\big[hH+h^2(1-F)F\big].
\]
For a unit that stays active, $a^2-w^2$ is multiplied by $1-s^2$. Since $(a-w)^2\le a^2-w^2$, $H-2F$ is bounded by the normalized sum of the initial values $a_{i,0}^2-w_{i,0}^2$ over root-active units. Both initializations satisfy $0\le a_i^2-w_i^2\le1$ for sufficiently small $\zeta$. Hence $H\le 2F+1$ and the bracket is at most $3h+h^2<1$, proving the induction.

In the rounded initialization the $\gamma_{\mathrm{m}}m$ units have projection zero. The diagonal units stay strictly positive since $a_{t_\star}^{\mathrm{diag}}\ge\zeta^{3/4}$ and $1+s>0$. Their common coordinate never exceeds $1/\sqrt{\gamma_{\mathrm{d}}}\le2$, by their combined contribution and nonnegativity of all other contributions. If the first label is negative, each of the last $k$ units switches off on that step. While active, its half-sum divided by that of a diagonal unit equals the initial ratio $O_h(\zeta)/(a_{t_\star}^{\mathrm{diag}}-O(\zeta))=o(1)$, as both have the same multipliers. Its half-difference lies between zero and its half-sum while active. At a switch-off step both half-coordinates grow by at most $1+2h$ in modulus, then remain fixed. This gives $\coordbound=3$ on the full tree from $\hat\theta$ for small enough $\zeta$, and $\chi=k$.

For the packing, take an arbitrary witness $\vartheta\in B_\infty(\theta,\zeta)$ for each member $\theta$. At the root $F=O_h(\zeta)$ and $F\ge0$. Any active unit of the second group has $a\ge1/2$, $w\le3\zeta/2$. Every unit of the last group has $a\ge(A_h-1)\zeta$ and $\zeta\le w\le3\zeta$. Its projection after a negative first label is at most $[3-h(A_h-1)]\zeta<0$. An active unit of the second group also switches off, since $3\zeta/2-h/2<0$. Root-inactive units of that group stay frozen. Thus every real witness crosses at least the last $k$ units. In each ball the rounded initialization has exactly $k$ crossing units and belongs to $\mathcal G_\theta$ inside the public coordinate box. Thus $k\le k_{\min}^{\mathbb R}\le\chi_\star\le\chi_{\star,0}\le\chi=k$ by Appendix~\ref{app:family-counts}, including when $k=0$. In each member the diagonal units stay positive and the negative first label switches off both other groups, so $k_{\mathrm{c}}=\lfloor m/4\rfloor+k$. A diagonal unit starts at $(a_{t_\star}^{\mathrm{diag}}+O(\zeta),a_{t_\star}^{\mathrm{diag}}+O(\zeta))$, and its two coordinates then equal $(1-h)a_{t_\star}^{\mathrm{diag}}+O_h(\zeta+\zeta a_{t_\star}^{\mathrm{diag}})>0$. Let ${\momU}_1^{\mathrm{diag}},{\momV}_1^{\mathrm{diag}}$ be the two moments of this group after the first step. The root half-coordinates $u_{i,0}=a_{t_\star}^{\mathrm{diag}}+O(\zeta)$ and $v_{i,0}=O(\zeta)$ give
\[
 {\momU}_1^{\mathrm{diag}}=(1-h)^2\momU^{\mathrm{diag}}_{0,t_\star}[1+O_h(\zeta/a_{t_\star}^{\mathrm{diag}}+\zeta)],\qquad
 {\momV}_1^{\mathrm{diag}}=O_h(\zeta^2).
\]

After the negative step, compare the actual response under positive tasks to the member's ideal scalar trajectory starting at $\bar {\momU}_1=(1-h)^2\momU^{\mathrm{diag}}_{0,t_\star}$ and following $\bar {\momU}^+=g_+(\bar {\momU})$. As long as ${\momU}^{\mathrm{diag}}\le(1+f_{\mathrm{tar}})/2$ and the coordinates are positive, $F={\momU}^{\mathrm{diag}}-{\momV}^{\mathrm{diag}}<1$. The next positive step keeps both coordinates positive, and ${\momV}^{\mathrm{diag}}$ is nonincreasing. On $0<\mathrm{e}^L\le1$, the derivative of $L\mapsto\ln g_+(\mathrm{e}^L)$ lies in $[0,1]$, as it is $1-2h\mathrm{e}^L/(1+h(1-\mathrm{e}^L))$. Replacing $1+h(1-{\momU}^{\mathrm{diag}})$ by $1+h(1-{\momU}^{\mathrm{diag}}+{\momV}^{\mathrm{diag}})$ in the update adds at most $C h {\momV}_1^{\mathrm{diag}}$ to the logarithm of the moment. Hence up to the ideal arrival at $f_{\mathrm{tar}}$ the log error is at most $O_h(\zeta/a_{t_\star}^{\mathrm{diag}}+\zeta+\tau\zeta^2)=o(1)$ uniformly in the witnesses and members. Indeed $a_{t_\star}^{\mathrm{diag}}\ge\zeta^{3/4}$ and $T=O_{h,\varepsilon}(\ln(1/\zeta))$. Since $f_{\mathrm{tar}}<1$, this estimate at the next prefix preserves ${\momU}^{\mathrm{diag}}\le(1+f_{\mathrm{tar}})/2$, completing the induction. The response differs from $\bar {\momU}$ by $o(1)$. Taking the members themselves as witnesses proves $f_{\mathrm{tar}}-o(1)\le S_T\le1$.

For $t_\star<t_\star'$ use one negative label and then $t_\star$ positive labels. The ideal values are $f_{\mathrm{tar}}$ and $g_+^{-(t_\star'-t_\star)}(f_{\mathrm{tar}})\le g_+^{-t_{\mathrm{gap}}}(f_{\mathrm{tar}})$. After both witness errors the difference still exceeds $2\varepsilon$. The strict packing in Appendix~\ref{app:budgets} therefore requires at least as many messages as there are indices in \eqref{eq:arrival-level}. This gives
\[
 \bits_T(\varepsilon)\ge \log_2\ln(1/\zeta)-O_{h,\varepsilon}(1).
\]
For fixed $\beta>0$ take $\zeta=m^{-\beta}$ and prescribe any $k=o(m)$, including zero. For Theorem~\ref{thm:sparse-lower}, consider matched families with $\chi_\star=k$ and a grid witness per ball satisfying both tree bounds and the crossing cap $k$, with a common $\coordbound\ge3$. The constructed family belongs to this class. Eventually $C_{\coordbound}k/m\le\varepsilon$, so Appendix~\ref{app:coarse-grid} also applies. The worst-case cost over this class and all finite horizons is therefore $\Theta_{\coordbound,h,\varepsilon,\beta}(\log_2\log_2 m)$.
\newtheorem{arrivallemma}{Lemma}[subsection]
\begin{arrivallemma}[Crossings in the arrival-time family]\label{lem:arrival-crossings}
Fix $0<h\le1/16$, $0<\varepsilon<1/2$ and an integer $0\le k\le m/2$.
For sufficiently large $m$ and sufficiently small $\zeta>0$, take any member of the arrival-time family indexed by \eqref{eq:arrival-level}.
Every real witness has $|F|\le1$ at every prefix, and the negative first label switches off all $k$ designated units.
The member and its truncation have nonnegative predictions and keep every diagonal unit active on the full tree.
Their crossing counts are $\lfloor m/4\rfloor+k$ and $k$, respectively.
\end{arrivallemma}
\begin{proof}
The moment in \eqref{eq:arrival-level} is the fraction of diagonal units times their common squared coordinate, so each starts at $a=w\ge\zeta^{3/4}$.
For each compensating unit its defining equations give $a>w>0$, $1-\zeta/4\le a^2+w^2\le1$ and $aw\le\zeta/4$.
Thus $a>1/2$ and $w<\zeta/2$ for small $\zeta$.
The designated units start at $(A_h\zeta,2\zeta)$ with $A_h=\lceil8/h\rceil+1$.
In every witness $\vartheta$ the root output weights are therefore positive and $F_\vartheta(\varnothing,1)\ge0$.
Each designated unit has $\zeta\le w\le3\zeta$ and $a\ge(A_h-1)\zeta$, so the negative first label gives $w^+=w-h(1+F_\vartheta(\varnothing,1))a\le[3-h(A_h-1)]\zeta<0$.
At the member the same label puts each compensating projection below $\zeta/2-h/2<0$.
In the truncation those units start at zero projection and stay frozen.

At a member the diagonal contribution to $m^{-1}\sum_i(a_i^2+w_i^2)$ is twice the moment in \eqref{eq:arrival-level}, hence at most $\zeta/4$.
The compensating units contribute at most $1/4$ and the designated units contribute $(k/m)(A_h^2+4)\zeta^2$.
Each unit moves by at most $\sqrt2\,\zeta$ in Euclidean norm at a witness root, so $\|\vartheta\|_2/\sqrt m\le(1/4+O_h(\zeta))^{1/2}+\sqrt2\,\zeta<1$ for small $\zeta$.
Lemma~\ref{lem:scalar-cone} gives $|F|\le1$ on every witness tree, hence $|s|\le2h<1$.
At the member and its truncation $a\ge w\ge0$ initially.
The positive factors $1\pm s$ multiply $a\pm w$ on active units, and inactive units freeze.
Thus $a\ge|w|$ and the predictions remain nonnegative.
The diagonal coordinates start equal and positive even after truncation, and $1+s>0$ keeps them so.
Thus only the designated units cross in the truncation, and the compensating units also cross in the member.
\end{proof}

\subsection{Two tolerances on the same family}\label{app:dichotomy}

\begin{appcor}[Two tolerances on the same tree]\label{cor:accuracy}
Fix $0<h\le1/16$ and a rational $0<\gamma\le1$. For all sufficiently large $m$ with $k=\gamma m$ integral, take the single-input digit family of Appendix~\ref{app:blocks} at witness radius $\zeta=\kappa_h/m$.
Let $T$ be the total length of its three stages and final positive-label readout. Every choice of blocks gives the same $T=O_h(\log_2 m)$. On the full tree $\Sigma_T$,
\[
 \bits_T(c_h\gamma)=\Theta_{h,\gamma}(m\log_2 m),\qquad
 \bits_T(C_{\coordbound}\gamma)=O_{h,\gamma}(\log_2\log_2 m).
\]
\end{appcor}
\begin{proof}
For large $m$ we have $k\ge k_0(h)$. Fix the scale in Lemma~\ref{lem:small-scale} as a function of $h$ and take $\kappa_h,c_h$ no larger than its radius and gap coefficients.
Fix a correct code at tolerance $c_h\gamma$ and two distinct members. For each member choose the witness promised by \eqref{eq:code-correctness} on the whole tree.
Lemma~\ref{lem:small-scale} gives this pair of witnesses a curriculum of length $T$ on which their terminal responses differ by more than $2c_h\gamma$.
At that observation their report intervals are disjoint, so the code must give the two members different messages.
Indexing the $N_m^G$ members attains the resulting lower bound of $\lceil G\log_2 N_m\rceil=\Theta_{h,\gamma}(m\log_2 m)$ bits.

Set $\coordbound=\max\{1,\coordbound_h\}$ using the coordinate bound of Lemma~\ref{lem:small-scale}. The bound holds on the full tree of every rounded initialization. The response at $x=1$ is nonnegative throughout, and exactly $k$ units cross on each rounded tree. Thus the same rounded initialization satisfies all the hypotheses of Theorem~\ref{thm:sparse} in each ball. When $C_{\coordbound}\gamma\le1$, set $\varepsilon=C_{\coordbound}\gamma$ in \eqref{eq:coarse-main}. With $\gamma$ fixed, its only growing term is at most $\log_2(2+hT)=O_h(\log_2\log_2 m)$. When $C_{\coordbound}\gamma>1$, the original members have responses in $[0,1]$, so a zero-bit code can always report zero.

Let $c_S(h)>0$ be the common lower bound on member root responses in Lemma~\ref{lem:small-scale} at the scale fixed above. Then $S_T\ge c_S(h)$ independently of $\gamma$. The constants of Lemma~\ref{lem:small-scale} and Theorem~\ref{thm:sparse} may be chosen with $c_h<1\le C_{\coordbound}$. Every member response lies in $[0,S_T]$, so the constant report $S_T/2$ guarantees error at most $S_T/2$. For fixed $\gamma<c_S(h)/(2C_{\coordbound})$, even the larger tolerance in Corollary~\ref{cor:accuracy} lies below this guarantee, since $c_h\gamma<C_{\coordbound}\gamma<S_T/2$.
\end{proof}
\section{Fixed absolute error on two orthonormal inputs}\label{app:multi-fixed}

\subsection{Separation by switching between zero and one}\label{app:switch-zero-one}

\begin{lem}[Separating the moment pairs $(\varpi,\varpi)$ and $(\varpi',\varpi')$]\label{lem:switch-zero-one}
For $0<\eta\le1/16$ consider the update of two nonnegative moments
\begin{equation}\label{eq:zero-one-moments}
 \momU^+=\momU(1+s)^2,\qquad \momV^+=\momV(1-s)^2,\qquad
 F=\momU-\momV,\qquad s=\eta(y-F),\qquad y\in\{0,1\}.
\end{equation}
Each updated coordinate is nondecreasing in both initial coordinates on
$[0,2]^2$. There exists $\varpi_*=\varpi_*(\eta)>0$ such that, for each
$0<\varpi<\varpi'\le \varpi_*$ and $0<\varepsilon<1/2$, a common finite label sequence
starting at $(\varpi,\varpi)$ and $(\varpi',\varpi')$ produces responses more than $2\varepsilon$
apart. Both responses stay in $[0,1]$ throughout.
\end{lem}
\begin{proof}
Write $E_{\mathrm{mom}}=\momU+\momV$. Expanding \eqref{eq:zero-one-moments} gives
\begin{equation}\label{eq:zero-one-product}
 F^+=F+(y-F)[2\eta E_{\mathrm{mom}}+\eta^2(y-F)F],\qquad
 \momU^+\momV^+=\momU\momV(1-s^2)^2 .
\end{equation}
The region $0\le F\le1$, $\momU\momV\le1$ is invariant. Indeed,
$E_{\mathrm{mom}}\le\sqrt5$, and the bracket lies between $(2\eta-\eta^2)E_{\mathrm{mom}}$ and
$(2\eta+\eta^2)\sqrt5<1$. In this region both moments lie in $[0,2]$.
Starting with positive moments, repeated label one increases $\momU$ and
decreases $\momV$. Its limiting response is one, since a smaller limit
would force unbounded geometric growth of $\momU$. Boundedness of $\momU$
gives $\sum_t\ln(1+s_t)<\infty$, hence $\sum_t s_t<\infty$ and the
limiting $\momV$ is positive. Under repeated zero, $\momV$ increases and
$\momU$ decreases. A positive limiting response would give unbounded growth
of $\momV$. The limiting moments are therefore equal and positive.

Define $\Phi_1(\varpi)>0$ by the limit $(1+\Phi_1(\varpi),\Phi_1(\varpi))$ under repeated one from
$(\varpi,\varpi)$, and $\Phi_0(\varrho)>0$ by the limit $(\Phi_0(\varrho),\Phi_0(\varrho))$ under repeated zero from
$(1+\varrho,\varrho)$. The product identity gives
\begin{equation}\label{eq:zero-one-contract}
 \Phi_1(\varpi)(1+\Phi_1(\varpi))\le \varpi^2,\qquad \Phi_0(\varrho)^2\le \varrho(1+\varrho).
\end{equation}
For $\varpi_*=\eta^2/1000$, the two limit maps satisfy
\begin{align}
 \ln \Phi_1(\varpi')-\ln \Phi_1(\varpi)&\ge (2+\eta^2/20)\ln(\varpi'/\varpi)
 &&(0<\varpi<\varpi'\le \varpi_*),\label{eq:one-sensitivity}\\
 2[\ln \Phi_0(\varrho')-\ln \Phi_0(\varrho)]&\ge\ln(\varrho'/\varrho)
 &&(0<\varrho<\varrho',\ \varrho'(1+\varrho')\le1).\label{eq:zero-sensitivity}
\end{align}
For a finite prefix let a dot denote differentiation along a smooth curve of
positive initial moments in the invariant region, with both coordinates
nondecreasing in the parameter. Put $A_t=\dot{\ln\momU_t}$ and
$B_t=\dot{\ln\momV_t}$. The two partial derivatives of $\momU^+$ are
$(1+s)(1+s-2\eta\momU)$ and $2\eta\momU(1+s)$, and those of $\momV^+$
are $2\eta\momV(1-s)$ and $(1-s)(1-s-2\eta\momV)$. All are nonnegative
on $[0,2]^2$. Thus $A_t,B_t,\dot E_{\mathrm{mom},t}\ge0$ along this curve.
In the invariant region, the partial derivative of $F^+$ in $F$ at fixed
$E_{\mathrm{mom}}$ is $1-2\eta E_{\mathrm{mom}}+\eta^2(y-F)(y-3F)>0$. The partial derivative in $E_{\mathrm{mom}}$ at
fixed $F$ is $2\eta(y-F)$. Consequently a nonnegative initial $\dot F_0$ remains nonnegative
under label one and a nonpositive initial $\dot F_0$ remains nonpositive
under label zero. Differentiating the multipliers gives
\begin{equation}\label{eq:zero-one-sensitivity}
 A_t-A_{t+1}=\frac{2\eta\dot F_t}{1+s_t},\qquad
 B_{t+1}-B_t=\frac{2\eta\dot F_t}{1-s_t}.
\end{equation}

For label zero and $\dot F_0\le0$, we have $s_t\le0$. The gain in
$A_t$ is at least the loss in $B_t$ by \eqref{eq:zero-one-sensitivity}.
Integrate $A_t+B_t\ge A_0+B_0$ between two parameters on the initial curve.
The ratio of the moment products (larger parameter over smaller) stays at least its time-zero
value at every step and hence at equilibrium.
At $(1+\varrho,\varrho)$ the initial product is $\varrho(1+\varrho)$,
which gives \eqref{eq:zero-sensitivity}.

For label one start at $(\varpi,\varpi)$ and differentiate in $\ln \varpi$.
Here $\dot F_0=0$, $A_0=B_0=1$, $A_t$ decreases and $B_t$ increases. Its
increase is $(1+s_t)/(1-s_t)$ times the decrease in $A_t$. Consequently
$B_t\le1+(1+\eta)/(1-\eta)<3$ and both sequences converge. By
\eqref{eq:zero-one-sensitivity}, $\dot F_t\to0$. Since
$\dot F_t=\momU_tA_t-\momV_tB_t$, we have $A_\infty\le3\Phi_1(\varpi)$.
Under label one $\momU_t\to1+\Phi_1(\varpi)$, so there is a first $i$ with $\momU_i\ge1/4$.
Since $\momU_{i-1}<1/4$, we have $\momU_i\le(1+\eta)^2/4<1/2$.
For $0\le t\le i$ this gives $s_t\ge\eta/2$, so
$B_{t+1}-B_t\ge(1+\eta)(A_t-A_{t+1})$. If $A_i\le1/2$, the sum
$A_i+B_i$ has already gained at least $\eta/2$. Otherwise,
$\dot F_i\ge1/8-3\varpi\ge1/16$ since $\momV_i\le \varpi$, and the next decrease
in $A_i$ is at least $\eta/10$.
The sum remains nondecreasing, giving $A_\infty+B_\infty\ge2+\eta^2/10$
in either case. Equation~\eqref{eq:zero-one-contract} and $\varpi\le \varpi_*$ give
$B_\infty\ge2+\eta^2/20$. Integrate $B_t$ between $\ln \varpi$ and $\ln \varpi'$.
Bounded convergence using $0\le B_t<3$ gives \eqref{eq:one-sensitivity}.

A complete pair of constant-label limits maps $\varpi$ to $\Phi_0(\Phi_1(\varpi))\in(0,\varpi_*]$
by \eqref{eq:zero-one-contract}. Equations~\eqref{eq:one-sensitivity} and
\eqref{eq:zero-sensitivity} multiply the log ratio of two starting values
by at least $1+\eta^2/40$. Given any desired ratio, finitely many pairs give
$\varpi_-<\varpi_+$ with $\varpi_+/\varpi_-$ larger than that ratio. Starting at $(\varpi_+,\varpi_+)$, use label one
until the first time $t$ with $F_t\ge f_{\mathrm{tar}}=(1+2\varepsilon)/2$.
At all preceding steps $\momU$ grows by at least
$[1+\eta(1-f_{\mathrm{tar}})]^2$ and $\momU_t\le2$, so
$\sum_{j<t} F_j\le C_{\eta,\varepsilon}$. Comparing
$\ln(1+\eta-\eta F_j)$ with $\ln(1+\eta)$ gives
$\varpi_+(1+\eta)^{2t}\le C'_{\eta,\varepsilon}$. Starting at $(\varpi_-,\varpi_-)$ on the
same prefix gives $F_t\le \varpi_-(1+\eta)^{2t}\le C'_{\eta,\varepsilon}\varpi_-/\varpi_+$.
The gap exceeds $2\varepsilon$ once $\varpi_+/\varpi_-$ is large enough. Finally replace
the preceding constant-label limits one at a time, starting from the last,
by sufficiently long finite constant-label sequences. Convergence at each
of the two specified starting states and continuity of the already fixed
finite suffix preserve the strict gap at each replacement.
\end{proof}

\subsection{A logarithmic cost with two crossing units}\label{app:two-fixed-balls}

\begin{prop}[Two crossing units at fixed absolute error]\label{prop:two-crossings-fixed}
Fix $0<h\le1/16$ and $0<\varepsilon<1/2$. On $X=(e_1,e_2)$ in $\R^2$
with $y_{\taskA}=(1,0)$ and $y_{\taskB}=(0,0)$, every sufficiently large
$m$ admits a matched family and a finite horizon $T_m$ for which
\[
 \zeta=m^{-3},\qquad \chi_\star=2,\qquad
 \bits_{T_m}(\varepsilon)=\lfloor\log_2 m\rfloor .
\]
Every witness in every member ball has nonnegative responses on the full
tree and a common coordinate bound depending only on $h$. For every such witness, the crossing
set on the full tree consists of the same two units.
\end{prop}
\begin{proof}
Use unit parameters $(a,(w,-w))$ with $w>0$ in every original initialization.
With only $e_1$ active, the scalar step coefficient is $\eta=h/2$.
An active unit's half-coordinates $u=(a+w)/2$ and $v=(a-w)/2$ have multipliers
$1+s$ and $1-s$, respectively, with $s=\eta(y-F)$. While the active set stays fixed,
its two moments obey \eqref{eq:zero-one-moments} and give the full response at $e_1$.

\paragraph{Matching the initial functions and kernels.}
Take $\varpi_*$ from Lemma~\ref{lem:switch-zero-one} and choose $\varrho_0>0$ with $4\sqrt{\varrho_0}<\varpi_*$.
Let $D(\varrho_0)$ have columns $(1,\eta/4)^\top$ and $(1,\eta/2)^\top$.
Set $S=D(\varrho_0)D(\varrho_0)^\top$, $b=3\eta/4$ and $p_m=1-b/m$.
For each $\varrho\in[\varrho_0/2,2\varrho_0]$, take $m-2$ identical units with
\[
 u=\sqrt{m(p_m+\varrho)/(m-2)},\qquad v=-\sqrt{m\varrho/(m-2)},\qquad
 (a,w)=(u+v,u-v).
\]
Let $S_m(\varrho)$ be the sum of their $(a,w)$ outer products. Where the square root exists, the last two units take
their $(a,w)$ coordinates from the columns of
\[
 D(\varrho)=[S+S_m(\varrho_0)-S_m(\varrho)]^{1/2}S^{-1/2}D(\varrho_0).
\]
The identical units' half-coordinates $u,v$ and their $\varrho$-derivatives have bounds independent of $m$
on this interval, so $\|S_m(\varrho)-S_m(\varrho_0)\|\le Cm|\varrho-\varrho_0|$.
Since $S$ is positive definite, continuity of the positive square root gives a fixed $\delta>0$
such that $D(\varrho)$ is defined on $[\varrho_0,\varrho_0+\delta/m]$ and its columns satisfy
$w>\eta/8$, $w-\eta a<-\eta/4$. Restrict $\varrho$ to this interval. The total outer
product sum is $S_m(\varrho_0)+S$ and its off-diagonal entry is $mp_m+b=m$.
Thus the root response is $(1,0)$. Write $w_{i1}=w_i^\top e_1$ and $d(z)=z_1-z_2$. The root
function and kernel satisfy, for arbitrary $z,z'\in\R^2$,
\begin{align*}
 mf(z)&=\Big(\sum_i a_iw_{i1}\Big)d(z)_+,\\
 m^2K(z,z')&=\Big(\sum_iw_{i1}^2\Big)d(z)_+d(z')_+
 +\Big(\sum_i a_i^2\Big)\ind{d(z)>0}\ind{d(z')>0}z^\top z'.
\end{align*}
The three coefficients are entries of the common outer product sum.

\paragraph{The first zero label on the entire ball.}
Each member is stationary under task $\taskA$. In a fixed neighborhood of
each member, the first projections are positive, the second are negative
and the scalar coordinates are uniformly bounded. At this pattern, a step
on $\taskA$ gives
\[
 1-F^+=(1-F)[1-\eta E_{\mathrm{sc}}-\eta^2(1-F)F],\qquad
 E_{\mathrm{sc}}=m^{-1}\sum_i(a_i^2+w_{i1}^2).
\]
At the member,
$E_{\mathrm{sc}}=2(p_m+2\varrho_0)+\tr(S)/m\to2+4\varrho_0$. Choose a common neighborhood size on
which the bracket belongs to $[0,1-\eta]$. Each step displaces the
coordinates by at most $C\eta|1-F|$, and initially $|1-F|=O(\zeta)$.
The geometric sum of displacements is $O(\zeta)$, smaller than the
neighborhood and the projection margin. Induction therefore validates the
fixed pattern for every initial run of $\taskA$, of arbitrary length. A unit's second
input-weight coordinate stays fixed while its projection on $e_2$ is negative.

At the first $\taskB$, $s=-\eta+O(\zeta)$, so the last two units switch
off at $e_1$ and remain inactive on both inputs. Each of the first $m-2$
units retains $u>0>v$ with fixed margins. Their moments after the step are
within $O(\zeta)$ of
\begin{equation}\label{eq:after-first-zero}
 \momU_1(\varrho)=(1-\eta)^2(p_m+\varrho),\qquad
 \momV_1(\varrho)=(1+\eta)^2\varrho .
\end{equation}
Before the step, witness and member half-coordinates differ by $O(\zeta)$.
Applying the multipliers and averaging squares gives the bound. The ideal values
in \eqref{eq:after-first-zero} satisfy $0<\momU_1-\momV_1<1$ and $\momU_1\momV_1<1$,
with uniform margins over $\varrho$ and all sufficiently large $m$. The actual moments thus enter the invariant region of
\eqref{eq:zero-one-product}. On any subsequent sequence both multipliers
remain positive, so $w=u-v>0$, the second projection stays negative and
$0\le F\le1$. After the first $\taskB$, the half-sums across the active
units are within a bounded factor of one another, as are the magnitudes of
the half-differences. Their respective common multipliers preserve these
ratios thereafter. Since $\momU,\momV\le2$ and $(m-2)/m\ge1/2$, all
individual coordinates are bounded uniformly over every suffix. During the initial
run of $\taskA$ the response at $e_1$ stays $1+O(\zeta)>0$.

\paragraph{Separating the closed balls.}
Choose $N_{\mathrm{sep}}=2^{\lfloor\log_2 m\rfloor}$ equally spaced $\varrho$ in
$[\varrho_0,\varrho_0+\delta/m]$, including its endpoints. Both slopes in
\eqref{eq:after-first-zero} are positive constants. Hence the actual
moments after the first $\taskB$ lie coordinatewise between the values at
$\varrho-C\zeta$ and $\varrho+C\zeta$ for a fixed $C$. These parameter intervals are
pairwise disjoint because their spacing is at least $\delta/[m(N_{\mathrm{sep}}-1)]$
and $\zeta=m^{-3}$. Start each separating sequence with $\taskB$, whose label at $e_1$ is zero.
Consider first the equilibrium under repeated $\taskB$. By coordinatewise monotonicity,
each witness equilibrium $(\varpi,\varpi)$ lies between those of its two endpoint
parameters. At both endpoints the product in \eqref{eq:after-first-zero}
is at most $8\varrho_0$ for large $m$, giving $0<\varpi\le\sqrt{8\varrho_0}<\varpi_*$.

Along the curve \eqref{eq:after-first-zero} both initial moments
increase strictly with $\varrho$, while $\partial_\varrho F=-4\eta$.
By the zero-label comparison in the proof of Lemma~\ref{lem:switch-zero-one}, the ratio of the moment
products (larger endpoint over smaller) stays at least its initial value, which exceeds one. At equilibrium each product
is $\varpi^2$, so witnesses from disjoint parameter intervals reach strictly
ordered equilibria.

For each pair of witnesses, Lemma~\ref{lem:switch-zero-one} separates these
equilibria. Replacing the initial zero-label limit by a sufficiently long
finite run of $\taskB$ preserves the strict separation. Fix any two
members. For each such separating sequence the responses depend
continuously on the two witnesses. The first update has fixed strict
patterns and the rest is a polynomial iteration in the moments. The open
sets of witness pairs separated by more than $2\varepsilon$ cover the
compact product of their two closed balls. Take a finite subcover for each pair.
Let $T_m$ be the maximum of $1$ and all selected sequence lengths over all pairs.
Compactness gives no rate for $T_m$ as $m$ grows. Strict packing requires
$\log_2 N_{\mathrm{sep}}$ bits, and the member index gives exact replay with that cost. The
last two units switch off on the first $\taskB$ at every real
witness, including every grid witness, so $\chi_\star=2$.

\end{proof}
\clearpage
\section{Step-coefficient and label scaling}\label{app:scaling}

\subsection{Scaling lemma on a training tree}\label{app:scaling-lemma}

Fix training inputs $X=(x_1,\ldots,x_n)$, width $m$, and a finite prefix-closed training tree $\Sigma$. For a nonempty public family $\mathcal M$ and radius $r\ge0$, each member $\theta\in\mathcal M$ selects one real witness $\vartheta\in B_\infty(\theta,r)$ for the whole tree. Write $I^r_{\Sigma}(\varepsilon)$ for the member bits at absolute tolerance $\varepsilon\ge0$. For residual-relative tolerance we write $I^{r,\mathrm{res}}_{\Sigma}(c_{\mathrm{res}};s_{\mathrm{res}})$ to show the public root scale $s_{\mathrm{res}}$ of Appendix~\ref{app:budgets} explicitly. The tolerance radius is $c_{\mathrm{res}}s_{\mathrm{res}}$ at the root and $c_{\mathrm{res}}|F_\vartheta(\sigma,j)-y_{\ell,j}|$ at $(\sigma\ell,j)$. For grid spacing $g>0$, let $D_g$ truncate coordinates toward zero to $g\mathbb Z$, with $D_0$ the identity. When only the witness radius $\zeta>0$ is specified, we use grid spacing $\zeta$.

\begin{lem}[Tree-wide scaling]\label{lem:scaling}
For any $Y>0$, apply the rescaling
\begin{equation}\label{eq:scaling-map}
 \theta'=\sqrt{Y}\theta,\qquad y'_\ell=Yy_\ell,\qquad h'=h/Y .
\end{equation}
For every initialization $q$ and every prefix $\sigma\in\Sigma$, the parameters trained from $\sqrt{Y}q$ under $(y'_\ell,h')$ equal $\sqrt{Y}$ times the parameters trained from $q$ under $(y_\ell,h)$. The two trees share identical strict-positivity indicators for every unit and input, so $C^\cup(\sqrt{Y}q)=C^\cup(q)$ (with the left-hand side evaluated under the rescaled tasks and step coefficient). At every prefix, the full-domain function, NTK, and effective kernel multiply by $Y$. In particular, exact full-domain matching is preserved, and any uniform function or kernel deviation from a common reference multiplies by $Y$. Writing primes for the rescaled problem, the problem parameters transform as in Table~\ref{tab:scaling}, and
\begin{equation}\label{eq:scaling-bits}
 (I')^{\sqrt{Y}r}_{\Sigma}(Y\varepsilon)=I^r_{\Sigma}(\varepsilon),\qquad
 (I')^{\sqrt{Y}r,\mathrm{res}}_{\Sigma}(c_{\mathrm{res}};Ys_{\mathrm{res}})
 =I^{r,\mathrm{res}}_{\Sigma}(c_{\mathrm{res}};s_{\mathrm{res}}).
\end{equation}
Scaling preserves the crossing counts $k_{\mathrm{c}}$ for the original members and $\chi$ for their rounded initializations, as well as the maximum $k_{\max}^{\mathbb R}$ over all real witnesses. It also preserves the minimum grid crossing count $\chi_\star$ and, when the public coordinate box is scaled by $\sqrt{Y}$, the box-restricted count $\chi_{\star,0}$ of Appendix~\ref{app:family-counts}. If $r\ge0$ and $g>0$ are specified independently with the minimum crossing count over an empty grid-candidate set taken to be $+\infty$, the bijection preserves empty and nonempty candidate sets and hence preserves the extended value as well.
\end{lem}

\begin{table}[!ht]
\centering\small
\begin{tabular}{@{}>{\raggedright\arraybackslash}p{.52\linewidth}>{\raggedright\arraybackslash}p{.43\linewidth}@{}}
\hline
Quantity in original problem & Value in rescaled problem \eqref{eq:scaling-map}\\
\hline
Width $m$, inputs $X$, curricula, horizon $T$, $|\mathcal M|$, differing unit indices & Unchanged\\
Root coordinate bound $W$, full-tree coordinate bound $\coordbound$, witness radius $r$, grid spacing $g$ & $\sqrt{Y}W,\ \sqrt{Y}\coordbound,\ \sqrt{Y}r,\ \sqrt{Y}g$\\
Absolute tolerance $\varepsilon$, root scale $s_{\mathrm{res}}$, output scale $S_T$ & $Y\varepsilon,\ Ys_{\mathrm{res}},\ YS_T$\\
Absolute tolerance relative to output scale, $\varepsilon/S_T$ ($S_T>0$) & Unchanged\\
Residual-relative coefficient $c_{\mathrm{res}}$ & Unchanged (absolute radius at each observation $\times Y$)\\
Physical horizon $hT$ & $hT/Y$\\
\hline
\end{tabular}
\caption{Transformation of problem quantities under the rescaling \eqref{eq:scaling-map}.}\label{tab:scaling}
\end{table}

\begin{proof}
For every input $x\in\R^d$, positive homogeneity gives $f_{\sqrt{Y}q}(x)=Yf_q(x)$. For unit $i$, the two gradient blocks are $(w_i^\top x)_+/m$ and $a_i\ind{w_i^\top x>0}x/m$; under $q\mapsto \sqrt{Y}q$ both multiply by $\sqrt{Y}$ (and both vanish when $w_i^\top x=0$). Hence $K_{\sqrt{Y}q}=YK_q$, the residuals $f_q(x_j)-y_{\ell,j}$ multiply by $Y$, and the loss gradient multiplies by $Y^{3/2}$. Write $\stepmap_\ell(q)=q-hm\nabla\mathcal L_\ell(q)$ for one step on task $\ell$ and $\stepmap'_\ell$ for the rescaled step map. Then
\[
 \stepmap'_\ell(\sqrt{Y}q)=\sqrt{Y}q-(h/Y)m\,Y^{3/2}\nabla \mathcal L_\ell(q)=\sqrt{Y}\stepmap_\ell(q).
\]
Induction edge by edge from the root yields the trajectory identity. Since $\sqrt{Y}>0$, positivity, zero, and negativity of every projection $w_i^\top x_j$ are preserved.

Scaling by $\sqrt{Y}$ maps $B_\infty(\theta,r)$ onto $B_\infty(\sqrt{Y}\theta,\sqrt{Y}r)$ and $g\mathbb Z$ onto $\sqrt{Y}g\mathbb Z$.
It commutes with truncation, $D_{\sqrt{Y}g}(\sqrt{Y}q)=\sqrt{Y}D_g(q)$. Scaling both the public box and the grid spacing by $\sqrt{Y}$ leaves the set of grid indices in the box unchanged.
Grid candidates, crossing sets, coordinate bounds, and nonnegativity constraints therefore correspond one-to-one. Given any valid code for the original problem, assign the same message to $\sqrt{Y}\theta$, use $\sqrt{Y}\vartheta$ as its tree witness, and multiply every decoder report by $Y$. Both tolerance criteria hold at every observation, including those with zero residual. Scaling back by $1/\sqrt{Y}$ proves \eqref{eq:scaling-bits}.
\end{proof}

\paragraph{Normalized step coefficient and label scale.}
For the direct rescalings on $x=1$ or $(e_1,e_2)$ in Propositions~\ref{prop:sc-lower}--\ref{prop:sc-general}, take a target step coefficient $h>0$ and a label factor $Y>0$ satisfying
\begin{equation}\label{eq:scaling-units}
 \tilde h=hY,\qquad 0<\tilde h\le 1/16 .
\end{equation}
Lemma~\ref{lem:scaling} takes the step coefficient from $\tilde h$ to $h$.
Choosing $Y_h=\min\{1,1/(16h)\}$ keeps the labels in $[-1,1]$ and makes the constants depend only on $h$ and the fixed data.
For prescribed $Y$ satisfying~\eqref{eq:scaling-units}, the labels have magnitude at most $Y$ and the constants may depend on $(h,Y)$.
Constants with subscript $\tilde h$ use the unscaled step coefficient, as does the cutoff $k_1(\tilde h)$ of Appendix~\ref{app:carrier}.
A target witness radius $\zeta$ and tolerance $\varepsilon$ correspond to $g=\zeta/\sqrt{Y}$ and $\varepsilon/Y$ before scaling.
All asymptotics fix $(h,Y)$ before letting $m$ grow. For the original labels take $Y=1$, which gives $h\le1/16$.

\subsection{Scaled lower and upper bounds}\label{app:scaling-results}

\begin{prop}[Scaled lower bounds confined to crossing units]\label{prop:sc-lower}
Under \eqref{eq:scaling-units}, take labels $\pm Y$ on $x=1$, or $(Y,-Y),(-Y,-Y)$ on $(e_1,e_2)$. For all sufficiently large $m$ (depending on $\tilde h$) and every $2\le k\le m$, there exist a full-domain matched family with root coordinates bounded in magnitude by $\sqrt{Y}W_{\tilde h}$ and a full tree of horizon $T\le H_{\tilde h}(1+\log_2 m)$ that simultaneously cover all
\[
 0<\zeta\le \sqrt{Y}\kappa_{\tilde h}/m,\qquad 0\le\varepsilon\le Yc_{\tilde h}k/m .
\]
Any two distinct members differ on exactly the same set $J$ of $k$ units, and every real witness $\vartheta$ in every member's closed $\zeta$-ball satisfies $C^\cup(\vartheta)=J$ (on $(e_1,e_2)$, the units of $J$ start active on both inputs and switch off on $e_2$ after either first task). The exact member cost is $\lceil\log_2|\mathcal M|\rceil=\Theta_{\tilde h}(k\log_2 m)$. Consequently, any deterministic rule using only the public data and shared $(f,K)$ incurs error $>Yc_{\tilde h}k/m$ on some member, for every real witness in its ball (at a witness-dependent observation).
\end{prop}

\begin{proof}
Apply Theorem~\ref{thm:carrier-appendix} (Appendix~\ref{app:carrier}) at step coefficient $\tilde h$ with the unscaled labels (divided by $Y$); it produces one family covering all $0<g\le\kappa_{\tilde h}/m$ with the stated crossing set, difference set, horizon, and exact bit count at error $\le c_{\tilde h}k/m$. Applying Lemma~\ref{lem:scaling} with label factor $Y$ to the entire family, tree, and all radii gives the claims. Finally, a deterministic predictor seeing only $(f,K)$ uses one message; since $\bits_T(Yc_{\tilde h}k/m)>0$, some member fails the tolerance for every real witness in its ball.
\end{proof}

For $X=(1,t)$ with $0<t<1$ and labels $\pm Y(1,t)$, the single-input conclusion of Proposition~\ref{prop:sc-lower} holds with $\tilde h_t=hY(1+t^2)/2$ in place of $\tilde h$ whenever $\tilde h_t\le1/16$.
The exact cost is $\lceil\log_2|\mathcal M|\rceil=\Theta_{\tilde h_t}(k\log_2 m)$ for $0<\zeta\le\sqrt Y\,\kappa_{\tilde h_t}/m$ and $0\le\varepsilon\le Yc_{\tilde h_t}k/m$.
At $t$ the activation indicators equal those at $1$, and the prediction, its parameter gradient and the label are $t$ times their values at $1$. The two-input step at $h$ therefore equals the single-input step at $h(1+t^2)/2$. A code for $X$ restricts to $1$, and a code for $1$ extends by multiplying its report by $t$ at the second input.

\begin{prop}[Scaled single-crossing families]\label{prop:sc-one-crossing}
Under \eqref{eq:scaling-units}, take $x=1$ with labels $\pm Y$.
There are $0<\gamma_{\tilde h}<1/4$ and $s_{\tilde h}>0$, depending only on $\tilde h$, for which
the following holds. Fix a positive integer $k_{\mathrm{cap}}$. For all sufficiently large $m$ (depending on $\tilde h$ and $k_{\mathrm{cap}}$), every $1\le k\le k_{\mathrm{cap}}$, and each prescribed $0<\zeta\le \sqrt{Y}\kappa_{\tilde h}/m$, there exists a full-domain matched family whose truncated grid initializations $D_\zeta\theta$ are also full-domain matched, such that on a full tree of horizon $T=O_{\tilde h}(\log_2 m)$,
\[
 \bits_T(\varepsilon)=\lceil\log_2\lfloor m^{\gamma_{\tilde h}}\rfloor\rceil
 \qquad (0\le\varepsilon\le Yc_{\tilde h}k/m),
 \qquad Ys_{\tilde h}\le S_T\le Y .
\]
Every real witness in every member's closed $\zeta$-ball has full-tree coordinates bounded by $\sqrt{Y}\coordbound_{\tilde h}$, globally nonnegative functions, training responses in $[0,Y]$, and crossing set equal to the first $k$ units (switched off by $\taskB\taskB$); every distinct pair admits a common separating curriculum with terminal gap $>2Yc_{\tilde h}k/m$ across all real witnesses. In particular, $k=1$ has exact cost $\Theta_{\tilde h}(\log_2 m)$. Alternatively, one family simultaneously covers all $0<\zeta\le \sqrt{Y}\kappa_{\tilde h}/m$ (with $D_\zeta\theta$ matching at $\zeta=\sqrt{Y}\kappa_{\tilde h}/(jm)$ for every positive integer $j$). Under either choice, for any fixed target tolerance $\varepsilon_0>0$, zero member bits suffice for all sufficiently large $m$. How large $m$ must be depends on the tolerance $\varepsilon_0/Y$ before scaling.
\end{prop}

\begin{proof}
\emph{The scalar family.}
Apply Lemma~\ref{lem:one-crossing-family} at step coefficient $\tilde h$ and spacing
$g=\zeta/\sqrt{Y}$. Use its exponent $\gamma_{\tilde h}$ and coordinate bound $\coordbound_{\tilde h}$, put
$s_{\tilde h}=\lambda^2/2$, and take $\kappa_{\tilde h},c_{\tilde h}$ no larger than its radius and gap
coefficients. The largest of its starting widths for $1\le k\le k_{\mathrm{cap}}$ suffices.
Truncation fixes the grid members. Positive output weights give global
nonnegativity at every prefix for every witness. The lemma's gap $>2c_{\tilde h}k/m$ forces distinct
messages at error at most $c_{\tilde h}k/m$, and the member index attains exact replay.

For simultaneous coverage, construct the family at $g_0=\kappa_{\tilde h}/m$.
Each smaller ball lies in its $g_0$-ball and each member belongs to the grid
of spacing $g_0/j$ for every positive integer $j$. For either choice,
the lemma bounds the original members' response differences by $64k/m$
at every prefix. Using each member as its own witness, one fixed member's
reports suffice once $64k_{\mathrm{cap}}/m\le\varepsilon_0/Y$. Lemma~\ref{lem:scaling}
transfers these conclusions to labels $\pm Y$, multiplying radii and
coordinates by $\sqrt{Y}$, responses and absolute tolerances by $Y$.

\emph{One crossing unit on two inputs.}
For $(e_1,e_2)$ with normalized labels $(1,-1),(-1,-1)$ put $\eta=\tilde h/2$.
Take one unit $(a,w_1,w_2)=(1,1/2,\eta/8)$, then
$G_1=\lfloor(m-1)/12\rfloor$ groups of twelve, and fill with $(0,-1,-1)$.
Index the members by $\psi=j/m$, $0\le j\le\lfloor m/2\rfloor$.
In each group assign $t=\psi,-\psi,-\psi$ to the directions
$(1,1),(2,-1),(-1,2)$ respectively, and $-t$ to each opposite direction.
On each ray pair output weights $\pm1$ with the given direction times
$\ell_\pm(t)=(\sqrt{1-t^2}\pm t)/2$. These factors are positive and
$\ell_+-\ell_-=t$. Opposite rays therefore give a linear function by
$(z)_+-(-z)_+=z$, and the group contributes zero to $mf$ since
$(1,1)=(2,-1)+(-1,2)$. On each ray $\ell_+^2+\ell_-^2=1/2$ fixes the
activation-product term of the NTK, and $\sum a_i^2=2$ fixes the
indicator term for every input pair. Together with the common extra
units this proves full-domain matching.

The root responses are $F_1=1/(2m)$ and $F_2=\eta/(8m)$. For either
task $\ell$ put $s_j=\eta(y_{\ell,j}-F_j)$, so $|s_j|\le2\eta$.
An input coordinate $w_{ij}$ updates to
$w_{ij}+s_j a_i\ind{w_{ij}>0}$. Each group projection has magnitude at
least $(\sqrt3-1)/4>2\eta$, so its sign survives. The common first unit
keeps first projection at least $1/2-2\eta>0$ and its second projection
becomes at most $\eta/8-\eta<0$. The fillers stay inactive.

For a group unit with $w_{i1}>0$, multiplying the updated coordinates
$a_i+s_1 w_{i1}+s_2(w_{i2})_+$ and $w_{i1}+s_1a_i$ gives its contribution
to $mF_\theta(\taskB,1)$,
\[
 (1+s_1^2)a_iw_{i1}+s_1(a_i^2+w_{i1}^2)
       +s_2 w_{i1}(w_{i2})_+ +s_1s_2 a_i(w_{i2})_+ .
\]
Summed over these units in a group, the first term vanishes by the root
function identity. The next two sums are fixed by the squared sums on
each ray. Only the direction $(1,1)$ contributes to the last sum, giving
$s_1s_2\psi$. The extra units contribute the same in every member.
The response therefore has slope $(G_1/m)s_1s_2$ in $\psi$.
On $\taskB$ both $s_j\le-\eta$ and $G_1/m\ge1/25$ at large widths.
The responses of consecutive members differ by at least $\eta^2/(25m)$.

A perturbation of size $g$ changes the root responses by $O(g)$ since
they are averages of products on a bounded box. Within the root sign
margins, the update then changes each child coordinate by $O_{\tilde h}(g)$
and each child response by at most $L_{\tilde h} g$, uniformly in $m$.
The strict child margins give the same sole crossing unit for every witness, with bounded coordinates at all three nodes. Decrease
$\kappa_{\tilde h},c_{\tilde h}$ so that $\eta^2/25-2L_{\tilde h}\kappa_{\tilde h}>4c_{\tilde h}$. The gap at
$(\taskB,e_1)$ exceeds $4c_{\tilde h}/m$ across distinct members' closed $\kappa_{\tilde h}/m$-balls.
Disjoint report intervals, member indexing and Lemma~\ref{lem:scaling}
give exact one-step cost $\lceil\log_2(1+\lfloor m/2\rfloor)\rceil$
at labels $(Y,-Y),(-Y,-Y)$, $0<\zeta\le \sqrt{Y}\kappa_{\tilde h}/m$ and
$0\le\varepsilon\le Yc_{\tilde h}/m$.
\end{proof}

\begin{prop}[One varying unit with fixed background at any $h>0$]\label{prop:sc-one-var}
For every $h>0$, the upper bounds of Proposition~\ref{prop:single-variable-unit} hold even with the original unscaled labels (indeed for arbitrary public labels): a full-domain matched family varying only one unit with fixed background requires at most $1$ bit on $x=1$ and $0$ bits on $(e_1,e_2)$, at any width, finite horizon, witness radius, and absolute tolerance. Moreover, on $x=1$ with unscaled labels $\pm1$, the $1$-bit bound is attained for every fixed $h>0$ at $T=1$ on inverse-width radii and tolerances.
\end{prop}

\begin{proof}
The proof of Proposition~\ref{prop:single-variable-unit} (Appendix~\ref{app:carrier}) relies solely on root identifiability after subtracting the fixed background: on $x=1$, if the varying unit is inactive at $x=1$ the remaining kernel diagonal vanishes so it stays frozen; if $w>0$, matching $aw$ and $a^2+w^2$ determines $w^2$ as a positive root of a quadratic equation, leaving at most two solutions. On $\R^2$, $m^2$ times the remaining kernel diagonal equals $\ind{w^\top x>0}((w^\top x)^2+a^2\|x\|_2^2)$, whose positive set identifies the unit direction of $w\ne0$, tangential limits determine $a^2$, evaluation along the direction determines $\|w\|_2$, and the remaining function determines $a$ (while $w=0$ freezes). Neither argument uses $h$, and each member serves as its own witness.

For attainability on $x=1$ with labels $\pm1$ at any fixed $h>0$, pair the two swapped units $(1,1+h)$ and $(1+h,1)$ with $m-1$ common background units $(a_{\mathrm{bg}},w'_{\mathrm{bg}})$, where
\[
 a_{\mathrm{bg}}=(1+2h)^{-1},\qquad w'_{\mathrm{bg}}=\frac{m(1+1/h)-(1+h)}{(m-1)a_{\mathrm{bg}}}.
\]
As $m\to\infty$, $w'_{\mathrm{bg}}\to(1+1/h)/a_{\mathrm{bg}}>1=(1+2h)a_{\mathrm{bg}}$, so $w'_{\mathrm{bg}}>(1+2h)a_{\mathrm{bg}}$ with an $m$-independent margin for all sufficiently large $m$. The two members are full-domain matched with common root response $1+1/h$. The first-step residual factors are $s_{\taskA}=-1$ and $s_{\taskB}=-1-2h$, keeping all background units strictly active on both tasks. The varying unit switches off under $\taskB$ in both members. Under $\taskA$ its parameters become $(-h,h)$ in the first member and $(h,-h)$ in the second, where it switches off. Its contributions to the network output are $-h^2/m$ and zero, respectively. Every root and child projection has an $h$-dependent margin from zero, and bounded root coordinates make root responses, residual factors, child coordinates, and child responses $O_h(1)$-Lipschitz on small $\zeta$-balls. Choose $\kappa_{\mathrm{var}},c_{\mathrm{var}}>0$ sufficiently small. For every sufficiently large $m$ and every $0\le\zeta\le\kappa_{\mathrm{var}}/m$, all witnesses have the same single crossing unit, and the two balls have a response gap of at least $h^2/m-O_h(\zeta)>2c_{\mathrm{var}}/m$ at $(\taskA,1)$. The exact cost is therefore one bit for $0\le\varepsilon\le c_{\mathrm{var}}/m$. Under rescaled labels \eqref{eq:scaling-units}, Lemma~\ref{lem:scaling} also transfers the original one-step construction directly, scaling coordinates, radius, and tolerance by $\sqrt{Y},\sqrt{Y},Y$, respectively.
\end{proof}

\begin{prop}[Scaled approximate matching in general position]\label{prop:sc-general}
Under \eqref{eq:scaling-units}, take $(e_1,e_2)$ with labels $(Y,-Y),(-Y,-Y)$. For all sufficiently large $m$ (depending on $\tilde h$), every $1\le k\le m$, and each prescribed $0<\zeta\le \sqrt{Y}\kappa_{\tilde h}/m$, there exists a family in general position with root coordinates bounded by $\sqrt{Y}W_{\tilde h}$ and a common reference member such that the uniform root differences $\Delta f,\Delta K$ on the closed unit ball (and its square) satisfy
\begin{equation}\label{eq:sc-general-match}
 \|\Delta f\|_\infty\le C_{\tilde h} \sqrt{Y}\zeta,\qquad \|m\Delta K\|_\infty\le C_{\tilde h}(\sqrt{Y}\zeta+Y/m),
\end{equation}
improving to $\|m\Delta K\|_\infty\le C_{\tilde h} \sqrt{Y}\zeta$ for $k<k_1(\tilde h)$. Every real witness in every member's closed $\zeta$-ball switches off the same $k$ units on $e_2$ after either first task and has full-tree crossing set equal to those $k$ units. For the same family and every $0\le r\le\zeta$, $T\le H_{\tilde h}(1+\log_2 m)$, $S_T=Y\,\Theta_{\tilde h}(1)$, and
\[
 \begin{aligned}
  I^r_T(\varepsilon)=I^{r,\mathrm{res}}_T(c_{\mathrm{res}};s_{\mathrm{res}})
  &=\lceil\log_2|\mathcal M|\rceil=\Theta_{\tilde h}(k\log_2 m)\\
  &(0\le\varepsilon\le Yc_{\tilde h}k/m,\; 0<c_{\mathrm{res}}\le c_{\tilde h}k/m,\; s_{\mathrm{res}}>0).
 \end{aligned}
\]
\end{prop}

\begin{proof}
At step coefficient $\tilde h=hY$ and witness radius $g=\zeta/\sqrt{Y}$, take the family,
tree and reference member of Proposition~\ref{prop:general-crossings}.
Its effective-kernel error is $O_{\tilde h}(g+1/m)$, improving to $O_{\tilde h}(g)$
for $k<k_1(\tilde h)$. Lemma~\ref{lem:scaling} multiplies the function,
effective kernel and output scale by $Y$. Since $Yg=\sqrt{Y}\zeta$, this
gives \eqref{eq:sc-general-match} and its bounded-$k$ improvement.

Positive scaling preserves general position, the crossing set and the
changes in activation pattern after either first task. Fix $0\le r\le\zeta$ and two witnesses in the closed $r$-balls
of distinct scaled members. Dividing both by $\sqrt{Y}$ places them in the
respective normalized $g$-balls. Proposition~\ref{prop:general-crossings}
gives these two witnesses a common separating curriculum. Scaling back multiplies the gap by $Y$, giving
the absolute-error lower bound by strict packing. For relative tolerance,
Lemma~\ref{lem:scaling} at radius $\zeta$ gives the normalized cost at
radius $g$ with the same coefficient and root scale $s_{\mathrm{res}}/Y$.
Proposition~\ref{prop:general-crossings} gives that cost for every positive
root scale. Reducing the witness radius can only increase the minimum cost.
The member index permits exact replay at every radius, including zero,
so both costs equal $\lceil\log_2|\mathcal M|\rceil$.
\end{proof}
\end{document}